\documentclass[twoside,11pt]{article}

\usepackage{blindtext}

\usepackage[preprint]{jmlr2e}

\usepackage{hyperref}
\usepackage{url}
\usepackage[nolist]{acronym}
\usepackage{booktabs}  
\usepackage{pifont}    
\usepackage{graphicx}
\usepackage[dvipsnames]{xcolor}
\usepackage{multirow}
\usepackage[font=small,labelfont=small]{caption}
\usepackage{subcaption}
\usepackage{wrapfig}
\usepackage[framemethod=tikz]{mdframed} %
\usepackage{tikz,pgfplots,bm}
\usetikzlibrary{calc,arrows.meta}
\pgfplotsset{compat=1.17}

\definecolor{palNavy}{HTML}{0E2841}
\definecolor{palPetrol}{HTML}{156082}
\definecolor{palSky}{HTML}{1B9AD6}
\definecolor{palSage}{HTML}{7DBDAE}
\definecolor{palAmber}{HTML}{E59A45}
\definecolor{palMagenta}{HTML}{B030A6}
\definecolor{palSlate}{HTML}{8E99A6}
\definecolor{palMist}{HTML}{E8E8E8}

\colorlet{lnfFullBase}{palNavy}

\colorlet{lnfReducedBase}{palSky}

\colorlet{lnfDiscreteBase}{palSlate}

\colorlet{lnfNeutralBase}{palSlate}
\colorlet{lnfNeutralFillBase}{palMist}   %

\colorlet{lnfEmbeddingBase}{black}

\colorlet{lnfReductionBase}{black}

\colorlet{lnfTangentBase}{palSage}

\colorlet{lnfForbiddenBase}{palMagenta}

\colorlet{lnfRefBodyBase}{palSlate}

\colorlet{lnfDefBodyBase}{palAmber}

\colorlet{lnfSecondBase}{palNavy}     %
\colorlet{lnfNormalPartBase}{palSage}    %
\colorlet{lnfTangPartBase}{palSky}       %

\colorlet{lnfModulationBase}{palMagenta}

\colorlet{lnfPointRedBase}{lnfReducedBase}
\colorlet{lnfTangRedBase}{lnfTangentBase}

\colorlet{lnfInk}{black}

\colorlet{lnfFull}{lnfFullBase}                    \colorlet{lnfFullFill}{lnfFullBase!14}
\colorlet{lnfReduced}{lnfReducedBase!92!black}     \colorlet{lnfReducedFill}{lnfReducedBase!7}
\colorlet{lnfDiscrete}{lnfDiscreteBase!70!black}   \colorlet{lnfDiscreteFill}{lnfDiscreteBase!18}
\colorlet{lnfNeutral}{lnfNeutralBase!65!black}     \colorlet{lnfNeutralFill}{lnfNeutralFillBase!75}
\colorlet{lnfNeutralLight}{lnfNeutralBase!75}      %
\colorlet{lnfEmbedding}{lnfEmbeddingBase}
\colorlet{lnfReduction}{lnfReductionBase}
\colorlet{lnfTangent}{lnfTangentBase!55!palNavy}   \colorlet{lnfTangentFill}{lnfTangentBase!30}
\colorlet{lnfForbidden}{lnfForbiddenBase!80!black}
\colorlet{lnfRefBody}{lnfRefBodyBase!65!black}     \colorlet{lnfRefBodyFill}{lnfRefBodyBase!18}
\colorlet{lnfDefBody}{lnfDefBodyBase!75!black}     \colorlet{lnfDefBodyFill}{lnfDefBodyBase!16}
\colorlet{lnfSecond}{lnfSecondBase!92!black}
\colorlet{lnfNormalPart}{lnfNormalPartBase!55!palNavy}
\colorlet{lnfTangPart}{lnfTangPartBase!80!black}
\colorlet{lnfModulation}{lnfModulationBase}           \colorlet{lnfModulationFill}{lnfModulationBase!10}
\colorlet{lnfPointRed}{lnfPointRedBase!92!black}       \colorlet{lnfPointRedFill}{lnfPointRedBase!7}
\colorlet{lnfTangRed}{lnfTangRedBase!55!palNavy}      \colorlet{lnfTangRedFill}{lnfTangRedBase!14}
\colorlet{lnfReducedPatchFill}{lnfReducedBase!22}  %
\colorlet{lnfReducedDark}{lnfReduced!80!black}     %
\colorlet{lnfDefBodyLight}{lnfDefBody!45}          
\usepackage{multirow}
\usepackage{makecell}
\usepackage{booktabs}
\usepackage{longtable,array}
\usepackage{algorithm}
\usepackage[noend]{algpseudocode}

\usepackage{amsmath,amsfonts,bm}

\def\1{\bm{1}}

\usepackage[table]{xcolor} 
\definecolor{rolnnhl}{RGB}{255,243,205}

\def\va{{\bm{a}}}

\def\vs{{\bm{s}}}

\def\vv{{\bm{v}}}

\def\vx{{\bm{x}}}
\def\vy{{\bm{y}}}

\def\mJ{{\bm{J}}}

\def\mM{{\bm{M}}}

\DeclareMathAlphabet{\mathsfit}{\encodingdefault}{\sfdefault}{m}{sl}
\SetMathAlphabet{\mathsfit}{bold}{\encodingdefault}{\sfdefault}{bx}{n}

\newcommand{\trsp}{\mathsf{T}}  %
\newcommand{\ty}[1]{{\scriptscriptstyle{\mathcal{#1}}}}

\newcommand{\euclideanspace}{\mathbb{R}}
\newcommand{\manifold}{\mathcal{M}}
\newcommand{\checkmanifold}{\check{\mathcal{M}}}
\newcommand{\tangentspace}[1]{\mathcal{T}_{#1}\mathcal{M}}

\newcommand{\tangentbundle}{\mathcal{TM}}

\newcommand{\cotangentspace}[1]{\mathcal{T}^*_{#1}\mathcal{M}}

\newcommand{ \metric}{g}

\newcommand{\modelspace}{\mathcal{H}}

\newcommand{\spd}[1]{\mathcal{S}_{\ty{++}}^{#1}}

\newcommand{\configmanifold}{\mathcal{Q}}
\newcommand{\configtangentbundle}{\mathcal{T}\configmanifold}
\newcommand{\configcotangentbundle}{\mathcal{T}^*\configmanifold}
\newcommand{\configtangentspace}[1]{\mathcal{T}_{#1}\configmanifold}
\newcommand{\configcotangentspace}[1]{\mathcal{T}^*_{#1}\configmanifold}
\newcommand{\Emb}{\mathrm{Emb}^{\infty}(\body,\ambientmanifold)}
\newcommand{\Embs}{\mathrm{Emb}^{s}(\body,\ambientmanifold)}

\newcommand{\redmanifold}{\check{\configmanifold}}
\newcommand{\redtangentbundle}{\mathcal{T}\redmanifold}

\newcommand{\redtangentspace}[1]{\mathcal{T}_{#1}\redmanifold}
\newcommand{\redcotangentspace}[1]{\mathcal{T}^*_{#1}\redmanifold}

\newcommand{\body}{\mathcal{B}}
\newcommand{\bodyboundary}{\mathcal{\partial B}}
\newcommand{\ambientmanifold}{\mathcal{A}}

\newcommand{\conf}{q}
\newcommand{\dconf}{\dot{\conf}}
\newcommand{\ddconf}{\ddot{\conf}}

\newcommand{\density}{\omega_0}
\newcommand{\grid}{\mathcal{X}}

\newcommand{\embedding}{\Phi}

\newcommand{\reduction}{P}

\newcommand{\tanred}{R}
\newcommand{\tantanred}{\mathsf{R}}
\newcommand{\pointembedding}{\varphi} %
\newcommand{\pointreduction}{\rho} %

\newcommand{\bmq}{\bm{q}}
\newcommand{\dbmq}{\dot{\bm{q}}}

\newcommand{\checkbmq}{\check{\bm{q}}}
\newcommand{\dcheckbmq}{\dot{\check{\bm{q}}}}
\newcommand{\ddcheckbmq}{\ddot{\check{\bm{q}}}}
\newcommand{\checkq}{\check{q}}
\newcommand{\dcheckq}{\dot{\check{q}}}

\newcommand{\bmtau}{\bm{\tau}}

\newcommand{\lagrangian}{\mathcal{L}}

\newcommand{\massmatrix}[1][q]{\bm{M}(\bm{#1})}

\newcommand{\coriolisterm}[1][q]{\bm{c}(\bm{#1}, \dot{\bm{#1}})}
\newcommand{\gravityterm}[1][q]{\bm{g}(\bm{#1})}
\newcommand{\redlagrangian}{\check{\lagrangian}}
\newcommand{\mymetric}{m}
\providecommand{\ELop}{\mathcal{F}}

\providecommand{\liftone}[1]{j^{1} #1}
\providecommand{\lifttwo}[1]{j^{2} #1}

\newcommand{\net}{\Psi}

\newcommand{\cmark}{\textcolor{ForestGreen}{\ding{51}}}
\newcommand{\xmark}{\textcolor{BrickRed}{\ding{55}}}
\newcommand{\pmark}{\textcolor{Goldenrod}{\ding{51}}}

\definecolor{lightlightgray}{rgb}{0.92, 0.92, 0.92}
\definecolor{lightsteelblue}{rgb}{0.7 0.77 0.87}
\definecolor{lightlightsteelblue}{rgb}{0.88 0.92 0.97}

\newmdenv[hidealllines=true,backgroundcolor=lightlightsteelblue,innerleftmargin=.15cm,innerrightmargin=.15cm,innertopmargin=.1cm,innerbottommargin=.1cm,roundcorner=2pt]{resultbox}

\usepackage{lastpage}
\jmlrheading{Vol}{2026}{1-\pageref{LastPage}}{M/YY; Revised M/YY}{M/YY}{21-0000}{Riccardo Morandi and Seungyeon Kim and No\'{e}mie Jaquier}

\ShortHeadings{Lagrangian Neural Fields}{Morandi, Kim and Jaquier}
\firstpageno{1}

\title{Lagrangian Neural Fields: Mesh-Agnostic Riemannian Learning of Infinite-Dimensional Lagrangian Dynamics}

\author{\name Riccardo Morandi \email rmorandi@kth.se \\
      \name Seungyeon Kim \email seukim@kth.se \\
      \name No\'{e}mie Jaquier \email jaquier@kth.se \\
      \addr Department of Robotics, Perception and Learning, KTH Royal Institute of Technology \\
      Lindstedtsvägen 24, 10044 Stockholm, Sweden}

\editor{My editor}

\begin{document}

\maketitle

\newacro{rom}[ROM]{reduced-order model}
\newacro{fom}[FOM]{full-order model}
\newacro{mor}[MOR]{model order reduction}
\newacro{lnn}[LNN]{Lagrangian neural network}
\newacro{rolnn}[RO-LNN]{reduced-order Lagrangian neural network}
\newacro{hnn}[HNN]{Hamiltonian neural network}
\newacro{inr}[INR]{implicit neural representation}
\newacro{cnn}[CNN]{convolutional neural network}
\newacro{gnn}[GNN]{graph neural network}
\newacro{fno}[FNO]{Fourier neural operator}
\newacro{cno}[CNO]{convolutional neural operator}
\newacro{lnf}[LNF]{Lagrangian neural field}
\newacro{pinn}[PINN]{physics-informed neural network}
\newacro{pde}[PDE]{partial differential equation}
\newacro{ode}[ODE]{ordinary differential equation}
\newacro{node}[NODE]{neural ODE}
\newacro{fft}[FFT]{fast Fourier transform}
\newacro{fem}[FEM]{finite element method}
\newacro{mpm}[MPM]{material point method}
\newacro{pod}[POD]{proper orthogonal decomposition}
\newacro{ivp}[IVP]{initial value problem}
\newacro{siren}[SIREN]{sinusoidal representation network}
\newacro{ae}[AE]{autoencoder}
\newacro{mlp}[MLP]{multilayer perceptron}

\begin{abstract}%
Modeling the dynamics of continuum systems, such as deformable objects and nonlinear waves, is challenging due to their infinite-dimensional nature. Existing approaches either ignore the variational structure of the dynamics, leading to physically inconsistent predictions, or rely on a fixed spatial discretization, limiting generalization to unseen resolutions and sampling locations. This paper develops a differential-geometric framework for structure-preserving model order reduction directly on infinite-dimensional configuration manifolds, in which the reduced dynamics follow from restricting Hamilton's principle to an embedded finite-dimensional submanifold. Building on it, we introduce Lagrangian neural fields, a neural architecture that learns the embedding as a conditional implicit neural representation from observations at arbitrary spatial locations. The resulting reduced-order models are agnostic to spatial and temporal discretization, retain the variational structure and energy balance of the full-order system, and apply whether its governing equations are known, known up to physical parameters, or unknown. Experiments on a double pendulum embedded in a scalar field, the sine-Gordon equation, and real-world deformable objects demonstrate accurate long-term predictions across seen and unseen spatial discretizations.
\end{abstract}


\section{Introduction}
\label{sec:introduction}
The state of many physical systems is a field over a spatial domain whose evolution is governed by a variational principle. Examples range from classical field theories, such as the wave and sine-Gordon equations, to continuum mechanical systems, such as elastic solids and other deformable media~\citep{marsden1999introduction-a1e}. 
Models of their dynamics underpin, e.g., the characterization of elastic and ultrasonic waves in structural health monitoring~\citep{ZHANG2024104912} and medical imaging~\citep{DUCK20021}. They are also a prerequisite for soft robotics~\citep{santina2023model-based-ecc} and for robotic manipulation of deformable objects such as cables and garments~\citep{yin2021modeling-deformables}, 
where planning and control rely on accurate forecasts of the system's state. 
However, first-principles modeling is often impractical in these settings, as the governing parameters are typically unknown, difficult to measure, or too intricate to derive analytically. 

Deep learning models have emerged as powerful tools for learning such dynamics from trajectory data. However, generic neural models suffer from two key limitations. First, they lack built-in physical structure, so that their predictions may violate fundamental laws, such as energy conservation, which limits their interpretability and generalization beyond the training data~\citep{raissi2019physics-informed-e97}.
Second, they typically operate on finite state representations, such as grids~\citep{chae2021pm10-7d2}, meshes~\citep{pfaff2020learning-170}, or point clouds~\citep{zhang2025particle-grid-89c}, and thus commit to a particular discretization of a field that, physically, admits none.

Existing approaches address these limitations only separately. Lagrangian and Hamiltonian neural networks~\citep{cranmer2020lagrangian-5b4,HNN,lutter2023combining-f1c} encode the variational structure of the dynamics by construction, but are typically restricted to low-dimensional systems. Structure-preserving \ac{mor}~\citep{lall2003structure-preserving-3f0,carlberg2015preserving-974,buchfink2024model-77f} and its non-intrusive variants~\citep{sharma2022hamiltonian-3bf,friedl2025riemannian-199} retain this structure in high dimensions, but reduce an already discretized \ac{fom}, so that the \ac{rom} is tied to the training discretization. Conversely, neural operators and \acp{inr}~\citep{kovachki2023neural-289,yin2023continuous-d7c,serrano2023operator-79c} represent states as functions and generalize across spatial discretizations, but learn unconstrained dynamics. Physical consistency, discretization agnosticism, and applicability to both intrusive and non-intrusive settings have therefore been achieved only in isolation (Table~\ref{tab:related_work}).

Our insight to close this gap is to reduce the dimensionality of infinite-dimensional systems before discretizing them. We introduce a differential-geometric framework for structure-preserving, nonlinear \ac{mor} on the infinite-dimensional configuration manifolds of Lagrangian systems (Sec.~\ref{sec:strucutre_pres_infinite_dim}). The \ac{rom} is defined by an embedding of a finite-dimensional reduced manifold into the configuration manifold, and its dynamics follow from restricting Hamilton's principle to the embedded submanifold. The reduced Lagrangian is thus the pullback of the infinite-dimensional one, so that the \ac{rom} inherits the variational structure and energy balance of the \ac{fom}. As the reduction acts on the forced Euler--Lagrange equations as covectors, it remains well defined in infinite dimensions, and recovers discretize-then-reduce methods as the special case of embeddings that factor through a spatial discretization.

\input{figs/illustrations/fig_lnf_method}

Building on this framework, we introduce \emph{\acp{lnf}} (Fig.~\ref{fig:lnf_method}), which learn the embedding as a conditional \ac{inr} whose latent codes act as reduced coordinates (Sec.~\ref{sec:LNFs}). As decoding a latent code yields a configuration field rather than a discretized state, \acp{lnf} are trained on snapshots observed on arbitrary, varying sets of points and evaluated at any spatial resolution. Their reduced dynamics are the Euler--Lagrange equations of the pulled-back Lagrangian, and are thus structure-preserving by construction and, as a continuous-time system of ordinary differential equations, agnostic to temporal discretization.
They follow from the known \ac{fom} in the intrusive setting and, in non-intrusive settings, from a known functional form with physical parameters identified from data or from a Lagrangian learned on the reduced manifold.
We validate \acp{lnf} on systems of increasing complexity, from a double pendulum embedded in a scalar field and the sine-Gordon equation to a real rope tracked from camera observations, covering conservative, dissipative, and externally forced dynamics (Sec.~\ref{sec:experiments}). \acp{lnf} produce accurate long-horizon predictions from initial states observed at spatial and temporal resolutions not seen during training, identify interpretable physical parameters, and exhibit an energetic behavior consistent with that of the \ac{fom}.

\begin{mdframed}[hidealllines=true,backgroundcolor=lightlightsteelblue,innerleftmargin=.1cm,innerrightmargin=.1cm,innertopmargin=.1cm,innerbottommargin=0.1cm, roundcorner=2pt]
In summary, our contributions are threefold: \emph{(1)} a differential-geometric framework for structure-preserving, nonlinear \ac{mor} of Lagrangian systems directly on their infinite-dimensional configuration manifold; \emph{(2)} \acp{lnf}, a neural architecture that combines this framework with \acp{inr} to learn physically-consistent Lagrangian \acp{rom} agnostic to spatial and temporal discretization; \emph{(3)} a single formulation for intrusive and non-intrusive settings, in which the reduced dynamics follow from the known \ac{fom}, involve physical parameters identified from data, or derive from a learned reduced Lagrangian.
\end{mdframed}
\section{Related Work}
\label{sec:related_work}
 
We review four families of approaches for learning the dynamics of physical systems. Table~\ref{tab:related_work} compares representative approaches along the properties most relevant to Lagrangian systems whose state is a field: infinite-dimensional treatment of the state, spatial and temporal discretization agnosticism, structure preservation, and intrusiveness.

\begin{table}[h]
\vspace{-0.4cm}
\caption{Comparison of modeling paradigms. \cmark{}, \pmark{}, \xmark{} indicate that a property is fully, partially, or not satisfied. For structure preservation, \cmark{} and \pmark{} denote hard and soft constraints, respectively. \textbf{I} and \textbf{NI} denote intrusive and non-intrusive methods. } 

\label{tab:related_work}
\resizebox{\linewidth}{!}{
\begin{tabular}{@{}llccccc@{}}
\toprule
\multirow[c]{2}{*}{\textbf{Method family}} &
\multirow[c]{2}{*}{\makecell{\textbf{Representative}\\\textbf{reference}}} &
\multirow[c]{2}{*}{\makecell{\textbf{Infinite-dim.}\\\textbf{state}}} &
\multicolumn{2}{c}{\textbf{Discretization-agnostic}} &
\multirow[c]{2}{*}{\makecell{\textbf{Structure}\\\textbf{preservation}}} &
\multirow[c]{2}{*}{\makecell{\textbf{Intrusiveness}}} \\
& & & \textbf{Space} & \textbf{Time} & & \\
\midrule
\multirow{2}{*}{Black-box models} & \cite{pfaff2020learning-170} & \xmark & \pmark & \xmark & \xmark & \textbf{NI} \\
& \cite{yin2023continuous-d7c} & \cmark & \cmark & \cmark & \xmark & \textbf{NI} \\
\midrule
\multirow{2}{*}{Physics-informed learning} & \cite{raissi2019physics-informed-e97} & \xmark & \xmark & \cmark & \pmark & \textbf{I} \\
& \cite{lutter2019deep-b47} & \xmark & \xmark & \cmark & \cmark & \textbf{NI} \\
\midrule
\multirow{2}{*}{Operator learning} & \cite{li2021fourier-5ba} & \cmark & \xmark & \xmark & \xmark & \textbf{NI} \\
& \cite{serrano2023operator-79c} & \cmark & \cmark & \cmark & \xmark & \textbf{NI} \\
\midrule
\multirow{3}{*}{\Acl{mor}} & \cite{lee2020model-df1} & \xmark & \xmark & \pmark & \pmark & \textbf{I} \\
& \cite{pan2023neural-507} & \cmark & \cmark & \cmark & \xmark & \textbf{NI} \\
& \cite{friedl2025riemannian-199} & \xmark & \xmark & \cmark & \cmark & \textbf{I/NI} \\
\midrule
\textbf{Lagrangian neural field} & \textbf{Ours} & \cmark & \cmark & \cmark & \cmark & \textbf{I/NI} \\
\bottomrule
\end{tabular}
}
\vspace{-0.4cm}
\end{table}

\paragraph{Black-box models for spatio-temporal dynamics learning.} 
\label{subsec:black_box_models}

Black-box models learn the map from the current state to its time derivative, or to the next state, with a generic neural network. 
Discretization-based approaches represent the state on grids, particles~\citep{zhang2025particle-grid-89c}, or graphs~\citep{li2019learning-cbc,pmlr-v119-sanchez-gonzalez20a,pfaff2020learning-170,pichi2024graph-397, zhang2024adaptigraph}, processed by \acp{cnn}~\citep{chae2021pm10-7d2} or \acp{gnn}~\citep{jin2021graph-625}. Although graph-based methods handle irregular meshes and point clouds, they learn maps between discretized states and generalize poorly to unseen spatial discretizations. Moreover, their temporal evolution is mostly autoregressive~\citep{Long2018,pfaff2020learning-170,brandstetter2022message-559}, which restricts predictions to the time grid of the training data, while continuous-time extensions based on neural \acp{ode}~\citep{Chen_NeuralODE,Iakovlev_2021} remain tied to a fixed spatial discretization. \Ac{inr}-based models~\citep{yin2023continuous-d7c}, discussed below, remove this dependence on the discretization. However, like all black-box models, they do not incorporate the physics of the system, so that their predictions may violate conservation laws and degrade over long horizons.

\paragraph{Physics-informed learning.}
\label{subsec:physics_informed}

Physics-informed learning embeds prior physical knowledge, e.g., governing equations, conservation laws, or symmetries, as inductive bias, improving data efficiency and generalization over black-box models~\citep{karniadakis2021physics-informed-579,meng2025when-1fe}. \Acp{pinn}~\citep{raissi2019physics-informed-e97} penalize the residual of known governing equations in the loss. This enforces them only approximately and can lead to stiff optimization landscapes~\citep{wang2021understanding-fbf}. 
Lagrangian and Hamiltonian neural networks (\acsp{lnn} and \acsp{hnn})~\citep{cranmer2020lagrangian-5b4, HNN} encode the variational structure of analytical mechanics as a hard constraint, yielding energy-conserving or, with added dissipation~\citep{zhong2020dissipative-9a6}, physically consistent energy-decaying dynamics. However, they are restricted to low-dimensional systems. Closest to our work, \acp{rolnn}~\citep{friedl2025riemannian-199} extend \acsp{lnn} to high-dimensional systems by learning a Lagrangian on the latent space of a constrained autoencoder, which, for systems whose state is a field, operates on a fixed spatial discretization. 
Like \acsp{lnn} and \acp{rolnn}, \acp{lnf} encode the physics as a hard constraint through the variational structure of the dynamics. 
In contrast, \acp{lnf} obtain the reduced Lagrangian as the pullback of the infinite-dimensional one, and learn a reduced Lagrangian in the spirit of~\citet{friedl2025riemannian-199} only when the full-order functionals are unknown. 
 
\paragraph{Operator learning.}
\label{subsec:operator_learning}

Neural operators learn mappings between infinite-dimensional function spaces~\citep{kovachki2023neural-289}, with DeepONets~\citep{lu2021learning-f95}, \acp{fno}~\citep{li2021fourier-5ba}, and \acfp{cno}~\citep{raoni2023convolutional-371} as pioneering frameworks. Most architectures are designed for regular grids on Cartesian domains, and extend to general geometries by domain masking~\citep{raoni2023convolutional-371, herde2024poseidon-5af}, non-uniform Fourier transforms~\citep{pmlr-v235-lingsch24a}, or learned mappings to latent regular grids~\citep{Geo-FNO,GINO}. Physics-informed variants add the \ac{pde} residual to the training loss~\citep{li2024physics-informed-0ed}.
However, accepting irregular inputs does not guarantee discretization invariance, i.e., that the learned map represents the same operator on all discretizations~\citep{bartolucci2023representation-a06}.
In particular, \ac{gnn}-based operators~\citep{brandstetter2022message-559,mousavi2025rigno} are tied to a specific graph, and most architectures remain autoregressive.
\Ac{inr}-based methods~\citep{dupont2022from-0e1,serrano2023operator-79c,yin2023continuous-d7c,chen2023implicit-19e} instead represent fields as continuous functions of the spatial coordinates conditioned on low-dimensional latent codes, which accommodate irregular and varying observations. 
The operator is learned as a map between latent codes, possibly evolved by a neural \ac{ode}, whose predictions are continuous in space and time, but whose latent dynamics are unconstrained by the governing equations. %

\Acp{lnf} are closest to \ac{inr}-based operators. Following~\citet{serrano2023operator-79c}, they represent configurations by a conditional \ac{inr} with auto-decoded latent codes. In \acp{lnf}, the \ac{inr} embeds a finite-dimensional reduced manifold into the configuration manifold. The latent codes are thus coordinates on a reduced manifold evolving according to the Euler--Lagrange equations of the pulled-back Lagrangian. This makes the predictions structure-preserving and accommodates known, identified, or learned physical models.

\paragraph{Model order reduction.}
\label{subsec:mor_related}

\Ac{mor} constructs computationally efficient low-dimensional surrogate models, a.k.a., \acp{rom}, of high-dimensional \acp{fom}, typically arising from the spatial discretization of the governing \acp{pde}~\citep{schilders2008model-380}. 
Classical methods, such as \ac{pod}~\citep{lumleyPOD} and reduced basis methods~\citep{quarteroni2016reduced-73c}, project the governing equations onto a linear subspace, whose dimension must significantly exceed the intrinsic dimension of the solutions for problems dominated by transport or large deformations~\citep{OhlbergerRBM,peherstorfer2022breaking-8e8}. 
Nonlinear manifolds, predominantly parametrized by autoencoders~\citep{guo2019data-driven-41a,lee2020model-df1, fresca2021comprehensive-1ca, otto2023learning-df1}, alleviate this limitation, but remain tied to the spatial discretization they are trained on. In contrast, \ac{inr}-based parametrizations~\citep{pan2023neural-507,chen2023crom-fa3,chang2023licrom-323,dashtbayaz2025physics-informed-04b} provide mesh-independent latent representations. For instance, CROM~\citep{chen2023crom-fa3} evolves the latent code of a conditional \ac{inr} by projecting a classical time step of the governing \ac{pde}, while $\Phi$-ROM~\citep{dashtbayaz2025physics-informed-04b} trains the latent dynamics through the residual of a differentiable solver. These methods are closest to ours in their representation, but none retains the Lagrangian structure of the \ac{fom}.

Structure-preserving \ac{mor}~\citep{lall2003structure-preserving-3f0,sharma2020review-ae2} retains the Lagrangian or Hamiltonian structure of the \ac{fom} via linear~\citep{farhat2015structurepreserving-5c3,hesthaven2022structure-preserving-059} or nonlinear~\citep{carlberg2015preserving-974,Buchfink-symplectic} projections, yielding energy-consistent \acp{rom} with stable long-horizon predictions. 
\citet{buchfink2024model-77f} unify these approaches in a differential-geometric framework on finite-dimensional manifolds, which we extend to infinite-dimensional configuration manifolds by formulating the reduction on covectors.
While most structure-preserving methods are intrusive, i.e., they require the governing equations and parameters of the \ac{fom}, recent non-intrusive variants learn both the reduced manifold and the reduced dynamics from data~\citep{sharma2022hamiltonian-3bf, sharma2024preserving-e67, friedl2025riemannian-199, friedl2026learning-a88}. 
However, they all operate on a fixed discretization, so that, to the best of our knowledge, no existing discretization-agnostic \ac{mor} framework preserves the variational structure of the \ac{fom}. \Acp{lnf} close this gap and cover intrusive and non-intrusive settings within a single formulation.
\section{Background}
\label{sec:background}

This section introduces the mathematical foundations of our framework, namely infinite-dimensional Riemannian geometry (Sec.~\ref{subsec:riemannian_manifolds}), Lagrangian dynamics (Sec.~\ref{subsec:lagrangian_dyn}), structure-preserving \ac{mor} (Sec.~\ref{subsec:structure_pres_rom}), and geometric continuum mechanics (Sec.~\ref{subsec:geometric_cm}).
The notation is summarized in Table~\ref{tab:notation}. The \ac{fom} quantities are denoted by plain symbols, e.g., $\conf$, those of the \ac{rom} by a check, e.g., $\checkq$, and coordinate representations by bold symbols. 
Indices follow the classical conventions of differential geometry, with upper and lower indices for vector and covector components, respectively, and the Einstein summation convention.
We write $\partial_i := \tfrac{\partial}{\partial\check q^i}$ for derivatives with respect to the reduced coordinates, $\nabla_X$ or $\partial_{\alpha}$ for spatial derivatives, and $D$ for Fr\'echet derivatives of functionals.

\subsection{A Primer on Infinite-Dimensional Riemannian Geometry}
\label{subsec:riemannian_manifolds}
\label{subsubsec:hilbert_manifolds}
\label{subsubsec:weak_strong_metrics}
\label{subsubsec:musical_maps}

The \ac{mor} framework presented in this paper operates between two geometric settings: the infinite-dimensional configuration manifold of the \ac{fom} and the finite-dimensional configuration manifold of the \ac{rom}. 
We assume familiarity with finite-dimensional Riemannian geometry and refer to~\citet{Lee18:RiemannManifold} for a standard treatment. Its notions carry over to manifolds modeled on infinite-dimensional Hilbert spaces~\citep{lang1999fundamentals-9be,schmeding2022introduction-c26}, but several properties that hold automatically in finite dimensions do not. This section summarizes these differences, which are central to our framework. Throughout the paper, we use the term finite-dimensional manifold for manifolds modeled on $\mathbb{R}^n$, and Hilbert manifold for manifolds modeled on an infinite-dimensional Hilbert space. 

\paragraph{Hilbert manifolds.} A Hilbert manifold $\manifold$ is a smooth manifold whose charts take values in an infinite-dimensional Hilbert space $\modelspace$. In this paper, $\modelspace$ is a Sobolev space $H^s(\Omega,\euclideanspace^k)$ of maps over a bounded Lipschitz domain $\Omega\subset\euclideanspace^m$, i.e., the maps $u\in L^2(\Omega,\euclideanspace^k)$ whose weak derivatives up to order $s$ are square integrable, equipped with the norm $\Vert u\Vert_{H^s}^2=\sum_{\vert\alpha\vert\leq s}\Vert\partial^\alpha u\Vert_{L^2}^2$~\citep{adams2003sobolev}. As in finite dimensions, each tangent space $\tangentspace{x}$ is isomorphic to the model space $\modelspace$, and the differential of a smooth map $\phi: \manifold \to \mathcal{N}$ at $x \in \manifold$ is the linear map $d\phi\vert_x: \tangentspace{x} \to \mathcal{T}_{\phi(x)}\mathcal{N}$,
$d\phi\vert_x(u) = \left. \frac{d}{dt} \right|_{t=0} \phi(\gamma(t))$,
for any smooth curve $\gamma$ with $\gamma(0)=x$ and $\dot\gamma(0)=u$. The cotangent space $\cotangentspace{x}$ is the \emph{continuous dual} of $\tangentspace{x}$, and a covector $\alpha \in \cotangentspace{x}$ acts on a vector $v \in \tangentspace{x}$ through the duality pairing $\alpha[v]$. 

\paragraph{Riemannian metrics.} 
A weak Riemannian metric $\metric$ on $\manifold$ is a smoothly varying family of continuous inner products $\metric_x$ on the tangent spaces $\tangentspace{x}$, with norm $\Vert v \Vert_{\metric_x} = \sqrt{\metric_x(v,v)}$. A strong Riemannian metric is a weak Riemannian metric for which $\Vert \cdot \Vert_{\metric_x}$ induces the topology of the model space.  As all norms on $\tangentspace{x}$ are equivalent in finite dimensions, every metric on a finite-dimensional manifold is strong. On a Hilbert manifold, this is no longer guaranteed. For example, the kinetic-energy metric of a continuum system is an $L^2$-type inner product on a Sobolev space $H^s$, $s \geq 1$, and is therefore weak.

A Riemannian metric identifies vectors and covectors through the musical maps, namely the flat operator $\flat_{\metric_x}$ and the sharp operator $\sharp_{\metric_x}$, the inverse of $\flat_{\metric_x}$ on its image,
\begin{equation}
\label{eq:flat_sharp}
    \flat_{\metric_{x}}: \tangentspace{x} \to \cotangentspace{x}, \quad \big(\flat_{\metric_{x}}(v)\big)[w] = \metric_x(v,w),
    \qquad
    \sharp_{\metric_x} = \flat_{\metric_x}^{-1} : \text{Im}(\flat_{\metric_x}) \to \tangentspace{x}.
\end{equation}
If $\metric$ is strong, the Riesz representation theorem~\citep{brezis2011functional-cd8} implies that $\flat_{\metric_x}$ is an isomorphism, so that $\sharp_{\metric_x}$ is defined on the whole cotangent space $\cotangentspace{x}$. In finite dimensions, $\flat_{\metric}$ and $\sharp_{\metric}$ lower and raise indices, i.e., $(\flat_{\metric_x}v)_i = (\metric_x)_{ij} v^j$ and $(\sharp_{\metric_x}\alpha)^i=(\metric_x)^{ij}\alpha_j$.

\label{subsec:smooth_maps}

\paragraph{Immersions and embeddings.} 
In finite dimensions, a smooth map $\phi: \manifold \to \mathcal{N}$ is an immersion if its differential $d\phi\vert_x$ is injective for all $x\in \manifold$. In infinite dimensions, however, injectivity alone is not sufficient, as the image of the injective linear map $d\phi\vert_x$ may be non-closed, in which case $\phi$ need not be locally an embedding. 
Immersions into Hilbert manifolds therefore additionally require the image of $d\phi\vert_x$ to be closed. 
In our framework, $\manifold$ is the finite-dimensional reduced manifold, so that the injectivity of $d\phi\vert_x$ automatically implies the closure of its image. 
In both finite and infinite dimensions, an embedding $\phi:\manifold\to\mathcal{N}$ is an immersion that is also a homeomorphism onto its image.

\label{subsubsec:pullback}
\paragraph{Pullbacks.} Smooth maps $\phi:\manifold\to\mathcal{N}$ pull back functions and covariant tensors from $\mathcal{N}$ to $\manifold$. The pullback of a function $f:\mathcal{N}\to\euclideanspace$ is $\phi^*f = f\circ\phi$, and that of a covariant $k$-tensor is\looseness-1
\begin{equation}
\label{eq:pullback}
    \big((d\phi \vert_x)^*\alpha\big)(u_1,\ldots,u_k)= \alpha \bigl( d\phi\vert_x\,u_1,\ldots,d\phi\vert_x\,u_k \bigr).
\end{equation} 
A covariant $k$-tensor field $A$ is pulled back pointwise as $(\phi^*A)\vert_x = d\phi\vert_x^*(A\vert_{\phi(x)})$. If $\phi$ is an immersion, the pullback $\phi^*\metric_{\mathcal{N}}$ of a Riemannian metric is itself a Riemannian metric, called the pullback metric.

\paragraph{Riemannian adjoint.} 
The Riemannian adjoint $(d\phi\vert_x)^\dagger: \mathcal{T}_{\phi(x)}\mathcal{N} \to \tangentspace{x}$ of the differential is the map uniquely characterized by $\metric_{\manifold,x}(v,(d\phi\vert_x)^\dagger w) = \metric_{\mathcal{N},\phi(x)}(d\phi\vert_x v,w)$ for all $v \in \tangentspace{x}$ and $w \in \mathcal{T}_{\phi(x)}\mathcal{N}$, when such a map exists. It reads in terms of the musical maps
\begin{equation}
\label{eq:adjoint}
    \left(d\phi\vert_x\right)^\dagger = \sharp_{\metric_{\mathcal M}} \circ \left(d\phi\vert_x\right)^* \circ \flat_{\metric_{\mathcal N}}.
\end{equation}
As $\sharp_{\metric_{\manifold}}$ requires metric inversion, the adjoint exists on all of $\mathcal{T}_{\phi(x)}\mathcal{N}$ when $\metric_{\manifold}$ is strong, in particular when $\manifold$ is finite-dimensional even if $\metric_{\mathcal{N}}$ is weak, as for the reduced configuration manifold of our \ac{rom}.

\label{subsubsec:lifts}

\paragraph{Jets.} As Lagrangian mechanics involves velocity and acceleration of curves on the configuration manifold, we encode both intrinsically via jets~\citep{dodson2004second-94f}. 
Two smooth curves $\gamma_1,\gamma_2$ on a finite-dimensional or Hilbert manifold $\manifold$ with $\gamma_1(0)=\gamma_2(0) = x$ are equivalent to order $k\in\{1,2\}$ if, in any chart $\psi$ around $x$, the derivatives of $\psi \circ \gamma_1$ and $\psi \circ \gamma_2$ coincide at $t = 0$ up to order $k$. The equivalence class $[\gamma]$ is its $k$-jet $j^k_0 \gamma$ and the set of all $k$-jets forms the $k$-th order tangent bundle $\mathcal{T}^k \manifold$. 

\paragraph{Lifts.} The tangent lift $\liftone{\conf} : \mathcal{I} \to \tangentbundle$ and second-order lift $\lifttwo{\conf} : \mathcal{I} \to \mathcal{T}^2 \manifold$ of a smooth curve $\conf:\mathcal{I} \to \manifold$ on an interval $\mathcal{I} \subset\euclideanspace$ are the curves of its 1- and 2-jets, which read in a chart\looseness-1
\begin{equation}
\label{eq:curve_lifts}
    \liftone{\conf}(t) = \bigl(\conf(t),\dconf(t)\bigr),
    \qquad
    \lifttwo{\conf}(t) = \bigl(\conf(t),\dconf(t),\ddconf(t)\bigr).
\end{equation}
A smooth map $\phi:\manifold\to\mathcal{N}$ acts on jets by composition with curves, defining the first- and second-order tangent maps $\mathcal{T}^k\phi\bigl(j^k_0\gamma\bigr) := j^k_0(\phi\circ\gamma)$ for $k=1,2$, which, in charts, read
\begin{equation}
\label{eq:higher_tangent_map_coordinates}
    \mathcal{T} \phi(x,v) = \bigl( \phi(x),D\phi(x)v \bigr),
    \quad
    \mathcal{T}^2 \phi(x,v,a) = \bigl( \phi(x),D\phi(x)v,D\phi(x)a + D^2\phi(x)[v,v] \bigr),
\end{equation}
where $D\phi$ and $D^2\phi$ are the Fr\'echet derivatives of the local representative of $\phi$.  
The lifts of the image of a curve are obtained via composition of the tangent map as $j^k(\phi\circ\conf) = \mathcal{T}^k\phi\circ j^k\conf$ for $k=1,2$. 
When $\manifold$ is an open subset of a Hilbert space $\modelspace$, $\mathcal{T}\manifold\simeq\manifold\times\modelspace$, $\mathcal{T}^2\manifold\simeq\manifold\times\modelspace\times\modelspace$, and~\eqref{eq:curve_lifts}--\eqref{eq:higher_tangent_map_coordinates} hold globally.

\subsection{Lagrangian Dynamics on Manifolds}
\label{subsec:lagrangian_dyn}

Geometric mechanics~\citep{marsden1999introduction-a1e,bullo2005geometric-054} formulates the dynamics of mechanical systems intrinsically on their configuration manifold $\configmanifold$, so that their variational structure and the induced conserved quantities hold independently of any choice of coordinates or spatial discretization. States are points $(\conf,\dconf)\in\configtangentbundle$, generalized forces $\tau\in\configcotangentspace{\conf}$ are covectors, and the duality pairing $\tau[\delta \conf]$ is the virtual work done by $\tau$ along the virtual displacement $\delta \conf$. A trajectory is a curve $\conf:\mathcal{I}\to\configmanifold$ on a time interval $\mathcal{I}=[t_0,t_1]$, whose state at time $t$ is its tangent lift $\liftone{\conf}(t)=(\conf(t),\dconf(t))$, see~\eqref{eq:curve_lifts}. 

\paragraph{Lagrangian systems. } 
\label{subsubsec:LagrangianSystems}

A Lagrangian system is a tuple $(\configmanifold,\lagrangian)$ of a configuration manifold $\configmanifold$ and a Lagrangian functional $\lagrangian:\configtangentbundle\to\euclideanspace$. The action functional of a trajectory $\conf:[t_0,t_1]\to\configmanifold$ is 
\begin{equation}
\label{eq:action_functional}
    \mathcal{S}(\conf) := \int_{t_{0}}^{t_{1}} \lagrangian \bigl(\liftone{\conf}(t)\bigr)\,dt = \int_{t_0}^{t_1} \lagrangian\bigl(\conf(t),\dconf(t)\bigr)\,dt.
\end{equation}
A variation of $\conf$ is a smooth one-parameter family of curves $\vartheta:[t_0,t_1] \times (-\epsilon_0, \epsilon_0)\to\configmanifold$ with $\vartheta(t,0)=\conf(t)$, whose infinitesimal variation $\delta\conf(t) = \partial_\epsilon\vartheta(t,\epsilon)\vert_{\epsilon=0}\in\configtangentspace{\conf(t)}$ describes an infinitesimal perturbation of the trajectory. The first variation $\delta\mathcal{S}(\conf) = \left. \frac{d}{d\epsilon} \right|_{\epsilon=0} \mathcal{S}(\vartheta(\cdot,\epsilon))$ is the resulting first-order change of the action.

\paragraph{Mechanical systems. }
Mechanical systems have separable Lagrangian functionals $\lagrangian(\conf,\dconf) = T(\conf,\dconf)-V(\conf)$ with potential energy $V$ and kinetic energy $T(\conf,\dconf) = \frac{1}{2} \mymetric_{\conf}(\dconf,\dconf)$ defined by the kinetic-energy metric $\mymetric_{\conf}$, a possibly weak Riemannian metric on $\configmanifold$. Their total energy is $\mathcal{E} = T + V$. 
Examples include particle, rigid-body, and multi-body systems in finite dimensions, and nonlinear wave equations and continuum systems in infinite dimensions.

\paragraph{Variational principle. } 
\label{subsubsec:Variational-principle}
Hamilton's principle~\citep{Hamilton34} states that, in the absence of external forces, a curve is a trajectory of a Lagrangian system if and only if its action is stationary, i.e., $\delta\mathcal{S}(\conf)=0$, for all endpoint-fixed variations $\delta\conf(t_0)=\delta\conf(t_1)=0$.
Differentiating~\eqref{eq:action_functional} gives $\delta\mathcal{S}(\conf) = \int_{t_0}^{t_1} d\lagrangian\vert_{\liftone{\conf}(t)}\bigl[\delta\liftone{\conf}(t)\bigr]\,dt$, with the variation of the tangent lift $\delta\liftone{\conf} = (\delta\conf,\delta\dconf)$ and $\delta\dconf = \frac{d}{dt}\delta\conf$.
For $\lagrangian$ of class $C^2$, there exists a unique map
\begin{equation}
\label{eq:euler_lagrange_operator}
    \ELop: \mathcal{T}^2\configmanifold \to \configcotangentbundle: \bigl(\conf,\dconf,\ddconf\bigr)\;\mapsto\;
    \ELop\bigl(\conf,\dconf,\ddconf\bigr),   
\end{equation}
called the Euler--Lagrange operator of $\lagrangian$, such that, for every endpoint-fixed variation,
\begin{equation}
\label{eq:first_variation_intrinsic}
    \delta\mathcal S(\conf) = -\int_{t_0}^{t_1} \ELop\bigl(\lifttwo{\conf}(t)\bigr)\bigl[\delta\conf(t)\bigr]\,dt = -\int_{t_{0}}^{t_{1}} \ELop\bigl(\conf(t),\dconf(t),\ddconf(t)\bigr)[\delta\conf(t)]\, dt,
\end{equation}
see~\citet{marsden1998multisymplectic-daa,marsden1999introduction-a1e} for a complete derivation. By the fundamental lemma of the calculus of variations, Hamilton's principle yields the Euler--Lagrange equations in covector form,
\begin{equation}
\label{eq:el_covector}
    \ELop\bigl(\conf(t),\dconf(t),\ddconf(t)\bigr) = \ELop(\lifttwo{\conf}(t)) = 0 \in \configcotangentspace{\conf(t)}, \qquad \forall t\in\mathcal{I}.
\end{equation}
With external generalized forces $\tau\in\configcotangentspace{\conf}$, Hamilton's principle generalizes to the Lagrange--d'Alembert principle~\citep{dalembert1743traite}, which accounts for their virtual work as
\begin{equation}
\label{eq:lagrange_dalembert_principle}
    \delta\mathcal{S}(\conf) + \int_{t_0}^{t_1} \tau(t)\bigl[\delta\conf(t)\bigr]\,dt = 0,
\end{equation}
and yields the forced Euler--Lagrange equations
\begin{equation}
\label{eq:forced_EL_background}
    \ELop \bigl(\conf(t),\dconf(t),\ddconf(t)\bigr) = \ELop(\lifttwo{\conf}(t)) = \tau(t).
\end{equation}
In our proposed \ac{mor} framework, the pullback of these covector equations allows the variational principle, and thus the energy balance it encodes, to be preserved in the \ac{rom}.

\paragraph{Finite-dimensional mechanical systems.}
\label{subsubsec:FiniteLagrangianFunc}

For $\dim(\configmanifold) = n < \infty$, the forced equations of motion~\eqref{eq:forced_EL_background} of a mechanical Lagrangian are
\begin{equation}
\label{eq:EL_riemannian_forced}
    \ELop(\conf,\dconf,\ddconf) = \flat_{\mymetric}\bigl(\nabla_{\dconf}\dconf\bigr) + dV(\conf) = \tau
    \qquad \overset{\sharp_{\mymetric}}{\Longleftrightarrow} \qquad
    \nabla_{\dconf}\dconf + \operatorname{grad}_{\mymetric}V = \sharp_{\mymetric} \tau,
\end{equation}
with $\nabla$ the Levi-Civita connection of $\mymetric$.
While both are intrinsic, the covector form (left) only requires $\flat_{\mymetric}$ and generalizes to infinite dimensions, whereas the vector form (right) requires $\sharp_{\mymetric}$ and is thus only available for strong metrics. In local coordinates $\bmq = (\conf^1, \ldots, \conf^n)$, the metric is the mass-inertia matrix $\massmatrix\in\spd{n}$, recovering the classical expressions
$\lagrangian(\bmq,\dbmq) = \frac{1}{2}\,\dbmq^{\trsp}\massmatrix \,\dbmq - V(\bmq)$, $\ELop_{i} = \frac{d}{dt}\frac{\partial\lagrangian}{\partial\dot q^{i}} - \frac{\partial\lagrangian}{\partial q^{i}}$, and the standard second-order form
\begin{equation}
\label{eq:el_coordinates}
    \massmatrix\ddot{\bmq} + \coriolisterm + \gravityterm = \bm{\tau},
\end{equation}
with conservative forces $g_i(\bmq) = \partial_{q^i}V(\bmq)$ and Coriolis forces $c_i(\bmq,\dbmq) = \Gamma_{ijk}(\bmq)\,\dot{q}^j\dot{q}^k$, where $\Gamma_{ijk}=\tfrac12\bigl(\partial_{q^k}M_{ij}+\partial_{q^j}M_{ik}-\partial_{q^i}M_{jk}\bigr)$ are the Christoffel symbols of the first kind of $\massmatrix$~\citep{bullo2005geometric-054}.

\paragraph{Infinite-dimensional systems. }
\label{subsubsec:lagrangian_density}

Configurations of infinite-dimensional Lagrangian systems are fields $\conf: \Omega \to \euclideanspace^k$ over a bounded Lipschitz domain $\Omega\subset\euclideanspace^m$, e.g., the amplitude of a wave or the position of every material point of a deformable body. 
When $\configmanifold$ is an open subset of a Hilbert space, as for all systems considered here, the Euler--Lagrange operator~\eqref{eq:euler_lagrange_operator} is\looseness-1
\begin{equation}
\label{eq:ELOP_functional}
    \ELop(\conf,\dconf,\ddconf) = \frac{ d}{ dt}\,D_{\dconf}\lagrangian(\conf,\dconf)
      - D_{\conf}\lagrangian(\conf,\dconf) \;\in\;\configcotangentspace{\conf},
\end{equation}
with $D_{\conf}\lagrangian(\conf,\dconf),\,D_{\dconf}\lagrangian(\conf,\dconf)\in\configcotangentspace{\conf}$ the Fr\'echet derivatives of $\lagrangian$. The forced Euler--Lagrange 
equations~\eqref{eq:forced_EL_background} then hold in the weak form $\ELop(\conf, \dconf, \ddconf)[\delta \conf]=\tau[\delta \conf]$, $\forall \delta \conf \in \configtangentspace{\conf}$, i.e., as an equality of covectors tested against all admissible virtual displacements. 
We consider Lagrangians generated by a local density $L$, i.e., an energy per unit volume, as
\begin{equation}
\label{eq:lagrangian_density}
    \lagrangian(\conf,\dconf) = \int_{\Omega} L\bigl(X,\conf,\nabla_X\conf,\dconf\bigr)\,dX,
\end{equation}
where the dependence on the spatial gradient $\nabla_X\conf$ describes the interaction between neighboring points, e.g., through the strain of an elastic body, and enters in the potential energy.
For a Lagrangian of class $C^2$ on $\configtangentbundle$, the weak form then becomes
\begin{equation}
\label{eq:field_EL_weak}
    \int_{\Omega}\left[ \frac{d}{dt} \frac{\partial L}{\partial\dconf} \cdot \delta \conf
        - \frac{\partial L}{\partial\conf} \cdot \delta \conf
        - \frac{\partial L}{\partial(\nabla_{X}\conf)} : \nabla_{X} \delta \conf
      \right] dX \; = \;\tau[\delta\conf],
    \qquad \forall \, \delta \conf \in \configtangentspace{\conf},
\end{equation}
where $\cdot$ and $:$ denote the Euclidean and Frobenius inner products, and $\partial L/\partial(\cdot)$ are pointwise partial derivatives of the density.
Boundary conditions are implicitly included in the weak form~\eqref{eq:field_EL_weak}, namely Dirichlet conditions through the admissible variations and Neumann conditions through the external force $\tau$. 

This section applies to general Lagrangian systems with infinite-dimensional configuration manifolds. Continuum-mechanical systems, i.e., deformable bodies such as ropes, cloth, and soft objects, form a particular class of such systems, as detailed in Sec.~\ref{subsec:geometric_cm}.

\subsection{Structure-Preserving Model Order Reduction in Finite Dimensions}
\label{subsec:structure_pres_rom}
\label{subsubsec:LMG}

\Acf{mor} aims to construct an accurate and computationally efficient \acf{rom} that approximates a set of trajectories $S$ of a high-dimensional \acf{fom}~\citep{schilders2008model-380, Benner-mor}. Structure-preserving \ac{mor}~\citep{lall2003structure-preserving-3f0, sharma2020review-ae2} additionally retains the variational structure of the \ac{fom}, and thus its physical properties, e.g., conservation laws, stability, and passivity, in the \ac{rom}. We summarize the geometric framework of~\citet{buchfink2024model-77f} for finite-dimensional Lagrangian systems, which Sec.~\ref{sec:strucutre_pres_infinite_dim} extends to infinite dimensions.

\def\Mrot{10}                 %
\def\Mscale{1.1}              %
\def\Mredx{1.25}\def\Mredy{-1.70}  %
\def\Msheet{(0,0) .. controls (1.8,-0.42) and (3.8,0.32) .. (5.6,-0.05)
            .. controls (5.85,0.75) and (5.90,1.60) .. (6.1,2.45)
            .. controls (4.3,2.82) and (2.3,2.12) .. (0.5,2.50)
            .. controls (0.40,1.70) and (0.15,0.80) .. (0,0) -- cycle}
\def\Msub{(0.6,0.95) (1.9,1.38) (3.1,1.15) (4.3,1.47) (5.55,1.25)}
\def\MSlist{-0.22/1.1/3.7, 0.16/2.5/5.3, 0.30/0.8/2.9}
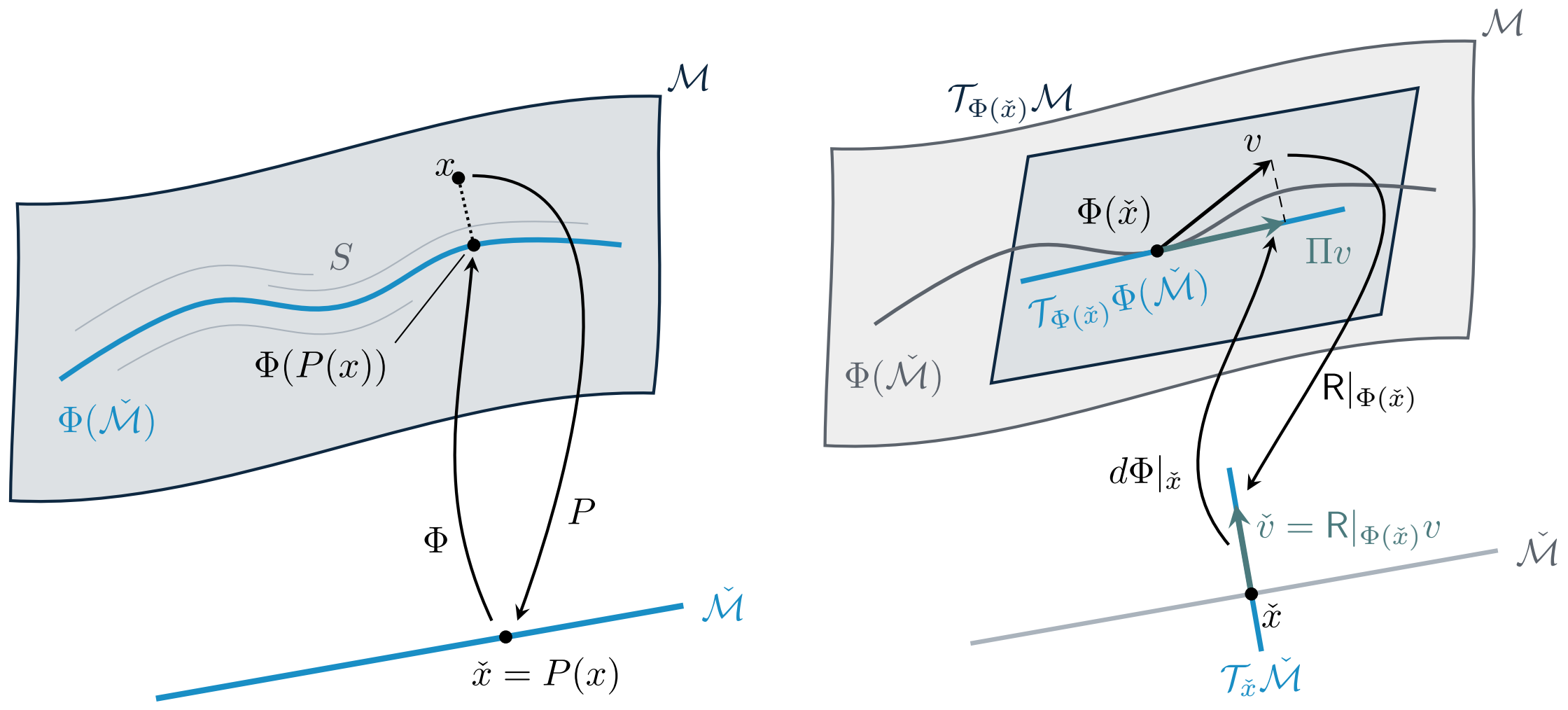
\begin{figure}[t]
\centering
\begin{minipage}[t]{0.495\textwidth}
\centering
\begin{tikzpicture}[>=stealth, scale=\Mscale,
    lbl/.style={font=\small, inner sep=1.5pt}]
    \begin{scope}[rotate=\Mrot]
        \begin{pgfinterruptboundingbox}
        \fill[lnfFullFill] \Msheet;
        \draw[thick, lnfFull] \Msheet;
        \node[lbl, lnfFull, anchor=south west] (bbMa) at (6.1,2.45) {$\manifold$};
        \foreach \dy/\xa/\xb in \MSlist {
            \begin{scope}
                \clip (\xa,-1) rectangle (\xb,4);
                \draw[lnfNeutralLight, thin, yshift=\dy cm] plot[smooth, tension=0.7] coordinates \Msub;
            \end{scope}
        }
        \end{pgfinterruptboundingbox}
        \path (0,0) (5.6,-0.05) (6.1,2.45) (0.5,2.50) (bbMa.north east);   %
        \node[lbl, lnfNeutral, anchor=west] at (3,1.6) {$S$};
        \draw[line width=1.4pt, lnfReduced] plot[smooth, tension=0.7] coordinates \Msub;
        \node[lbl, lnfReduced, anchor=north west] at (0.50,0.85) {$\embedding(\checkmanifold)$};
        \coordinate (x)  at (4.27,2.06);
        \coordinate (px) at (4.30,1.47);
        \coordinate (pxl) at (3.45,0.55);
    \end{scope}
    \fill (x) circle (1.6pt) node[lbl, above left=-1pt] {$x$};
    \fill (px) circle (1.6pt);
    \draw[densely dotted, thick] (x) -- (px);
    \node[lbl, anchor=east] (pxlab) at (pxl) {$\embedding(\reduction(x))$};
    \draw[lnfInk, thin] (pxlab.north east) -- ($(px)+(-0.08,-0.08)$);
    \begin{scope}[shift={(\Mredx,\Mredy)}, rotate=\Mrot]
        \draw[line width=1.6pt, lnfReduced] (0,0) -- (4.6,0);
        \node[lbl, lnfReduced, anchor=west] at (4.7,0) {$\checkmanifold$};
        \coordinate (xc) at (3.05,0);
    \end{scope}
    \fill (xc) circle (1.6pt);
    \node[lbl, anchor=north west] at ($(xc)+(-0.35,-0.12)$) {$\check x=\reduction(x)$};
    \draw[->, thick, lnfReduction] ($(x)+(0.12,0.02)$) to[out=0, in=70]
        node[lbl, right=2pt, pos=0.8] {$\reduction$} ($(xc)+(0.10,0.14)$);
    \draw[->, thick, lnfEmbedding] ($(xc)+(-0.12,0.14)$) to[out=115, in=-95]
        node[lbl, left=2pt, pos=0.22] {$\embedding$} ($(px)+(-0.01,-0.10)$);
\end{tikzpicture}

\end{minipage}%
\hfill
\begin{minipage}[t]{0.495\textwidth}
\centering
\begin{tikzpicture}[>=stealth, scale=\Mscale,
    vec/.style={->, line width=1pt, lnfInk},
    lbl/.style={font=\small, inner sep=1.5pt}]
    \def\Ox{3.1}\def\Oy{1.15}                     %
    \def\dx{1.0}\def\dy{0.046}                    %
    \def\vx{1.10}\def\vy{0.60}                    %
    \begin{scope}[rotate=\Mrot]
        \begin{pgfinterruptboundingbox}
        \fill[lnfNeutralFill] \Msheet;
        \draw[thick, lnfNeutral] \Msheet;
        \end{pgfinterruptboundingbox}
        \path (0,0) (5.6,-0.05) (6.1,2.45) (0.5,2.50);   %
        \node[lbl, lnfNeutral, anchor=south west] at (6.1,2.45) {$\manifold$};
        \fill[lnfFullFill] (1.5,0.28) -- (4.9,0.28) -- (5.55,2.14) -- (2.15,2.14) -- cycle;
        \draw[thick, lnfFull] (1.5,0.28) -- (4.9,0.28) -- (5.55,2.14) -- (2.15,2.14) -- cycle;
        \coordinate (TMl) at (1.45,2.50);
        \draw[line width=1pt, lnfNeutral] plot[smooth, tension=0.7] coordinates \Msub;
        \coordinate (subl) at (0.25,0.80);
        \coordinate (O) at (\Ox,\Oy);
        \draw[line width=1.4pt, lnfReduced] ($(O)+({-1.20*\dx},{-1.20*\dy})$) -- ($(O)+({1.65*\dx},{1.65*\dy})$);
        \coordinate (Tl) at ($(O)+({-1.24*\dx},{-1.24*\dy-0.06})$);
        \coordinate (v) at ($(O)+(\vx,\vy)$);
        \pgfmathsetmacro{\tp}{(\vx*\dx+\vy*\dy)/(\dx*\dx+\dy*\dy)}
        \coordinate (Pv) at ($(O)+({\tp*\dx},{\tp*\dy})$);
        \coordinate (Pvl) at ($(Pv)+(0.10,-0.10)$);
    \end{scope}
    \node[lbl, lnfFull, anchor=south west] at (TMl) {$\mathcal{T}_{\embedding(\check x)}\manifold$};
    \node[lbl, lnfNeutral, anchor=north west] at (subl) {$\embedding(\checkmanifold)$};
    \node[lbl, lnfReduced, anchor=north west, rotate=\Mrot] at (Tl) {$\mathcal{T}_{\embedding(\check x)}\embedding(\checkmanifold)$};
    \node[lbl, anchor=south east] at ($(O)+(0.02,0.10)$) {$\embedding(\check x)$};
    \draw[densely dashed] (v) -- (Pv);
    \draw[vec] (O) -- (v);
    \node[lbl, anchor=south east] at ($(v)+(-0.02,0.02)$) {$v$};
    \draw[->, line width=1.6pt, lnfTangent] (O) -- (Pv);
    \node[lbl, lnfTangent, anchor=north west] at (Pvl) {$\Pi v$};
    \fill (O) circle (1.6pt);
    \begin{scope}[shift={(\Mredx,\Mredy)}, rotate=\Mrot]
        \draw[line width=1.2pt, lnfNeutralLight] (0,0) -- (4.6,0);
        \node[lbl, lnfNeutral, anchor=west] at (4.7,0) {$\checkmanifold$};
        \coordinate (xc) at (2.45,0);
        \draw[line width=1.4pt, lnfReduced] (2.45,-0.50) -- (2.45,1.10);
        \coordinate (Tcl) at (2.45,-0.50);
        \coordinate (vc) at (2.45,0.78);
    \end{scope}
    \node[lbl, lnfReduced, anchor=north] at (Tcl) {$\mathcal{T}_{\check x}\checkmanifold$};
    \node[lbl, anchor=north west] at ($(xc)+(0.03,-0.03)$) {$\check x$};
    \draw[->, line width=1.6pt, lnfTangent] (xc) -- (vc);
    \node[lbl, lnfTangent, anchor=west] at ($(vc)+(0.12,-0.22)$) {$\check v=\tantanred\vert_{\embedding(\check x)}v$};
    \draw[->, thick, lnfReduction] ($(v)+(0.14,0.04)$) to[out=0, in=60, looseness=1.45]
        node[lbl, right=2pt, pos=0.80] {$\tantanred\vert_{\embedding(\check x)}$} ($(vc)+(0.10,0.12)$);
    \draw[->, thick, lnfEmbedding] ($(xc)!0.55!(vc)+(-0.12,0)$) to[out=130, in=-105]
        node[lbl, left=2pt, pos=0.25] {$d\embedding\vert_{\check x}$} ($(Pv)+(-0.10,-0.12)$);
    \fill (xc) circle (1.6pt);
\end{tikzpicture}

\end{minipage}

\caption{\Ac{mor} on manifolds. \emph{Left:} Point level. The embedded reduced manifold $\embedding(\checkmanifold)$ approximates the set $S$ of \ac{fom} trajectories. \emph{Right:} Tangent level. The differential of the embedding and tangent reduction $\tantanred\vert_{\embedding(\check x)}$ map between $\mathcal{T}_{\check x}\checkmanifold$ and $\mathcal{T}_{\embedding(\check{x})}\manifold$. For Lagrangian systems $\manifold =  \configtangentbundle$.}
\label{fig:mor_manifolds}
\end{figure}

We consider a finite-dimensional Lagrangian system $(\configmanifold, \lagrangian)$ as the \ac{fom}. Its state $(\conf,\dconf)$ evolves on the tangent bundle $\manifold = \configtangentbundle$ according to the vector field $\bm{X} \in \mathfrak{X}(\configtangentbundle)$ defined by the Euler--Lagrange equations, with solution set $S \subset \configtangentbundle$.
Structure-preserving \ac{mor} approximates $S$ via a reduced Lagrangian system $(\redmanifold,\redlagrangian)$ with $\dim(\redmanifold) \ll \dim(\configmanifold)$, whose state evolves on $\checkmanifold = \redtangentbundle$ according to a reduced vector field $\check{\bm{X}}\in \mathfrak{X}(\redtangentbundle)$. The two systems are related by a smooth point embedding $\pointembedding: \redmanifold \to \configmanifold$, whose tangent lift $\embedding(\checkq,\dcheckq) = (\pointembedding(\checkq),\, d\pointembedding\vert_{\checkq}\,\dcheckq)$ embeds $\redtangentbundle$ into $\configtangentbundle$, such that the embedded integral curves $\check{\gamma}$ of $\check{\bm{X}}$ approximate the solution set, i.e., $\{\embedding(\check{\gamma}(t)) \, \vert \, t \in \mathcal{I}\} \approx S$ (Fig.~\ref{fig:mor_manifolds}a). The reduced Lagrangian is the pullback of the full-order Lagrangian through this embedding,
\begin{equation}
\label{eq:reduced_lagrangian}
    \redlagrangian(\checkq,\dcheckq) = (\lagrangian \circ \embedding) (\checkq,\dcheckq) = \lagrangian \left( \pointembedding(\checkq), d\pointembedding|_{\checkq}\,\dcheckq \right),
\end{equation}
so that the \ac{rom} inherits the variational structure of the \ac{fom} by construction and conserves the reduced energy $\check{\mathcal{E}} = \mathcal{E} \circ \embedding$ along unforced trajectories. The \ac{rom} of a mechanical system is itself mechanical, with potential energy $\check V = V \circ \pointembedding$ and pullback kinetic-energy metric 
\begin{equation}
\label{eq:pullback_ke_metric}
    \check{ \mymetric}_{\checkq}(\check{u}, \check{v}) = \mymetric_{\pointembedding(\checkq)}(d\pointembedding\vert_{\checkq} \check{u},d\pointembedding\vert_{\checkq} \check{v}), \qquad \check{u}, \check{v} \in \redtangentspace{\checkq}.
\end{equation}
In local coordinates, the reduced equations of motion take the form~\eqref{eq:el_coordinates} with reduced quantities obtained by evaluating the pullback of their full-order counterparts.

The reduced initial condition $\check{\gamma}_0 = \reduction(\gamma_0)$ and vector field $\check{\bm{X}} \vert_{\reduction(\gamma(t))} = \tantanred\vert_{\gamma(t)} \bm{X}\vert_{\gamma(t)}$ are obtained from the \ac{fom} through a state reduction $\reduction:\configtangentbundle\to\redtangentbundle$ and a tangent reduction $\tantanred: \mathcal{T}\configtangentbundle \to \mathcal{T}\redtangentbundle$. The state reduction $\reduction(\conf,\dconf) = (\pointreduction(\conf),\, \tanred\vert_{\conf}\,\dconf)$ combines a point reduction $\pointreduction: \configmanifold \to \redmanifold$ and a reduction $\tanred\vert_{\conf} : \configtangentspace{\conf} \to \redtangentspace{\pointreduction(\conf)}$ of tangent vectors, e.g., the tangent lift $\tanred = d\pointreduction$. The tangent reduction $\tantanred$ is not necessarily the differential of $\reduction$ (Fig.~\ref{fig:mor_manifolds}b). For consistency between the \ac{fom} and \ac{rom}, the reductions must satisfy the projection properties\looseness-1
\begin{equation}
\label{eq:projection_property}
    \reduction \circ \embedding = \operatorname{id}_{\redtangentbundle}, \qquad \tantanred\big\vert_{\embedding(\check{x})} \circ d\embedding\big\vert_{\check{x}} = \operatorname{id}_{\mathcal{T}_{\check{x}}(\redtangentbundle)} \quad \forall \check{x} \in \redtangentbundle,
\end{equation}
with $\check{x}=(\checkq,\dcheckq)$. Note that the first property is equivalent to $\pointreduction \circ \pointembedding = \operatorname{id}_{\redmanifold}$ and $\tanred\vert_{\pointembedding(\checkq)} \circ d\pointembedding\vert_{\checkq}= \operatorname{id}$. For the tangent lift $\tanred = d\pointreduction$, the condition $d\pointreduction \circ d\pointembedding = \operatorname{id}$ on velocities follows by the chain rule.
\citet{buchfink2024model-77f} show that, for regular Lagrangians, i.e., with non-degenerate Hessians in the velocities, the reduced vector field $\check{\bm{X}}$ coincides with the Euler--Lagrange vector field of $\redlagrangian$ when the tangent reduction $\tantanred$ is the generalized manifold Galerkin reduction, which, for mechanical Lagrangians, reduces velocities via the Riemannian adjoint~\eqref{eq:adjoint} of $d\pointembedding$ with respect to $\mymetric$ and $\check{\mymetric}$, so that $d\pointembedding\vert_{\checkq}\circ(d\pointembedding\vert_{\checkq})^{\dagger}$ is the $\mymetric$-orthogonal projection onto $\mathcal{T}_{\pointembedding(\checkq)} \pointembedding(\redmanifold)$.

\subsection{Geometric Continuum Mechanics}
\label{subsec:geometric_cm}

\begin{figure}[t]
\centering
\begin{tikzpicture}[>=stealth, scale=0.69, baseline=(current bounding box.center), lbl/.style={font=\footnotesize, inner sep=1.2pt}]
    \def\r{0.62}                                   %
    \def\Fa{1.35}\def\Fb{-0.35}\def\Fc{0.2}\def\Fd{0.75}   %
    \def\refbody{(0,0) (1.5,-0.3) (2.4,0.5) (2.0,1.5) (0.6,1.6) (-0.3,0.8)}
    \fill[lnfRefBodyFill] plot[smooth cycle, tension=0.7] coordinates \refbody;
    \draw[thick, lnfRefBody] plot[smooth cycle, tension=0.7] coordinates \refbody;
    \node[lbl, lnfRefBody, anchor=south] at (1.05,1.75) {reference body $\body$};
    \node[lbl, lnfRefBody, anchor=north west] at (2.05,0.05) {$\bodyboundary$};
    \coordinate (X) at (1.0,0.7);
    \draw[->, thick, lnfInk] (2.6,1.15) to[bend left=20] node[lbl, above] {$\conf$} (3.65,1.3);
    \begin{scope}[shift={(-0.7,0)}]
    \draw[lnfNeutralLight, rounded corners=3pt] (4.5,-0.62) rectangle (9.3,2.30);
    \node[lbl, lnfNeutral, anchor=south east] at (9.22,-0.57) {$\ambientmanifold$};
    \def\defbody{(4.75,0.38) (5.82,-0.20) (7.13,-0.03) (8.19,0.62) (8.52,1.44) (7.78,1.61) (6.96,0.95) (5.82,1.03) (4.91,1.03)}
    \fill[lnfDefBodyFill] plot[smooth cycle, tension=0.7] coordinates \defbody;
    \draw[thick, lnfDefBody] plot[smooth cycle, tension=0.7] coordinates \defbody;
    \node[lbl, lnfDefBody, anchor=south west] at (4.62,1.72) {deformed body $\conf(\body)$};
    \coordinate (qX) at (6.45,0.42);
    \end{scope}
    \coordinate (L) at (-2.05,0.65);
    \coordinate (R) at (10.4,0.65);
    \draw[lnfRefBody, densely dotted] (X) -- ($(L)+(1.0,1.05)$) (X) -- ($(L)+(1.0,-1.05)$);
    \draw[lnfDefBody, densely dotted] (qX) -- ($(R)+(-1.5,1.05)$) (qX) -- ($(R)+(-1.5,-1.05)$);
    \fill (X) circle (1.6pt) node[lbl, above=2pt] {$X$};
    \draw[->, line width=1.3pt, lnfInk] (qX) -- ++(-0.30,0.85) node[lbl, right=1.2pt, pos=1.1] {$\dconf(X)$};
    \fill (qX) circle (1.6pt) node[lbl, left=2pt, yshift=-1pt] {$\conf(X)$};
    \draw[lnfRefBody, rounded corners=3pt, fill=lnfRefBodyFill!45] ($(L)+(-1.0,-1.05)$) rectangle ($(L)+(1.0,1.05)$);
    \node[lbl, lnfRefBody, anchor=south] at ($(L)+(0,1.1)$) {$\mathcal{T}_X\body$};
    \fill[lnfRefBody!30] (L) circle (\r);
    \draw[lnfInk, dashed] (L) circle (\r);
    \draw[->, thick, lnfInk] (L) -- ++(\r,0) node[lbl, below right=-1pt] {$\bm{e}_1$};
    \draw[->, thick, lnfInk] (L) -- ++(0,\r) node[lbl, above right=-2pt] {$\bm{e}_2$};
    \fill (L) circle (1.4pt);
    \draw[lnfDefBody, rounded corners=3pt, fill=lnfDefBodyFill!45] ($(R)+(-1.5,-1.05)$) rectangle ($(R)+(1.5,1.05)$);
    \node[lbl, lnfDefBody, anchor=south] at ($(R)+(0,1.1)$) {$\mathcal{T}_{\conf(X)}\ambientmanifold$};
    \begin{scope}[shift={(R)}, shift={(-0.6,-0.12)}]
        \fill[lnfDefBody!30] plot[smooth cycle, domain=0:350, samples=36] ({\r*(\Fa*cos(\x)+\Fb*sin(\x))},{\r*(\Fc*cos(\x)+\Fd*sin(\x))});
        \draw[lnfDefBody!80!black, dashed] plot[smooth cycle, domain=0:350, samples=36] ({\r*(\Fa*cos(\x)+\Fb*sin(\x))},{\r*(\Fc*cos(\x)+\Fd*sin(\x))});
        \draw[->, thick, lnfDefBody!80!black] (0,0) -- ({\r*\Fa},{\r*\Fc}) node[lbl, right=1pt] {$\bm F_\conf\bm{e}_1$};
        \draw[->, thick, lnfDefBody!80!black] (0,0) -- ({\r*\Fb},{\r*\Fd}) node[lbl, above=1pt, xshift=3pt] {$\bm F_\conf\bm{e}_2$};
        \fill (0,0) circle (1.4pt);
    \end{scope}
    \draw[->, thick, lnfInk, rounded corners=6pt] ($(L)+(0,-1.10)$) -- ++(0,-0.42) -| ($(R)+(0,-1.10)$);
    \node[lbl, anchor=north] at (4.1,-0.92) {$\bm F_\conf = d\conf\vert_X$};
    \node[font=\small, anchor=south west, inner sep=0pt] at (-3.05,-1.45) {(a)};
\end{tikzpicture}%
\hfill
\begin{tikzpicture}[>=stealth, baseline=(current bounding box.center), lbl/.style={font=\footnotesize, inner sep=1.2pt}]
\def\u{1.0}                %
\def\hl{2}                  %
\def\cc{0.2}               %
\def\aa{0.08}               %
\def\xo{1.2}                %
\def\xf{-1.0}               %
\def\cx{0.65}               %
\def\nlen{0.5}             %
\def\ss{2.3}               %
\def\nticks{8}              %
\def\tick{0.08}             %
\def\gap{0.9}               %
\def\yref{2.1}             %
\def\tanlen{0.75}           %
\def\ylab{-0.62}            %
\pgfmathsetmacro{\po}{\xo+\aa*\xo*\xo}\pgfmathsetmacro{\zo}{\cc*\xo*\xo}
\pgfmathsetmacro{\tx}{1+2*\aa*\xo}\pgfmathsetmacro{\tz}{2*\cc*\xo}
\pgfmathsetmacro{\tl}{sqrt(\tx*\tx+\tz*\tz)}
\pgfmathsetmacro{\nx}{-\tz/\tl}\pgfmathsetmacro{\nz}{\tx/\tl}
\pgfmathsetmacro{\sx}{2*\aa*\ss}\pgfmathsetmacro{\sz}{2*\cc*\ss}
\pgfmathsetmacro{\mm}{\sx*\nx+\sz*\nz}
\pgfmathsetmacro{\Nx}{\mm*\nx}\pgfmathsetmacro{\Nz}{\mm*\nz}
\pgfmathsetmacro{\Tx}{\sx-\Nx}\pgfmathsetmacro{\Tz}{\sz-\Nz}
\pgfmathsetmacro{\pf}{\xf+\aa*\xf*\xf}\pgfmathsetmacro{\zf}{\cc*\xf*\xf}
\pgfmathsetmacro{\fx}{1+2*\aa*\xf}\pgfmathsetmacro{\fz}{2*\cc*\xf}\pgfmathsetmacro{\lf}{sqrt(\fx*\fx+\fz*\fz)}
\pgfmathsetmacro{\xleft}{-\hl+\aa*\hl*\hl}
\pgfmathsetmacro{\shift}{\hl+\gap-\xleft}
\pgfmathsetmacro{\xmid}{\aa*\hl*\hl}

\begin{scope}[x=\u cm, y=\u cm, yshift=\yref*\u cm, xshift=\xmid*\u cm]
    \draw[lnfRefBody, very thick, line cap=round] (-\hl,0) -- (\hl,0);
    \foreach \i in {0,...,\nticks} {
        \pgfmathsetmacro{\s}{-\hl+2*\hl*\i/\nticks}
        \draw[lnfRefBody, line width=0.6pt] (\s,-\tick) -- (\s,\tick);
    }
    \draw[->, line width=1pt, lnfInk] (\xf,0) -- (\xf+\cx,0) node[lbl, above=2pt, pos=0.6] {$\bm{e}_1$};
    \fill (\xf,0) circle (1.4pt);
    \fill (\xo,0) circle (1.6pt) node[lbl, above=3pt] {$X$};
    \node[lbl, lnfRefBody, anchor=north] at (-0.95,-0.14) {reference body $\body$};
    \coordinate (refarrow) at (\hl+0.08,-0.05);
\end{scope}

\begin{scope}[x=\u cm, y=\u cm]
    \draw[lnfDefBody, very thick, line cap=round] plot[domain=-\hl:\hl, samples=60, variable=\s] ({\s+\aa*\s*\s},{\cc*\s*\s});
    \foreach \i in {0,...,\nticks} {
        \pgfmathsetmacro{\s}{-\hl+2*\hl*\i/\nticks}
        \pgfmathsetmacro{\px}{\s+\aa*\s*\s}\pgfmathsetmacro{\pz}{\cc*\s*\s}
        \pgfmathsetmacro{\ax}{1+2*\aa*\s}\pgfmathsetmacro{\az}{2*\cc*\s}\pgfmathsetmacro{\al}{sqrt(\ax*\ax+\az*\az)}
        \draw[lnfDefBody, line width=0.6pt] ({\px+\tick*\az/\al},{\pz-\tick*\ax/\al}) -- ({\px-\tick*\az/\al},{\pz+\tick*\ax/\al});
    }
    \draw[->, line width=1pt, lnfInk] (\pf,\zf) -- ({\pf+\cx*\fx},{\zf+\cx*\fz}) node[lbl, below=2pt, pos=0.65] {$\partial_\varsigma\conf$};
    \draw[->, line width=1pt, lnfNeutral] (\pf,\zf) -- ({\pf-\nlen*\fz/\lf},{\zf+\nlen*\fx/\lf}) node[lbl, above=1pt, lnfNeutral] {$\bm{n}$};
    \fill (\pf,\zf) circle (1.4pt);
    \draw[lnfNormalPart, opacity=0.35, line width=2.2pt, line cap=round]
        ({\po-\tanlen*\tx/\tl},{\zo-\tanlen*\tz/\tl}) -- ({\po+\tanlen*\tx/\tl},{\zo+\tanlen*\tz/\tl});
    \draw[densely dotted] ({\po+\Nx},{\zo+\Nz}) -- ({\po+\sx},{\zo+\sz}) -- ({\po+\Tx},{\zo+\Tz});
    \draw[->, thick, lnfNormalPart] (\po,\zo) -- ({\po+\Nx},{\zo+\Nz}) node[lbl, left=3pt, lnfNormalPart] {$\mathrm{II}_\conf\,\bm{n}$};
    \draw[->, thick, lnfTangPart] (\po,\zo) -- ({\po+\Tx},{\zo+\Tz}) node[lbl, anchor=north west, inner sep=2.5pt, lnfTangPart] {$\Gamma\,\partial_\varsigma\conf$};
    \draw[->, line width=1.2pt, lnfSecond] (\po,\zo) -- ({\po+\sx},{\zo+\sz}) node[lbl, above, lnfSecond] {$\partial_\varsigma^2\conf$};
    \fill (\po,\zo) circle (1.6pt) node[lbl, below=4pt, xshift=2pt] {$\conf(X)$};
    \node[lbl, lnfDefBody] at (-0.35,\ylab) {deformed body $\conf(\body)$};
    \coordinate (defarrow) at ({\hl+\xmid+0.08},{\cc*\hl*\hl+0.05});
\end{scope}

\draw[->, thick, lnfInk] (refarrow) to[bend left=45] node[lbl, right=1pt] {$\conf$} (defarrow);
\node[font=\small, anchor=south east, inner sep=0pt] at ({(\hl+\xmid+0.3)*\u},{(\ylab-0.12)*\u}) {(b)};
\end{tikzpicture}
\caption{Geometric description of a continuum. (a)~A configuration $\conf$ places the reference body $\body$ in the ambient space $\ambientmanifold$, and its deformation gradient $\bm F_\conf$ maps material tangent vectors to tangent vectors at $\conf(X)$. (b)~For a $1$-dimensional body in $\euclideanspace^2$, the second derivative $\partial_\varsigma^2\conf$ splits into a tangential part $\Gamma\,\partial_\varsigma\conf$ and a normal part $\mathrm{II}_\conf\,\bm{n}$ that measures bending.}
\label{fig:continuum_geometry}
\label{fig:second_fundamental_form_1d}
\vspace{-0.2cm}
\end{figure}

Continuum mechanics describes deformable systems, such as elastic solids and soft robots, that roto-translate and deform under applied forces. Their configuration is the position of every material particle and is thus inherently infinite-dimensional. This section briefly introduces the geometric formulation of continuum mechanics on which our framework builds, and we refer to~\citet{marsden_hughes_1983,rashad2023intrinsic-d46} for a complete treatment.\looseness-1

\label{subsubsec:reference_config}
\paragraph{Continuum body.} 
We represent the reference configuration of a continuum system as a compact, orientable smooth manifold $\body$ with boundary $\bodyboundary$, whose points $X\in\body$ label material particles. We endow $\body$ with a reference volume measure $dX$ and a time-independent reference mass density $\density: \body \to \euclideanspace^+$. The body deforms within an ambient space $\ambientmanifold$, taken to be the Euclidean space $\euclideanspace^k$ throughout. Its configurations are smooth embeddings $\conf:\body \to \ambientmanifold$ assigning to each material particle $X\in\body$ a spatial position $\conf(X) \in \ambientmanifold$ (Fig.~\ref{fig:continuum_geometry}a). When $\dim\body = \dim\ambientmanifold$, $\conf$ must additionally be orientation preserving. The material description is Lagrangian: the label $X$ tracks the same material particle and $\conf(X,t)$ gives its spatial trajectory. The embedding ensures injectivity, thereby enforcing non-interpenetration of matter, while the injectivity of its differential prevents the collapse of the material volume.

\label{subsec:sobolev_completion}
\paragraph{Configuration manifold.} 
The configuration manifold of continuum systems is the manifold $\Emb$ of smooth embeddings of $\body$ into $\ambientmanifold$. 
As Fr\'echet manifolds such as $\Emb$~\citep{hirsch1976differential-91d,michor2020geometric-a0c} lack the full analytic machinery of Hilbert manifolds~\citep{hamilton1982inverse-686}, we replace $\Emb$ by its Sobolev completion $\Embs := \{ \conf \in H^s(\body,\ambientmanifold) : \conf \text{ is a } C^1 \text{ embedding} \}$ with $ s>\tfrac{1}{2}\dim\body+1$, as is standard in global analysis and nonlinear elasticity~\citep{ebin1970groups-396,marsden_hughes_1983}. 
By the Sobolev embedding theorem~\citep{adams2003sobolev}, $\Embs$ is an open subset of the Hilbert space $H^s(\body,\euclideanspace^k)$~\citep{ebin1970groups-396,inci2013regularity-4b1}, i.e., a Hilbert manifold with a global chart on which the Lagrangians considered below are smooth~\citep{ebin1970groups-396}. 
When $\dim\body=\dim\ambientmanifold$, the orientation-preserving condition selects a union of connected components of $\Embs$. 
Stored-energy densities that depend on second derivatives, as for lower-dimensional continua, require $s>\frac12\dim\body+2$. We write $\configmanifold = \Emb$ with all statements understood on $\Embs$ for $s$ sufficiently large.

\paragraph{Velocities and forces.} 
The tangent space $\configtangentspace{\conf} \simeq H^s(\body,\euclideanspace^k)$ consists of material velocity fields $\dconf$ assigning to each material particle $X$ its velocity at $\conf(X)$. Cotangent vectors $\tau\in\configcotangentspace{\conf} \simeq H^s(\body,\euclideanspace^k)^*$ are generalized forces, whose pairing $\tau[\delta\conf]$ with a virtual displacement $\delta\conf\in\configtangentspace{\conf}$ is the resulting virtual work. They include distributed forces with a density $f$, acting as $\tau[\delta \conf] = \int_{\body} f(X) \cdot \delta \conf(X) \, dX$, as well as concentrated forces that do not admit a density with respect to $dX$, such as point and boundary forces.

\paragraph{Lagrangian formulation.} 
\label{subsubsec:lagrangian_cm}
A Lagrangian continuum system is a tuple $(\configmanifold,\lagrangian)$ of an infinite-dimensional configuration manifold $\configmanifold = \Emb$ and a Lagrangian functional $\lagrangian: \configtangentbundle \to \euclideanspace$. We consider continuum systems with Lagrangian $\lagrangian(\conf,\dconf) = T(\conf,\dconf)-V(\conf)$. The kinetic energy $T(\conf,\dconf) = \frac{1}{2}\mymetric_{\conf}(\dconf,\dconf)$ is induced by the kinetic-energy metric 
\begin{equation}
\label{eq:kinetic_metric_infinite_dim}
    \mymetric_{\conf}(u,v) = \int_\body \density(X) \, u(X) \cdot v(X) \,dX,
\end{equation}
i.e., the density-weighted $L^2$ inner product. For a density bounded above and away from zero, it is continuous and positive-definite on $H^s$ but not equivalent to its norm, and thus weak (Sec.~\ref{subsubsec:weak_strong_metrics}).
The potential energy functional $V$ is the sum of an internal energy with stored-energy density $W$, i.e., the elastic energy per unit reference volume, and a conservative external potential $U$, e.g., gravity. When $\dim\body = \dim\ambientmanifold$, it reads
\begin{equation}
\label{eq:potential_functional}
        V(\conf) = \int_{\body} W\big(\bm F_{\conf}(X)\big) \,dX + \int_{\body} U\big(X,\conf(X)\big) \,dX,
\end{equation}
where $\bm F_{\conf} = \nabla_X\conf$ is the differential of $\conf$ in material coordinates, known as the deformation gradient (Fig.~\ref{fig:continuum_geometry}), and induces the pullback metric $\metric_\conf = \conf^* \metric_\ambientmanifold = \bm F_\conf^\trsp \bm F_\conf$ of the Euclidean metric $\metric_{\ambientmanifold}$ on the body, characterizing the intrinsic deformation, e.g., stretching and shear. 

With non-conservative forces $\tau \in \configcotangentspace{\conf}$, the weak form~\eqref{eq:field_EL_weak} of~\eqref{eq:potential_functional} becomes, via~\eqref{eq:lagrange_dalembert_principle},
\begin{equation}
\label{eq:weak_form_cm}
    \underbrace{\int_\body \density \, \ddot\conf\cdot \delta\conf \, dX}_{\substack{\text{inertial}}}
    + \underbrace{\int_\body \bm{P}(\bm F_\conf) : \delta \bm F \,dX}_{\substack{\text{internal elastic}}} + \underbrace{\int_\body \frac{\partial U}{\partial \conf}(X,\conf) \cdot \delta \conf \, dX}_{\substack{\text{conservative}}}
    = \underbrace{\tau[\delta\conf]}_{\substack{\text{non-conservative}}},
\end{equation}
where $ \delta \bm F = \nabla_X \delta\conf$ and $\bm{P}$ is the first Piola--Kirchhoff stress tensor, $\bm{P}(\bm F_\conf) = \frac{\partial W}{\partial \bm F}$. 
For sufficiently regular configurations and forces, integrating the elastic term by parts recovers the strong material form of the balance of linear momentum~\citep{marsden_hughes_1983}.

\paragraph{Lower-dimensional continua. } For  $\dim\body < \dim \ambientmanifold$ as for, e.g., strings or membranes, the deformation gradient characterizes stretching and shear through $\metric_\conf$. Instead, bending is encoded in the change of the tangent spaces along the body, i.e., in the second derivatives of the configuration. For a surface in $\euclideanspace^3$ with material coordinates $X = (X^1,X^2)$ and unit normal $\bm{n}$, the Gauss formula decomposes these derivatives into a tangential and a normal part, $\partial_\alpha\partial_\beta\conf = \Gamma^\gamma_{\alpha\beta}\,\partial_\gamma\conf + \mathrm{II}_{\alpha\beta}\,\bm{n}$~\citep{Lee18:RiemannManifold}.
The tangential coefficients carry no information beyond stretching and shear, while the normal coefficients  $\mathrm{II}_{\alpha\beta}=\bm{n}\cdot\partial_\alpha\partial_\beta\conf$ form the second fundamental form $\mathrm{II}_{\conf}$, which measures bending. For a curve in $\euclideanspace^2$ with arc-length coordinate $\varsigma$, stretch $\lambda = \vert\partial_\varsigma \conf\vert$, and curvature $\kappa$, the formula reduces to $\partial_\varsigma^2\conf = \Gamma\,\partial_\varsigma\conf + \mathrm{II}_\conf\,\bm{n}$ with $\Gamma = \partial_\varsigma\lambda/\lambda$ and $\mathrm{II}_\conf = \lambda^2 \kappa$ (Fig.~\ref{fig:second_fundamental_form_1d}b).
Its stored-energy density also depends on bending, $W = W(\bm F_\conf,\nabla_X \bm F_\conf)$, and~\eqref{eq:weak_form_cm} acquires a corresponding term in the internal forces.

\section{Structure-Preserving MOR of Infinite-Dimensional Lagrangian Systems}
\label{sec:strucutre_pres_infinite_dim}

This section introduces our differential-geometric framework for structure-preserving \ac{mor} of Lagrangian systems on infinite-dimensional configuration manifolds. Existing structure-preserving \ac{mor} methods are formulated on finite-dimensional manifolds, so that, for continuum systems, the \ac{rom} is tied to a prior spatial discretization (Secs.~\ref{sec:related_work}--\ref{sec:background}). We instead reduce the continuum system before discretizing it by restricting Hamilton's principle to a finite-dimensional submanifold embedded directly in the infinite-dimensional configuration manifold (Sec.~\ref{subsec:MOR_infinite_dim}). The resulting \ac{rom} is a finite-dimensional Lagrangian system that inherits the variational structure and the energy balance of the \ac{fom} and is agnostic to spatial discretization. We then specialize the framework to continuum mechanics (Sec.~\ref{subsec:structure_preserving_mor_CM}) and show that discretize-then-reduce and Galerkin methods are special cases of it (Sec.~\ref{subsec:rel_to_existing_mor}). Together with a learned embedding and latent dynamics, it yields the \acp{lnf} of Sec.~\ref{sec:LNFs}.

\subsection{MOR of Infinite-Dimensional Lagrangian Systems}
\label{subsec:MOR_infinite_dim}

Taking inspiration from the geometric perspective of~\citet{buchfink2024model-77f} (Sec.~\ref{subsec:structure_pres_rom}), we approximate the trajectories of a Lagrangian system $(\configmanifold, \lagrangian)$ with an infinite-dimensional configuration manifold $\configmanifold$ by those of a finite-dimensional reduced Lagrangian system $(\redmanifold, \redlagrangian)$. A central challenge of this setting is that the kinetic-energy metric $\mymetric$ is generally weak, so that the sharp operator $\sharp_{\mymetric}$, on which finite-dimensional formulations rely to convert the Euler--Lagrange covector into a vector field, is not defined on the whole cotangent bundle. We overcome this by reducing the Euler--Lagrange operator directly in its covector form.

Throughout, $\configmanifold$ is a Hilbert manifold, the Lagrangian $\lagrangian$ and the trajectories are of class $C^2$, and the embeddings are smooth. We additionally assume that \emph{(A1)}~$\configmanifold$ is an open subset of a Hilbert space $\modelspace$, and \emph{(A2)}~the kinetic-energy metric $\mymetric$ does not depend on $\conf$, i.e., it is a fixed continuous inner product on $\modelspace$. Both assumptions hold for the continuum systems of Sec.~\ref{subsec:structure_preserving_mor_CM} and are essential only for the state reduction of Sec.~\ref{subsubsec:reduction}.

\subsubsection{Embedding and reduction maps}
\label{subsubsec:embedding_reduction_inf}

Let $\redmanifold$ be a smooth manifold of finite dimension $d$ and $\pointembedding: \redmanifold \to \configmanifold$ a smooth embedding, whose image $\pointembedding(\redmanifold)$ is the set of configurations retained by the \ac{rom}. As in Sec.~\ref{subsec:structure_pres_rom}, reduced states in $\redtangentbundle$ are embedded by the tangent lift $\embedding(\checkq,\dcheckq) = (\pointembedding(\checkq), d\pointembedding\vert_{\checkq} \dcheckq)$ and full-order states are reduced by a state reduction $\reduction: \configtangentbundle \to \redtangentbundle$, $\reduction(\conf,\dconf) = \bigl(\pointreduction(\conf),\, \tanred\vert_{\conf}\,\dconf\bigr)$, 
composed of a point reduction $\pointreduction: \configmanifold \to \redmanifold$ and a tangent-vector reduction $\tanred\vert_{\conf}: \configtangentspace{\conf} \to \redtangentspace{\pointreduction(\conf)}$ satisfying
\begin{equation}
\label{eq:projection_property_inf}
    \pointreduction \circ \pointembedding = \operatorname{id}_{\redmanifold}, \qquad \tanred\big\vert_{\pointembedding(\checkq)} \circ d\pointembedding\big\vert_{\checkq} = \operatorname{id}_{\redtangentspace{\checkq}} \quad \forall \checkq \in \redmanifold,
\end{equation}
i.e., the first projection property $\reduction \circ \embedding = \operatorname{id}_{\redtangentbundle}$ of~\eqref{eq:projection_property}. 
These definitions carry over from the finite-dimensional setting because $\redmanifold$ remains finite-dimensional. As the image of $d\pointembedding\vert_{\checkq}$ is finite-dimensional and hence closed, an injective differential suffices for $\pointembedding$ to be an immersion (Sec.~\ref{subsec:smooth_maps}). In turn, the pullback $\pointembedding^*\mymetric$ of the weak kinetic-energy metric $\mymetric$ is strong on $\redmanifold$, so that the reduced mass matrix is invertible and the adjoint~\eqref{eq:adjoint} exists (Sec.~\ref{subsubsec:pullback}). The pullback of functions and covectors involves no metric and is thus unaffected by the dimension of $\configmanifold$.

Two aspects differ from the finite-dimensional setting. First, the smoothness of $\pointembedding$ refers to the topology of $\configmanifold$, which is stronger than that induced by the kinetic-energy metric. The tangent fields $\partial_i\pointembedding(\checkq)$ must therefore lie in the model space $\modelspace$, i.e., have the spatial regularity required by the Lagrangian. Second, the Euler--Lagrange vector field $\bm{X}$ of Sec.~\ref{subsec:structure_pres_rom} is not defined on all of $\configtangentbundle$, as solving the Euler--Lagrange equations for the acceleration requires $\sharp_{\mymetric}$. This affects the interpretation of the \ac{rom}, not its construction. In finite dimensions, \citet{buchfink2024model-77f} show that the vector field of the pullback Lagrangian $\redlagrangian = \lagrangian\circ\embedding$ is the generalized manifold Galerkin reduction $\check{\bm{X}} = \tantanred\,\bm{X}$ of the full-order one, evaluated at embedded states. 
For a weak metric, the maps composing $\tantanred$, namely $\flat_{\mymetric}$, $(d\pointembedding\vert_{\checkq})^*$, and $\sharp_{\check{\mymetric}}$, exist, but the vector field $\bm{X}$ does not. Although we also derive the reduced dynamics through the embedding (Sec.~\ref{subsubsec:reduced_hamilton}), we express them via the Euler--Lagrange covector instead of the vector field $\bm{X}$. 
The reduced Euler--Lagrange operator~\eqref{eq:reduced_EL_covector} is obtained from $\tantanred\,\bm{X}$ by canceling $\flat_{\mymetric}\circ\sharp_{\mymetric}$, is defined for all embedded states, and coincides with the reduction of $\bm{X}$ wherever $\bm{X}$ exists. As in finite dimensions, the state reduction $\reduction$ only maps full-order states, e.g., initial conditions and training data, to reduced ones (Sec.~\ref{subsubsec:reduction}).

\subsubsection{Reduced Hamilton's principle}
\label{subsubsec:reduced_hamilton}

By Hamilton's principle, the \ac{fom} trajectories are the curves $\conf(t) \in \configmanifold$ that satisfy the Euler--Lagrange equations in covector form~\eqref{eq:el_covector}, i.e., $\ELop(\conf,\dconf,\ddot{\conf}) \!=\! \ELop(\lifttwo{\conf}) \!=\! 0$. As the \ac{rom} can only represent trajectories lying in the embedded submanifold $\pointembedding(\redmanifold)$ and perturbations tangent to it, we restrict Hamilton's principle to embedded trajectories and variations.

Let $\checkq:\mathcal{I}\to\redmanifold$ be a reduced trajectory and $\conf=\pointembedding\circ\checkq$ its image in $\configmanifold$. By the chain rule, its tangent lift and its second-order lift, on which $\ELop$ is evaluated, are 
\begin{align}
\label{eq:embedded_tangent_lift}
    \mathcal{T}^1\pointembedding (\liftone{\checkq}) &= \liftone{(\pointembedding\circ\checkq)} = \bigl(\pointembedding(\checkq),\,d\pointembedding\vert_{\checkq}\dcheckq\bigr) = \embedding(\liftone{\checkq}),
    \\
\label{eq:embedded_tangent_lift2}
    \mathcal{T}^2\pointembedding (\lifttwo{\checkq}) &= \lifttwo{(\pointembedding\circ\checkq)} = \bigl(\pointembedding(\checkq),\; d\pointembedding\vert_{\checkq}\,\dcheckq,\; d\pointembedding\vert_{\checkq}\,\ddot{\checkq} + D^2\pointembedding\vert_{\checkq}[\dcheckq,\dcheckq]\bigr),
\end{align}
where all quantities are evaluated at $\checkq=\checkq(t)$.
The term $D^2 \pointembedding \vert_{\checkq}[\dcheckq,\dcheckq] = \partial_j \partial_k \pointembedding\,\dot{\check q}^j \dot{\check q}^k$ is the acceleration required to remain on $\pointembedding(\redmanifold)$. By~\emph{(A1)}, \eqref{eq:embedded_tangent_lift}--\eqref{eq:embedded_tangent_lift2} hold without a chart of $\configmanifold$, as the last entry of~\eqref{eq:embedded_tangent_lift2} is the second time derivative of the curve $\pointembedding\circ\checkq$ in $\modelspace$. Only its split into two terms depends on the chosen coordinates on $\redmanifold$.

\def\EVlo{0.45}\def\EVhi{2.55}   %
\def\EVn{0.7}                  %
\pgfmathdeclarefunction*{hh}{2}{\pgfmathparse{0.8*sin(deg(1.1*#1))*cos(deg(0.9*#2))+0.15*#2}}
\pgfmathdeclarefunction*{hu}{2}{\pgfmathparse{0.88*cos(deg(1.1*#1))*cos(deg(0.9*#2))}}
\pgfmathdeclarefunction*{hv}{2}{\pgfmathparse{-0.72*sin(deg(1.1*#1))*sin(deg(0.9*#2))+0.15}}
\pgfmathdeclarefunction*{cu}{1}{\pgfmathparse{0.4+3.2*#1}}
\pgfmathdeclarefunction*{cv}{1}{\pgfmathparse{1.0+1.0*#1+0.3*sin(deg(2*pi*#1))}}

\begin{figure}[t]
\centering %
\colorlet{EmbCurve}{lnfInk!80}              %
\colorlet{EmbLabel}{lnfReduced}             %
\colorlet{EmbEdge}{lnfReducedBase!45}       %
\colorlet{EmbPatchEdge}{lnfReduced}         %
\colorlet{EmbPatchFill}{lnfReducedFill}     %
\colorlet{EmbSurfLow}{lnfReducedBase!16}    %
\colorlet{EmbSurfHigh}{lnfReducedBase!4}    %
\colorlet{TanFill}{lnfReducedBase!24}       %
\colorlet{TanEdge}{lnfReduced}              %
\colorlet{TanArrow}{lnfTangent}             %
\colorlet{NotArrow}{lnfForbidden}           %
\colorlet{NotLabel}{lnfForbidden}           %
\colorlet{QLabel}{lnfFull}                  %
\begin{tikzpicture}[>=Stealth, lbl/.style={font=\small, inner sep=1.5pt}]
\pgfmathsetmacro{\us}{2.0}\pgfmathsetmacro{\vs}{1.5}
\pgfmathsetmacro{\zs}{hh(\us,\vs)}\pgfmathsetmacro{\hus}{hu(\us,\vs)}\pgfmathsetmacro{\hvs}{hv(\us,\vs)}
\pgfmathsetmacro{\nl}{sqrt(1+\hus*\hus+\hvs*\hvs)}
\def\Qx{0.5}\def\Qy{3}\def\Qz{-3.0}\def\Ql{0.5}
\begin{axis}[name=full, at={(5.0cm,0.3cm)}, anchor=west, view={-25}{44}, width=9.4cm, height=6.6cm, hide axis, clip=false,
    xmin=-0.1, xmax=4.1, ymin=\EVlo-0.1, ymax=\EVhi+0.1, zmin=-0.9, zmax=1.7]
    \addplot3[surf, shader=interp, samples=33, samples y=25, domain=0:4, y domain=\EVlo:\EVhi, point meta=z,
        colormap={embsurf}{color=(EmbSurfLow) color=(EmbSurfHigh)}] {hh(x,y)};
    \addplot3[EmbEdge, thin, domain=0:4, samples=30, samples y=1] ({x},{\EVlo},{hh(x,\EVlo)});
    \addplot3[EmbEdge, thin, domain=0:4, samples=30, samples y=1] ({x},{\EVhi},{hh(x,\EVhi)});
    \addplot3[EmbEdge, thin, domain=\EVlo:\EVhi, samples=30, samples y=1] ({0},{x},{hh(0,x)});
    \addplot3[EmbEdge, thin, domain=\EVlo:\EVhi, samples=30, samples y=1] ({4},{x},{hh(4,x)});
    \node[lbl, EmbLabel, anchor=north west] at (axis cs:4.0,\EVlo,{hh(4,\EVlo)}) {$\pointembedding(\redmanifold)$};
    \node[lbl, QLabel, anchor=north east] at (axis cs:0.0,\EVlo,{hh(0,\EVlo)-0.15}) {$\configmanifold$};
    \addplot3[fill=TanFill, fill opacity=0.85, draw=TanEdge] coordinates {
        ({\us-0.9},{\vs-0.8},{\zs-0.9*\hus-0.8*\hvs}) ({\us+0.9},{\vs-0.8},{\zs+0.9*\hus-0.8*\hvs})
        ({\us+0.9},{\vs+0.8},{\zs+0.9*\hus+0.8*\hvs}) ({\us-0.9},{\vs+0.8},{\zs-0.9*\hus+0.8*\hvs})
        ({\us-0.9},{\vs-0.8},{\zs-0.9*\hus-0.8*\hvs})};
    \node[lbl, TanEdge, anchor=north west, xshift=-4pt] at (axis cs:{\us+0.9},{\vs-0.8},{\zs+0.9*\hus-0.8*\hvs}) {$\mathcal{T}_{\conf}\pointembedding(\redmanifold)$};
    \foreach \e in {-0.5,0.5}{
        \addplot3[EmbCurve, densely dashed, thick, domain=0:1, samples=40, samples y=1]
            ({cu(x)},{cv(x)+\e*sin(deg(pi*x))},{hh(cu(x),cv(x)+\e*sin(deg(pi*x)))});
    }
    \addplot3[NotArrow, densely dotted, very thick, domain=0:1, samples=40, samples y=1]
        ({cu(x)-\EVn*sin(deg(pi*x))*hu(cu(x),cv(x))/sqrt(1+hu(cu(x),cv(x))^2+hv(cu(x),cv(x))^2)},
         {cv(x)-\EVn*sin(deg(pi*x))*hv(cu(x),cv(x))/sqrt(1+hu(cu(x),cv(x))^2+hv(cu(x),cv(x))^2)},
         {hh(cu(x),cv(x))+\EVn*sin(deg(pi*x))/sqrt(1+hu(cu(x),cv(x))^2+hv(cu(x),cv(x))^2)});
    \node[lbl, NotLabel, anchor=south] at (axis cs:2.0,1.5,{\zs+\EVn/\nl+0.42}) {not admissible};
    \addplot3[EmbCurve, line width=1.4pt, domain=0:1, samples=40, samples y=1] ({cu(x)},{cv(x)},{hh(cu(x),cv(x))});
    \fill (axis cs:0.4,1.0,{hh(0.4,1.0)}) circle (1.6pt) node[lbl, below left] {$\conf(t_0)$};
    \fill (axis cs:3.6,2.0,{hh(3.6,2.0)}) circle (1.6pt) node[lbl, above right] {$\conf(t_1)$};
    \foreach \t in {0.3,0.5,0.7}{
        \pgfmathsetmacro{\uu}{cu(\t)}\pgfmathsetmacro{\vv}{cv(\t)}\pgfmathsetmacro{\zz}{hh(\uu,\vv)}
        \pgfmathsetmacro{\aa}{0.5*sin(deg(pi*\t))}\pgfmathsetmacro{\bb}{\t==0.5 ? \EVn : 0}\pgfmathsetmacro{\hvv}{hv(\uu,\vv)}
        \pgfmathsetmacro{\huu}{hu(\uu,\vv)}\pgfmathsetmacro{\nn}{sqrt(1+\huu*\huu+\hvv*\hvv)}
        \edef\tmp{\noexpand\draw[->, thick, TanArrow] (axis cs:\uu,\vv,\zz) -- (axis cs:\uu,{\vv+\aa},{\zz+\aa*\hvv});
            \ifdim\bb pt>0pt \noexpand\draw[->, thick, NotArrow] (axis cs:\uu,\vv,\zz) -- (axis cs:{\uu-\bb*\huu/\nn},{\vv-\bb*\hvv/\nn},{\zz+\bb/\nn});\fi}\tmp
    }
    \pgfmathsetmacro{\ua}{cu(0.3)}\pgfmathsetmacro{\va}{cv(0.3)+0.5*sin(deg(pi*0.3))}\pgfmathsetmacro{\za}{hh(\ua,\va)}
    \node[lbl, TanArrow, anchor=east, xshift=-25pt, yshift=3pt] at (axis cs:\ua,\va,\za) {$\delta\conf(t)$};
    \fill (axis cs:\us,\vs,\zs) circle (1.6pt);
    \node[lbl, below=15pt] at (axis cs:\us,\vs,\zs) {$\conf(t)$};
\end{axis}
\begin{scope}[shift={(0,-1.2)}, x=1.0cm, y=1.0cm]
    \fill[EmbPatchFill] (0,\EVlo) rectangle (4,\EVhi);
    \draw[EmbPatchEdge] (0,\EVlo) rectangle (4,\EVhi);
    \node[lbl, EmbPatchEdge, anchor=south west] at (0.05,\EVhi) {$\redmanifold$};
    \foreach \e in {-0.5,0.5}{
        \draw[EmbCurve, densely dashed, thick, domain=0:1, samples=40] plot ({cu(\x)},{cv(\x)+\e*sin(deg(pi*\x))});
    }
    \draw[EmbCurve, line width=1.3pt, domain=0:1, samples=40] plot ({cu(\x)},{cv(\x)});
    \fill (0.4,1.0) circle (1.5pt); \fill (3.6,2.0) circle (1.5pt);
    \foreach \t in {0.3,0.5,0.7}{
        \draw[->, thick, TanArrow] ({cu(\t)},{cv(\t)}) -- ({cu(\t)},{cv(\t)+0.5*sin(deg(pi*\t))});
    }
    \node[lbl, TanArrow, anchor=south east] at (1.95,2) {$\delta\checkq(t)$};
    \fill (2.0,1.5) circle (1.5pt);
    \node[lbl, below right=1pt] at (2.0,1.5) {$\checkq(t)$};
\end{scope}
\draw[->, thick, lnfEmbedding] (4.1,0.75) to[bend left=18] node[lbl, above] {$\pointembedding$} ($(full.west)+(1.0cm,0.75cm)$);
\end{tikzpicture}
\caption{Embedded variations. \emph{Left}: a reduced curve $\checkq(t)$ on $\redmanifold$, its fixed-endpoint variations, dashed, and the variation field $\delta\checkq(t)$. \emph{Right}: the embedding $\pointembedding$ maps them to curves on the embedded surface $\pointembedding(\redmanifold)$ and to the variation field $\delta\conf(t)=d\pointembedding\vert_{\checkq(t)}\delta\checkq(t)$, which is everywhere tangent to $\pointembedding(\redmanifold)$, as shown by the tangent plane at $\conf(t)$. Variations that leave $\pointembedding(\redmanifold)$, dotted, are not admissible.}
\label{fig:embedded_variations}
\end{figure}

Restricting Hamilton's principle to $\pointembedding(\redmanifold)$ requires characterizing the variations that are compatible with the embedding, i.e., that keep the perturbed trajectory on $\pointembedding(\redmanifold)$. Such variations are generated by variations of the reduced trajectory $\checkq$, i.e., by smooth families $\check{\vartheta}:\mathcal{I} \times(-\epsilon_0,\epsilon_0) \to \redmanifold$ with $\check{\vartheta}(t,0) = \checkq(t)$ and an associated endpoint-fixed infinitesimal variation $\delta \checkq(t) = \partial_\epsilon \check{\vartheta}(t,\epsilon)\vert_{\epsilon=0}$, $\delta \checkq(t_0) = \delta \checkq(t_1) = 0$ (Fig.~\ref{fig:embedded_variations}).
The composition $\vartheta := \pointembedding \circ \check{\vartheta}$ is a variation of $\conf$ whose curves lie in $\pointembedding(\redmanifold)$, which we call an embedded variation. By the chain rule, its infinitesimal variation and that of its tangent lift $\delta \liftone{\conf} = (\delta\conf,\delta\dconf)$ are 
\begin{equation}
\label{eq:reduced_embedded_variation}
    \delta \conf(t) = \left. \partial_\epsilon \vartheta(t,\epsilon) \right|_{\epsilon=0} = d\pointembedding \vert_{\checkq(t)} \, \delta \checkq(t)
    \quad \text{with} \quad
    \delta\liftone{\conf} = d\embedding \vert_{\liftone{\checkq}} \, \delta\liftone{\checkq},
    \quad \text{and} \quad
    \delta \dconf = \frac{d}{dt}\delta\conf,
\end{equation}
where $\delta \conf \in \mathcal{T}_{\conf} \pointembedding(\redmanifold) = \operatorname{Range} \bigl (d\pointembedding\vert_{\checkq} \bigr) = \operatorname{Span} \left\{\partial_1 \pointembedding(\checkq), \ldots, \partial_d \pointembedding(\checkq) \right\}$ inherits the endpoint conditions. 
Since $d\pointembedding\vert_{\checkq}$ is injective, $\mathcal{T}_{\conf} \pointembedding(\redmanifold)$ is a $d$-dimensional subspace of the infinite-dimensional space of admissible virtual displacements $\configtangentspace{\conf}$. 

We define the embedded residual as the Euler--Lagrange operator of the \ac{fom} evaluated along the embedded trajectory $\ELop_{\pointembedding} (\lifttwo{\checkq}) := \ELop(\mathcal{T}^2 \pointembedding (\lifttwo{\checkq}))  
    \in \configcotangentspace{\pointembedding(\checkq)}$.
The first variation~\eqref{eq:first_variation_intrinsic} of the full-order action at an embedded trajectory and along an embedded variation~\eqref{eq:reduced_embedded_variation} is then\looseness-1
\begin{equation}
\label{eq:reduced_first_variation}
    \delta \mathcal S (\pointembedding \circ \checkq) =-\int_{t_0}^{t_1} \ELop_{\pointembedding}(\lifttwo{\checkq}) \left[ d\pointembedding\vert_{\checkq}\delta\checkq
    \right]dt = -\int_{t_0}^{t_1} \big( (d\pointembedding\vert_{\checkq})^* \ELop_{\pointembedding}(\lifttwo{\checkq}) \big)[\delta\checkq]\,dt,
\end{equation}
where $(d\pointembedding\vert_{\checkq})^*: \configcotangentspace{\pointembedding(\checkq)} \to \redcotangentspace{\checkq}$ is the pullback~\eqref{eq:pullback} of covectors, which replaces the infinite-dimensional pairing by a finite-dimensional one.

An embedded curve is in general not a trajectory of the \ac{fom}, so that its action cannot be stationary with respect to arbitrary variations. Instead of projecting the full-order equations of motion, we require the \ac{rom} itself to obey Hamilton's principle, restricted to trajectories it can represent, i.e., stationarity with respect to embedded variations~\eqref{eq:reduced_embedded_variation} only. 

\begin{resultbox}
\begin{proposition}[Reduced Hamilton's principle]
\label{prop:reduced_hamilton}
Let $(\configmanifold,\lagrangian)$ be a Lagrangian system on a Hilbert manifold with $\lagrangian$ of class $C^2$, and $\pointembedding:\redmanifold\to\configmanifold$ a smooth embedding of a finite-dimensional manifold. The action of an embedded curve $\pointembedding\circ\checkq$ is stationary with respect to all embedded variations~\eqref{eq:reduced_embedded_variation}, i.e.,~\eqref{eq:reduced_first_variation} vanishes for all endpoint-fixed $\delta\checkq$, if and only if
\begin{equation}
\label{eq:reduced_EL_covector}
    \check{\ELop}(\checkq,\dcheckq,\ddot{\checkq}) := (d\pointembedding \vert_{\checkq})^* \ELop_{\pointembedding}(\checkq,\dcheckq,\ddot{\checkq})=0 \;\in\; \redcotangentspace{\checkq}.
\end{equation}
Moreover, \eqref{eq:reduced_EL_covector} is the Euler--Lagrange equations of the reduced Lagrangian system $(\redmanifold,\redlagrangian)$ with pullback Lagrangian $\redlagrangian = \lagrangian\circ\embedding$, i.e.,
\begin{equation}
\label{eq:EL_commutation}
    \check{\ELop}_{\redlagrangian}(\checkq,\dcheckq,\ddot{\checkq}) = (d\pointembedding\vert_{\checkq})^* \, \ELop \bigl(\mathcal{T}^2 \pointembedding(\checkq,\dcheckq,\ddot{\checkq}) \bigr),
    \quad \text{equivalently,} \quad
    \check{\ELop}_{\redlagrangian} = (d\pointembedding)^* \circ \ELop \circ \mathcal{T}^2 \pointembedding = \check{\ELop} .
\end{equation}
As both statements are formulated in covector form, they do not require the sharp operator $\sharp_\mymetric$ to identify covectors with vectors and thus hold for weak kinetic-energy metrics $\mymetric$ on $\configmanifold$.\looseness-1
\end{proposition}
\end{resultbox}
\begin{proof}
The first statement follows from applying the fundamental lemma of the calculus of variations on $\redmanifold$ to~\eqref{eq:reduced_first_variation}.
Then,~\eqref{eq:EL_commutation} follows from the fact that, by~\eqref{eq:embedded_tangent_lift}, the action of the reduced Lagrangian system $(\redmanifold,\redlagrangian)$ is the full-order action restricted to embedded curves, i.e.,\looseness-1
\begin{equation}
\label{eq:red_action}
    \check{\mathcal{S}}(\checkq) = \int_{t_0}^{t_1} \redlagrangian(\liftone{\checkq}) \, dt = \int_{t_0}^{t_1} \lagrangian \bigl( \embedding(\liftone{\checkq}) \bigr) \, dt = \int_{t_0}^{t_1} \lagrangian \left( \liftone{(\pointembedding \circ \checkq)} \right) \, dt = \mathcal{S}(\pointembedding\circ\checkq),
\end{equation}
so that the first variation of $\check{\mathcal{S}}$ along $\delta\checkq$ is given by~\eqref{eq:reduced_first_variation}. Since $(\redmanifold,\redlagrangian)$ is itself a finite-dimensional Lagrangian system with $\redlagrangian$ of class $C^2$, this first variation is also given by~\eqref{eq:first_variation_intrinsic} with the Euler--Lagrange operator $\check{\ELop}_{\redlagrangian}$ of $\redlagrangian$, computed directly on $\redmanifold$. 
Equating both expressions for all endpoint-fixed variations $\delta\checkq$ and all curves $\checkq$, whose lifts cover $\mathcal{T}^2\redmanifold$, yields~\eqref{eq:EL_commutation}, i.e., the Euler--Lagrange operator commutes with pullbacks by embeddings. 
\end{proof}

In coordinates,~\eqref{eq:reduced_EL_covector} consists of $d$ scalar equations $\check{\ELop}_i = \ELop_{\pointembedding}[\partial_i\pointembedding] = 0$, obtained by testing the embedded residual against the tangent fields of the embedding.
Equivalently, the full-order residual vanishes along the directions that the \ac{rom} can represent,\looseness-1
\begin{equation}
\label{eq:reduction_cov_equivalence}
    \ELop_{\pointembedding} [\delta \conf] = 0 \quad \forall\,\delta\conf \in \mathcal{T}_{\pointembedding(\checkq)}\pointembedding(\redmanifold) \qquad \Longleftrightarrow \qquad \check{\ELop} [\delta \checkq] = 0 \quad \forall \delta\checkq \in \redtangentspace{\checkq},
\end{equation}
with $\ELop_{\pointembedding} \neq 0$ in general.
The two sides in~\eqref{eq:EL_commutation} play complementary roles. The left-hand side shows that the \ac{rom} is a Lagrangian system, to which the structural properties of Lagrangian mechanics apply (Sec.~\ref{subsubsec:energy_balance}). The right-hand side shows that the \ac{rom} is obtained by reducing the \ac{fom}'s covector $\ELop$, enabling extensions to non-conservative forces (Sec.~\ref{subsubsec:external_forces}).
Proposition~\ref{prop:reduced_hamilton} extends the result of~\citet{buchfink2024model-77f} to infinite-dimensional configuration manifolds, and is the nonlinear, infinite-dimensional counterpart of the classical statement that a Lagrangian system subject to ideal holonomic constraints is the Lagrangian system of the restricted Lagrangian~\citep{marsden1999introduction-a1e,lall2003structure-preserving-3f0}. Physically, the \ac{rom} is the \ac{fom} subject to the ideal holonomic constraint $\conf(t)\in\pointembedding(\redmanifold)$: by~\eqref{eq:reduction_cov_equivalence}, the residual $\ELop_{\pointembedding}$ acts as the reaction force that keeps the trajectory on the embedded submanifold and performs no virtual work on the embedded virtual displacements.

\subsubsection{External and dissipative forces}
\label{subsubsec:external_forces}
The reduction extends to non-conservative systems via the Lagrange--d'Alembert principle~\eqref{eq:lagrange_dalembert_principle}. We consider external generalized forces $\tau \in \configcotangentspace{\conf}$, e.g., actuation, contact, or boundary loads, which may depend on the state and on time and inject or extract energy through their work. We also consider internal dissipation, e.g., viscous damping, which continuously removes energy from the system, and model it through a Rayleigh dissipation functional $\mathcal{R}: \configtangentbundle \to \euclideanspace_{\geq0}$ and the dissipative force that it generates, i.e.,
\begin{equation}
\label{eq:rayleigh}
    \mathcal{R}(\conf,\dconf) = \frac12\,\mathcal{D}_{\conf}(\dconf,\dconf),
    \qquad
    \tau_{\mathcal{R}}(\conf,\dconf) = - D_{\dconf} \mathcal{R}(\conf,\dconf) = - \mathcal{D}_\conf(\dconf,\cdot) \in \configcotangentspace{\conf},
\end{equation}
where $\mathcal{D}_\conf$ is a continuous, symmetric positive semi-definite bilinear form on $\configtangentspace{\conf}$~\citep{bullo2005geometric-054}. 
Rayleigh dissipation describes forces that are linear in the velocity, e.g., linear viscous material damping and velocity-proportional drag. It dissipates the power $-\tau_{\mathcal{R}}[\dconf] = 2 \mathcal{R}(\conf,\dconf) \geq 0$, so that the system is passive with respect to the external forces. The forced Euler--Lagrange equations~\eqref{eq:forced_EL_background} then become
\begin{equation}
\label{eq:EL_dissipative}
    \ELop(\conf,\dconf, \ddconf) + D_{\dconf}\mathcal{R}(\conf, \dconf) = \tau.
\end{equation}

The reduction of both types of forces is given by the following result.
\begin{resultbox}
\begin{proposition}[Reduced forces and dissipation]
\label{prop:reduced_forces}
Under the assumptions of Proposition~\ref{prop:reduced_hamilton}, let the \ac{fom} be subject to external forces $\tau\in\configcotangentspace{\conf}$ and to a Rayleigh dissipation functional $\mathcal{R}$~\eqref{eq:rayleigh}. Restricting the Lagrange--d'Alembert principle to embedded curves and variations yields the Lagrangian \ac{rom} with forced reduced Euler--Lagrange equations
\begin{equation}
\label{eq:reduced_forced_dissipative}
    \check{\ELop}(\checkq,\dcheckq,\ddot{\checkq}) + D_{\dcheckq} \check{\mathcal{R}}(\checkq,\dcheckq) = \check{\bmtau},
    \qquad
    \check{\bmtau} = (d\pointembedding\vert_{\checkq})^* \tau,
    \qquad
    \check{\mathcal{R}} = \mathcal{R} \circ \embedding,
\end{equation}
where $\check{\mathcal{R}}(\checkq,\dcheckq) = \tfrac12 \check{\mathcal{D}}_{\checkq}(\dcheckq,\dcheckq)$ is again a Rayleigh dissipation functional, with a symmetric positive semi-definite damping form $\check{\mathcal{D}} = \pointembedding^* \mathcal{D}$.
\end{proposition}
\end{resultbox}
\begin{proof}
By definition of the pullback~\eqref{eq:pullback}, the virtual work of $\tau$ on the embedded variation~\eqref{eq:reduced_embedded_variation} is
$ \int_{t_0}^{t_1} \tau[d\pointembedding\vert_{\checkq(t)} \, \delta\checkq(t)] \, dt = \int_{t_0}^{t_1} \big( (d\pointembedding\vert_{\checkq(t)})^* \tau \big) [\delta\checkq(t)] \, dt$.
Together with the first variation~\eqref{eq:reduced_first_variation} on $\redmanifold$, the Lagrange--d'Alembert principle restricted to embedded variations yields $\check{\ELop}(\checkq,\dcheckq,\ddot{\checkq}) = (d\pointembedding\vert_{\checkq})^* \tau = \check{\bmtau}$. The dissipative force $\tau_{\mathcal{R}}$~\eqref{eq:rayleigh} is itself a generalized force and is thus reduced by the same pullback, which adds the term $(d\pointembedding \vert_{\checkq})^* D_{\dconf} \mathcal{R}(\embedding(\checkq,\dcheckq))$ to the left-hand side. It remains to show that this term is generated by $\check{\mathcal{R}} = \mathcal{R} \circ \embedding$.
By definition, $\check{\mathcal{R}}(\checkq,\dcheckq) = \tfrac12 \mathcal{D}_{\pointembedding(\checkq)}(d\pointembedding\vert_{\checkq}\dcheckq, d\pointembedding\vert_{\checkq}\dcheckq) = \tfrac12 (\pointembedding^*\mathcal{D})_{\checkq}(\dcheckq,\dcheckq)$, where $\pointembedding^* \mathcal{D}$ is symmetric positive semi-definite as $\mathcal{D}$. Since the velocity component of the embedding $\embedding$ is linear in $\dcheckq$, the chain rule gives $(d\pointembedding \vert_{\checkq})^* D_{\dconf} \mathcal{R}(\embedding(\checkq,\dcheckq)) = D_{\dcheckq} \check{\mathcal{R}}(\checkq,\dcheckq)$, which yields~\eqref{eq:reduced_forced_dissipative}.
\end{proof}
The same pullback thus reduces the Euler--Lagrange residual and the external forces, in line with their interpretation as covectors paired with virtual displacements to yield virtual work.\looseness-1

\subsubsection{Energy balance} 
\label{subsubsec:energy_balance} 
The energy of an autonomous Lagrangian is $\mathcal E(\conf,\dconf) = D_{\dconf}\lagrangian(\conf,\dconf)[\dconf] - \lagrangian(\conf,\dconf)$. Differentiating along a sufficiently regular curve and using~\eqref{eq:ELOP_functional} gives $\frac{d}{dt}\mathcal{E}(\conf,\dconf) = \ELop(\conf,\dconf,\ddconf)[\dconf]$~\citep{marsden1999introduction-a1e}. It becomes the power balance $\frac{d}{dt}\mathcal E = \tau[\dconf] - 2 \mathcal{R}(\conf,\dconf)$ along trajectories of~\eqref{eq:EL_dissipative}. 
The \ac{rom} inherits this balance as a consequence of its Lagrangian structure.
\begin{resultbox}
\begin{proposition}[Reduced energy balance]
\label{prop:energy_balance}
Under the assumptions of Proposition~\ref{prop:reduced_forces} and for an autonomous Lagrangian, the energy of the \ac{rom}~\eqref{eq:reduced_forced_dissipative} is the pullback of the energy of the \ac{fom},
\begin{equation}
\label{eq:red_energy}
    \check{\mathcal{E}}(\checkq,\dcheckq) = (\mathcal{E} \circ \embedding) (\checkq,\dcheckq) = \mathcal{E} \bigl( \pointembedding(\checkq), d\pointembedding\vert_{\checkq}\dcheckq \bigr),
\end{equation}
and satisfies $ \frac{d}{dt}\check{\mathcal{E}} = \tau[ d\pointembedding\vert_{\checkq}\dcheckq] - 2 \check{\mathcal{R}} \bigl(\checkq,\dcheckq\bigr)$. 
In particular, $\check{\mathcal{E}}$ is non-increasing in the absence of external forces, and conserved if, in addition, there is no dissipation.
\end{proposition}
\end{resultbox}
\begin{proof}
As the velocity component of the embedding $\embedding$ is linear in $\dcheckq$, the chain rule gives $D_{\dcheckq}\redlagrangian(\checkq,\dcheckq)[\dcheckq] = D_{\dconf}\lagrangian(\embedding(\checkq,\dcheckq))[d\pointembedding\vert_{\checkq}\dcheckq]$, so that the energy of $\redlagrangian$ is $\check{\mathcal{E}} = \mathcal{E} \circ \embedding$. 
Applying the energy balance of the \ac{fom} to the reduced Lagrangian system $(\redmanifold,\redlagrangian)$ along the solutions of~\eqref{eq:reduced_forced_dissipative}, with $D_{\dcheckq}\check{\mathcal{R}}[\dcheckq] = 2\check{\mathcal{R}}$ as $\check{\mathcal{R}}$ is quadratic in the velocity, gives $\frac{d}{dt}\check{\mathcal{E}} = \check{\ELop}[\dcheckq] = \check{\bmtau}[\dcheckq] - D_{\dcheckq}\check{\mathcal{R}}[\dcheckq] = \tau[d\pointembedding\vert_{\checkq}\dcheckq] - 2\check{\mathcal{R}}$. The last statement follows from $\check{\mathcal{R}} \geq 0$.
\end{proof}
Note that the energy is the only invariant inherited for an arbitrary embedding. By Noether's theorem~\citep{marsden1999introduction-a1e}, a momentum map of the \ac{fom} is conserved by the \ac{rom} if the embedded submanifold $\pointembedding(\redmanifold)$ is invariant under the corresponding symmetry group, a condition that a learned embedding does not satisfy in general.

\subsubsection{Coordinate expressions of the reduced equations} 
\label{subsubsec:reduced equations}

We now express the reduced Euler--Lagrange equations~\eqref{eq:reduced_forced_dissipative} in local coordinates $\checkbmq=(\check q^1,\ldots,\check q^d)$ on $\redmanifold$. 
With $\partial_i\pointembedding(\checkbmq) := \partial\pointembedding(\checkbmq) / \partial\check q^i \in \configtangentspace{\pointembedding(\checkbmq)}$, $i=1,\ldots,d$, the tangent fields of the embedding, the velocity of an embedded trajectory is $\dconf = \partial_i \pointembedding(\checkbmq) \, \dot{\check q}^i$, and an embedded variation is $\delta\conf = \partial_i \pointembedding(\checkbmq) \, \delta\check q^i$ with spatial gradient $\nabla_X\delta\conf = \nabla_X \bigl(\partial_i \pointembedding(\checkbmq)\bigr)\,\delta\check q^i$.

For Lagrangians generated by a density~\eqref{eq:lagrangian_density}, the reduced Lagrangian is obtained via the pullback through the lifted embedding by evaluating the density on the reconstructed field,\looseness-1
\begin{equation}
\label{eq:red_lagrangian_density}
    \redlagrangian(\checkbmq,\dcheckbmq) = \int_{\Omega} L\big(X, \pointembedding(\checkbmq), \nabla_X \pointembedding(\checkbmq), d\pointembedding\vert_{\checkbmq} \dcheckbmq \big) dX.
\end{equation}
Inserting the embedded variations into the weak form~\eqref{eq:field_EL_weak} gives %
\begin{equation}
\label{eq:red_EL_density}
    \check{\ELop}_i
    = \int_\Omega \left[
        \frac{d}{dt} \left( \frac{\partial L}{\partial\dconf} \right) \cdot \partial_i\pointembedding(\checkbmq)
        - \frac{\partial L}{\partial\conf} \cdot \partial_i\pointembedding(\checkbmq)
        - \frac{\partial L}{\partial(\nabla_X\conf)} : \left( \nabla_X \partial_i\pointembedding(\checkbmq) \right)
    \right] dX ,
\end{equation}
where the partial derivatives of $L$ are evaluated at $\bigl(X,\pointembedding(\checkbmq),\nabla_X\pointembedding(\checkbmq),d\pointembedding\vert_{\checkbmq}\dcheckbmq\bigr)$. The forced reduced equations with dissipation are $\check{\ELop}_i + \partial\check{\mathcal{R}}/\partial\dot{\check q}^i = \check\tau_i$. Each reduced equation is thus an integral over the domain of quantities evaluated pointwise on the reconstructed field and its tangent fields, whose evaluation by quadrature on any set of points defines the numerical \ac{rom}.
For mechanical Lagrangians, the reduced equations simplify as follows.

\begin{resultbox}
\begin{proposition}[Reduced equations of motion]
\label{prop:reduced_eom}
Under the assumptions of Proposition~\ref{prop:reduced_forces}, let $\lagrangian = T - V$ be a mechanical Lagrangian with kinetic-energy metric $\mymetric$. The reduced Lagrangian system is mechanical, with potential energy $\check{V} = V \circ \pointembedding$ and kinetic energy $\check T(\checkq,\dcheckq) = T\left( \pointembedding(\checkq), d\pointembedding\vert_{\checkq}\dcheckq \right)
 = \frac12 \check{\mymetric}_{\checkq} (\dcheckq,\dcheckq)$ with metric $\check{\mymetric} = \pointembedding^* \mymetric$, which is strong even for a weak $\mymetric$. In local coordinates, the forced reduced equations~\eqref{eq:reduced_forced_dissipative} take the classical form\looseness-1
\begin{equation}
\label{eq:red_EL}
    \check{\bm{M}}(\checkbmq)\ddot{\checkbmq} + \check{\bm{c}}(\checkbmq, \dot{\checkbmq}) + \check{\bm{D}}(\checkbmq)\dcheckbmq + \check{\bm{g}}(\checkbmq) = \check{\bmtau},
\end{equation}
\begin{gather}
\label{eq:red_M_D_coordinates}
    \text{with} \qquad \check M_{ij} = \mymetric_{\pointembedding(\checkbmq)} \bigl( \partial_i\pointembedding,\partial_j\pointembedding \bigr),
    \qquad
    \check D_{ij} = \mathcal{D}_{\pointembedding(\checkbmq)} \bigl( \partial_i\pointembedding,\partial_j\pointembedding \bigr),
    \\
\label{eq:red_g_coordinates}
    \check g_i = dV\vert_{\pointembedding(\checkbmq)} \bigl[ \partial_i\pointembedding \bigr],
    \qquad
    \check\tau_i = \tau \bigl[ \partial_i\pointembedding \bigr],
\end{gather}
and Coriolis forces $\check{c}_i(\checkbmq, \dot{\checkbmq})=\check\Gamma_{ijk}\, \dot{\check q}^j \dot{\check q}^k$ given by the Christoffel symbols of $\check{\bm{M}}$.
\end{proposition}
\end{resultbox}
\begin{proof}
As $\redlagrangian = \lagrangian\circ\embedding$ by Proposition~\ref{prop:reduced_hamilton}, $\check T$ and $\check V$ are the pullbacks of $T$ and $V$ through $\embedding$ and $\pointembedding$. The metric $\check{\mymetric}$ is positive-definite as $d\pointembedding$ is injective, and strong as $\redmanifold$ is finite-dimensional (Sec.~\ref{subsubsec:embedding_reduction_inf}).
The Euler--Lagrange operator of the \ac{rom} thus takes the form~\eqref{eq:EL_riemannian_forced}, i.e., $\check{\ELop} = \flat_{\check{\mymetric}}\big(\check{\nabla}_{\dcheckq}\dcheckq\big) + d\check{V}$ with $\check{\nabla}$ the Levi-Civita connection of $\check{\mymetric}$, whose coordinate expression, together with the dissipative and external forces of Proposition~\ref{prop:reduced_forces}, is~\eqref{eq:red_EL}. The components~\eqref{eq:red_M_D_coordinates}--\eqref{eq:red_g_coordinates} follow by evaluating the pullbacks of their full-order counterparts.
\end{proof}
Importantly, the only approximations induced by the reduction are the restriction of the dynamics to $\pointembedding(\redmanifold)$ and the quadrature used to evaluate the integrals.

\subsubsection{Reduction map}
\label{subsubsec:reduction}

Although the state reduction $\reduction = (\pointreduction, \tanred)$ does not enter the reduced dynamics, it is required in practice to map full-order states to reduced ones, e.g., to encode initial conditions $(\conf_0,\dconf_0) \in \configtangentbundle$ or training data. By \emph{(A1)} and \emph{(A2)}, the difference $\pointembedding(\checkq)-\conf$ and its norm $\Vert\cdot\Vert_{\mymetric}$ are well defined for all $\conf\in\configmanifold$, although $\mymetric$ is weak. 
We can thus choose the point reduction $\pointreduction$ as the $\mymetric$-orthogonal projection onto the embedded submanifold $\pointembedding(\redmanifold)$, which maps $\conf$ to the reduced configuration whose image is closest to it in the kinetic-energy norm,
\begin{equation}
\label{eq:point_reduction_metric}
    \pointreduction(\conf) = \arg\min_{\checkq\in\redmanifold}\; \frac12 \bigl \Vert\pointembedding(\checkq) - \conf\bigr \Vert_{\mymetric}^2 .
\end{equation}
By the implicit function theorem, its optimality condition $\mymetric\bigl(\partial_i\pointembedding(\checkq),\pointembedding(\checkq)-\conf\bigr)=0$ has a locally unique solution depending smoothly on $\conf$ in a neighborhood of $\pointembedding(\redmanifold)$, as its derivative with respect to $\checkq$ at an embedded configuration is the invertible reduced mass matrix. 

At an embedded configuration $\conf=\pointembedding(\checkq)$, differentiating the optimality condition of~\eqref{eq:point_reduction_metric} shows that the differential of the point reduction is the Riemannian adjoint~\eqref{eq:adjoint} of $d\pointembedding$ with respect to $\mymetric$ and $\check{\mymetric}=\pointembedding^*\mymetric$, i.e., the $\mymetric$-weighted pseudo-inverse
\begin{equation}
\label{eq:velocity_reduction}
    d\pointreduction\vert_{\pointembedding(\checkq)} = \bigl(d\pointembedding \vert_{\checkq}\bigr)^{\dagger} = \sharp_{\check{\mymetric}} \circ \bigl(d\pointembedding \vert_{\checkq}\bigr)^* \circ \flat_{\mymetric} : \configtangentspace{\pointembedding(\checkq)} \to \redtangentspace{\checkq}.
\end{equation}
For a velocity $\dconf \in \configtangentspace{\pointembedding(\checkq)}$, it returns the reduced velocity whose embedding is closest to $\dconf$ in kinetic energy, i.e., the solution of
\begin{equation}
\label{eq:velocity_least_squares}
    \tanred \vert_{\pointembedding(\checkq)} \dconf = \arg \min_{\check w\in\redtangentspace{\checkq}} \; \frac12 \bigl\Vert \dconf - d\pointembedding\vert_{\checkq} \, \check w \bigr \Vert_{\mymetric}^2 ,
\end{equation}
whose normal equations are~\eqref{eq:velocity_reduction}. The map~\eqref{eq:velocity_reduction} only involves $\flat_{\mymetric}$ and the sharp map of the strong reduced metric $\check{\mymetric}$, and is thus well defined for the weak kinetic-energy metric $\mymetric$. The tangent reduction satisfies the second projection property in~\eqref{eq:projection_property_inf} by construction,
\begin{equation}
\label{eq:projection_property_musical}
    d\pointreduction \vert_{\pointembedding(\checkq)} \circ d\pointembedding\vert_{\checkq}
    = \sharp_{\check{\mymetric}} \circ (d\pointembedding\vert_{\checkq})^{*} \circ \flat_{\mymetric} \circ  d\pointembedding\vert_{\checkq}
    = \sharp_{\check{\mymetric}} \circ \flat_{\check{\mymetric}}
    = \operatorname{id}_{\redtangentspace{\checkq}},
\end{equation}
so that $\Pi_{\checkq} := d\pointembedding \vert_{\checkq} \circ d\pointreduction \vert_{\pointembedding(\checkq)}$ is the $\mymetric$-orthogonal projection of $\configtangentspace{\conf}$ onto $\mathcal{T}_{\conf}\pointembedding(\redmanifold)$. 

The adjoint~\eqref{eq:velocity_reduction} is defined on the restricted bundle at embedded configurations $E_{\pointembedding(\redmanifold)} := \bigsqcup_{\conf\in\pointembedding(\redmanifold)}\configtangentspace{\conf}
    \subsetneq\configtangentbundle$.
For observed states $(\conf_0,\dconf_0)$ with $\conf_0 \notin \pointembedding(\redmanifold)$, $\dconf_0$ lies in $\configtangentspace{\conf_0}$ rather than in $\configtangentspace{\pointembedding(\pointreduction(\conf_0))}$. 
On a general manifold, these two tangent spaces would have to be identified. %
Under \emph{(A1)}, this identification is canonical, as all tangent spaces coincide with $\mathcal{H}$.
We therefore define the tangent-vector reduction as $\tanred\vert_{\conf} = \bigl(d\pointembedding\vert_{\pointreduction(\conf)}\bigr)^{\dagger}$, which yields the state reduction
\begin{equation}
\label{eq:state_reduction}\reduction:\configtangentbundle\to\redtangentbundle,
    \qquad
    \reduction(\conf,\dconf) = \Bigl(\pointreduction(\conf),\; \bigl(d\pointembedding\vert_{\pointreduction(\conf)}\bigr)^{\dagger}\dconf\Bigr),
\end{equation}
satisfying $\reduction\circ\embedding=\operatorname{id}_{\redtangentbundle}$ by~\eqref{eq:point_reduction_metric} and~\eqref{eq:projection_property_musical}. On $E_{\pointembedding(\redmanifold)}$, $\reduction$ coincides with the tangent lift $(\pointreduction,d\pointreduction)$. Off the embedded submanifold, its velocity component is the Gauss--Newton approximation of $d\pointreduction$, which neglects a term proportional to the reconstruction residual $\pointembedding(\pointreduction(\conf))-\conf$ and second derivatives of the embedding. Consequently, for $\conf(t)$ outside $\pointembedding(\redmanifold)$, the reduced velocity $(d\pointembedding)^\dagger\dconf(t)$ differs from $\tfrac{d}{dt}\pointreduction(\conf(t))$, in coordinates and with $\checkq=\pointreduction(\conf)$, by
\begin{equation}
\label{eq:velocity_mismatch}
    \tanred\vert_{\conf}\,\dconf - \tfrac{d}{dt}\pointreduction(\conf) = \check{\bm{M}}^{-1}\bm{B}\,\tfrac{d}{dt}\pointreduction(\conf),
    \qquad
    B_{ij} = \mymetric\bigl(\partial_i\partial_j\pointembedding(\checkq),\,\pointembedding(\checkq)-\conf\bigr).
\end{equation}
This does not affect the \ac{rom} as its states lie in $\embedding(\redtangentbundle)$ where all state reductions satisfying~\eqref{eq:projection_property_inf} coincide, and the \ac{fom} trajectories remaining in $\embedding(\redtangentbundle)$ are exactly reproduced. Note that Propositions~\ref{prop:reduced_hamilton}--\ref{prop:reduced_eom} do not require \emph{(A2)}. Without it, the state reduction is defined with the configuration-independent inner product on $\modelspace$ in place of $\mymetric$.

\subsection{Structure-Preserving ROM for Continuum Mechanics}
\label{subsec:structure_preserving_mor_CM}
\label{subsubsec:reduced_lagrangian_cm}

We now specialize the framework of Sec.~\ref{subsec:MOR_infinite_dim} to the continuum systems of Sec.~\ref{subsec:geometric_cm}, with $\configmanifold=\Emb$, kinetic-energy metric~\eqref{eq:kinetic_metric_infinite_dim}, and potential energy~\eqref{eq:potential_functional}. \emph{(A1)}--\emph{(A2)} hold, as $\Emb$ is an open subset of the Hilbert space $H^s(\body,\euclideanspace^k)$ and the metric does not depend on $\conf$. 
We assume a Euclidean ambient space $\ambientmanifold = \euclideanspace^k$, so that $\metric_{\ambientmanifold}(u,v) = u \cdot v$ and the deformation gradient is the Jacobian $\bm F_\conf = \nabla_X\conf$ in material coordinates.

Let $\pointembedding:\redmanifold\to\Emb$ be a smooth embedding with reduced deformation gradient $\bm F=\nabla_X\pointembedding(\checkbmq)$ and Green--Lagrange strain $\bm{E}(\checkbmq)=\tfrac12\bigl(\bm F^\trsp \bm F-\bm{I}\bigr)$. Each tangent field $\partial_i\pointembedding$ induces the strain $\bm{E}_i(\checkbmq):=\partial\bm{E}/\partial\check q^i=\operatorname{sym}\bigl(\bm F^\trsp\nabla_X\partial_i\pointembedding\bigr)$, which vanishes when $\partial_i\pointembedding$ is an infinitesimal rigid motion. The reduced equations of Proposition~\ref{prop:reduced_eom} are given as follows.

\begin{resultbox}
\begin{corollary}[Reduced equations of motion of continuum systems]
\label{cor:reduced_eom_cm}
\emergencystretch=1.5em %
Consider a continuum system with frame-indifferent hyperelastic stored-energy density $W(\bm F) = \hat W(\bm E)$ and Piola--Kirchhoff stresses $\bm P=\partial W/\partial \bm F$ and $\bm{S} = \partial \hat W / \partial\bm{E}$, gravitational acceleration $\bm{g}_0$, internal damping $\mathcal{R}^{\mathrm{int}} = \frac12 \int_\body \nu\,\vert\dot{\bm{E}}\vert^2 \,dX$ with $\dot{\bm{E}} = \operatorname{sym}(\bm F^\trsp\nabla_X\dconf)$ and drag $\mathcal{R}^{\mathrm{drag}} = \frac12 \int_\body \alpha\,\density\,\vert\dconf\vert^2\,dX$ with $\nu,\alpha\geq0$, and external bulk, boundary, and point forces $f_{\mathrm{bulk}}$, $f_{\bodyboundary}$, and $f_p$. Its reduced equations of motion~\eqref{eq:red_EL} read
\begin{gather}
\label{eq:redequationsofmotion}
    \check{\bm{M}}(\checkbmq)\,\ddot{\checkbmq} + \check{\bm{c}}(\checkbmq,\dcheckbmq) + \check{\bm{D}}(\checkbmq)\,\dcheckbmq + \check{\bm{g}}^{\mathrm{el}}(\checkbmq) + \check{\bm{g}}^{\mathrm{grav}}(\checkbmq) = \check{\bmtau}^{\mathrm{ext}}(\checkbmq,t), \\
\label{eq:reduced_mass_matrix}
    \text{with}\quad \check M_{ij}=\int_\body\density\,\partial_i\pointembedding\cdot\partial_j\pointembedding\,dX ,
    \quad
    \check c_i=\check\Gamma_{ijk}\,\dot{\check q}^j\dot{\check q}^k,
    \quad
    \check\Gamma_{ijk}=\int_\body\density\,\partial_i\pointembedding\cdot\partial_j\partial_k\pointembedding\,dX ,
    \\
\label{eq:reduced_forces_elastic}
    \check g^{\mathrm{el}}_i=\int_\body \bm{P}(\bm F):\nabla_X\partial_i\pointembedding\,dX = \int_\body \bm{S}:\bm{E}_i\,dX,
    \qquad
    \check g^{\mathrm{grav}}_i = -\int_\body \density\,\bm{g}_0\cdot\partial_i\pointembedding\,dX ,
    \\
\label{eq:reduced_damping}
    \check D_{ij} = \int_\body\nu\,\bm{E}_i:\bm{E}_j\,dX + \alpha\,\check M_{ij},
    \\
\label{eq:reduced_ext_force}
    \check\tau^{\mathrm{ext}}_i = \int_\body f_{\mathrm{bulk}} \cdot \partial_i\pointembedding\,dX + \int_{\bodyboundary} f_{\bodyboundary} \cdot \partial_i\pointembedding\,dA + \sum_pf_p(t) \cdot \partial_i\pointembedding(X_p).
\end{gather}
\end{corollary}
\end{resultbox}
\begin{proof}
By Proposition~\ref{prop:reduced_eom}, $\check{\bm{M}}$ is the Gram matrix of the tangent fields in the kinetic-energy metric~\eqref{eq:kinetic_metric_infinite_dim}, which is positive-definite as $\density>0$ and $d\pointembedding$ is injective, and whose Christoffel symbols reduce to $\check\Gamma_{ijk}$ as this metric does not depend on the configuration. The conservative forces $\check g_i = dV\vert_{\pointembedding(\checkbmq)}[\partial_i\pointembedding]$ follow from the potential~\eqref{eq:potential_functional}. The stored energy gives $\int_\body \bm{P}:\nabla_X\partial_i\pointembedding\,dX = \int_\body \bm{S}:\bm{E}_i\,dX$, as $\bm{P} = \bm F\bm{S}$ with $\bm{S}$ symmetric, and the potential $U=-\density\,\bm{g}_0\cdot\conf$ gives $\check{g}^{\mathrm{grav}}_i$. The damping matrix~\eqref{eq:reduced_damping} follows from the pullback of $\mathcal{R}^{\mathrm{int}} + \mathcal{R}^{\mathrm{drag}}$ with $\dot{\bm{E}} = \bm{E}_j\dot{\check q}^j$ along embedded motions, and the external forces~\eqref{eq:reduced_ext_force} from $\check\tau_i = \tau[\partial_i\pointembedding]$ with $\tau[\delta\conf]=\int_\body f_{\mathrm{bulk}}\cdot\delta\conf\,dX+\int_{\bodyboundary}f_{\bodyboundary}\cdot\delta\conf\,dA+\sum_pf_p\cdot\delta\conf(X_p)$.
\end{proof}

The Coriolis forces originate from the second derivative of $\pointembedding$. They vanish for affine embeddings and capture, e.g., centrifugal effects under large rotations. Only the strain-inducing part $\bm{E}_i$ of each tangent field contributes to the elastic forces, so that $\check{\bm{g}}^{\mathrm{el}}$ vanishes along tangent directions that generate rigid motions. Boundary tractions encode Neumann boundary conditions. Point forces, e.g., grasp forces exerted by a robot, have no $L^2$ density and are thus available only in the covector formulation. By Proposition~\ref{prop:energy_balance}, the reduced energy $\check{\mathcal{E}} = \frac12 \dcheckbmq^\trsp \check{\bm{M}}\dcheckbmq + \int_\body W(\bm F)\,dX - \int_\body \density\,\bm{g}_0 \cdot \pointembedding(\checkbmq)\,dX$ satisfies $\frac{d}{dt}\check{\mathcal{E}} = -\dcheckbmq^\trsp \check{\bm{D}}\dcheckbmq + \check{\bmtau}^{\mathrm{ext}\,\trsp}\dcheckbmq$.

\paragraph{Three-dimensional bodies.} 
A standard constitutive model is the Saint Venant--Kirchhoff model $\hat W(\bm{E}) = \tfrac{\lambda}{2}\,(\operatorname{tr}\bm{E})^2 + \mu\,\bm{E}:\bm{E}$, with $\lambda = \tfrac{E_Y\nu_P}{(1 + \nu_P)(1 - 2\nu_P)}$ and $\mu = \tfrac{E_Y}{2(1 + \nu_P)}$, where $E_Y$ is Young's modulus and $\nu_P$ is Poisson's ratio. It is linear in the Lam\'e parameters $(\lambda,\mu)$, which we can exploit in Sec.~\ref{subsubsec:latent_param_id}.

\paragraph{Lower-dimensional continua. }
\label{subsubsec:lower_dim_cm_rom}
When $\dim\body<k$, the stored-energy density also depends on bending (Sec.~\ref{subsubsec:lagrangian_cm}). Therefore, we consider densities that split into a stretching term, depending on the pullback metric $\metric_\conf= \bm F_\conf^\trsp \bm F_\conf$, and a bending term, depending on the second fundamental form $\mathrm{II}_\conf$, as $W = W^{\mathrm{s}}(\bm{E}) + W^{\mathrm{b}}(\bm{K})$, with $\bm{E} = \tfrac12 (\metric_\conf - \bm{I})$ and $\bm{K} = \mathrm{II}_\conf - \overline{\mathrm{II}}$, where $\overline{\mathrm{II}}$ is the rest curvature. All terms of Corollary~\ref{cor:reduced_eom_cm} keep their form, and the reduced elastic force acquires a bending contribution,
\begin{equation}
\label{eq:reduced_forces_bending}
    \check g^{\mathrm{el}}_i(\checkbmq) = \int_\body \Bigl[\frac{\partial W^{\mathrm{s}}}{\partial\bm{E}}:\bm{E}_i + \frac{\partial W^{\mathrm{b}}}{\partial\bm{K}}:\bm{K}_i\Bigr] \, dX,
    \qquad
    \bm{K}_i := \frac{\partial\bm{K}}{\partial\check q^i},
\end{equation}
where $\bm{E}_i = \operatorname{sym}(\bm F^\trsp \nabla_X \partial_i\pointembedding)$ is the strain, and $\bm{K}_i$ is the corresponding change of curvature, which involves second spatial derivatives. Equivalently, $\check{\bm{g}}^{\mathrm{el}}$ is the gradient of the reduced elastic energy $\int_\body W\,dX$ evaluated on $\pointembedding(\checkbmq)$. 
For a cable or rope with reference configuration $\body=[0,\ell]$, arc-length coordinate $\varsigma$, and configuration $\conf:[0,\ell] \to \euclideanspace^2$, the pullback metric reduces to $\metric_\conf = \vert\partial_\varsigma\conf\vert^2$. The stored energy per unit reference length is
\begin{equation}
\label{eq:rod_energy}
    W = \frac12 \, k_{\mathrm{s}}\,\bigl(\vert\partial_\varsigma\conf\vert - 1 \bigr)^2 + \frac12 \,k_{\mathrm{b}} \, \vert\partial_\varsigma^2 \conf \vert^2 ,
\end{equation}
with stretching stiffness $k_{\mathrm{s}}$, bending stiffness $k_{\mathrm{b}}$, and linear density $\density$. For a nearly inextensible rod, $\vert \partial_\varsigma \conf \vert \approx 1$ and $\vert \partial_\varsigma^2 \conf \vert$ coincides with the curvature $\kappa$ of the deformed centerline. 
For a thin sheet or cloth with flat reference configuration $\body \subset \euclideanspace^2$ and configuration $\conf : \body \to \euclideanspace^3$, the stored energy per unit reference area can be modeled as 
$W = h\,\hat W(\bm{E}) + \frac12 \,k_{\mathrm{b}} \, \Vert \mathrm{II}_\conf \Vert^2$, with $(\mathrm{II}_\conf)_{\alpha\beta} = \bm{n} \cdot \partial_\alpha \partial_\beta \conf$,
where $\bm{n}$ is the unit normal of the deformed surface, $k_{\mathrm{b}}$ is the bending stiffness and $h$ the thickness. Both energies are linear in their stiffnesses.

\subsection{Relationship to Existing Formulations}
\label{subsec:rel_to_existing_mor}

The proposed framework contains established \ac{mor} formulations as special cases. Discretize-then-reduce methods, both linear and nonlinear, correspond to embeddings that factor through a discretized configuration manifold (Sec.~\ref{subsec:rel_discretized}), and the reduced Euler--Lagrange equations form a Galerkin method on the cotangent bundle, which recovers the classical orthogonal projection of the residual whenever a Riesz identification is available (Sec.~\ref{subsec:galerkin_relation}). These connections highlight the two properties gained by our infinite-dimensional formulation, namely discretization independence and a metric-free projection.

\subsubsection{Relationship to discretized formulations}
\label{subsec:rel_discretized}
Discretize-then-reduce methods fit within the proposed framework, as a spatial discretization is itself a finite-dimensional embedding into $\configmanifold$, followed by a second reduction.
For example, finite-element approximations~\citep{ern2004theory-486} represent configurations on a domain $\Omega \subset \euclideanspace^m$ through shape functions $\{N_a\}_{a = 1}^{n_h}$ associated with a mesh and degrees of freedom $\bmq_a\in\euclideanspace^k$.
The coordinate space $\configmanifold_h\simeq\euclideanspace^{k n_h}$ is mapped into $\configmanifold$ linearly as 
\begin{equation}
\label{eq:discretiz_embedding}
    \iota_h : \configmanifold_h \to \configmanifold, \qquad \iota_h(\bmq_h)(X) = \sum_{a=1}^{n_h} N_a(X) \bmq_a, \qquad d\iota_h \big|_{\bmq_h} \dot{\bmq}_h = \sum_{a=1}^{n_h} N_a(X) \dot \bmq_a,
\end{equation}
where the shape functions $N_a$ are assumed to lie in the model space $\modelspace$ and to be linearly independent, so that $\iota_h$ takes values in $\configmanifold$ and is injective and an embedding.

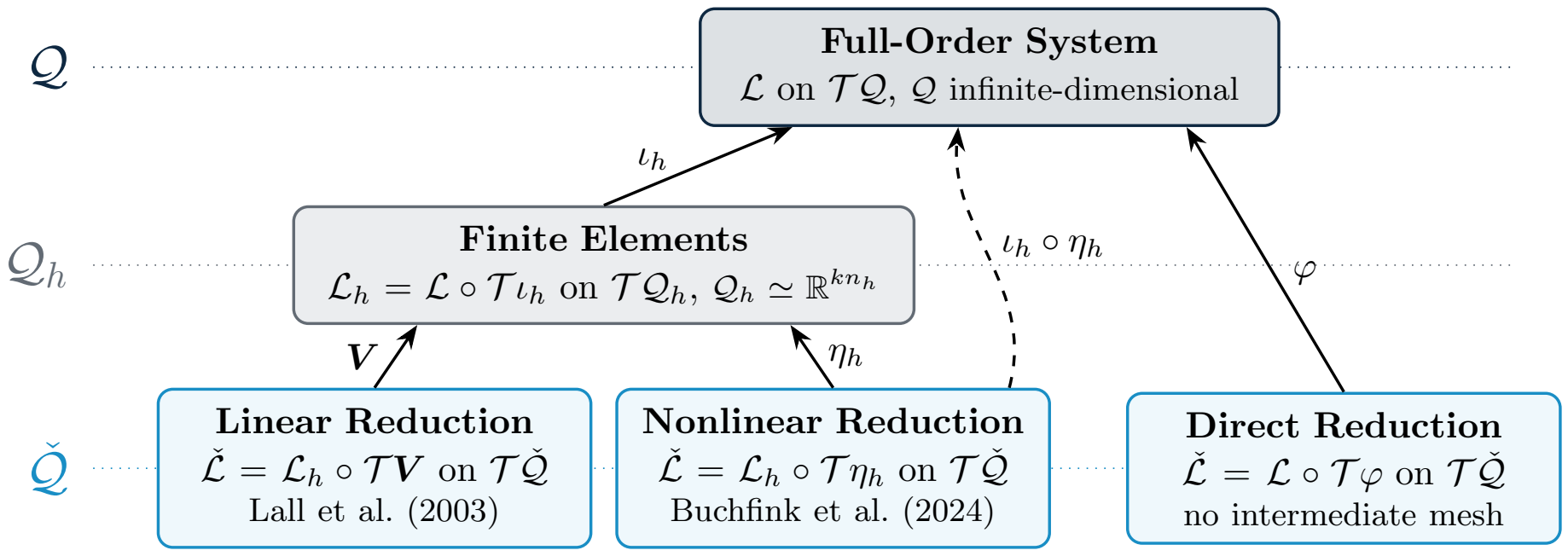
\begin{figure}[t]
\centering
\resizebox{0.8\linewidth}{!}{%
\begin{tikzpicture}[>=Stealth,
    space/.style={draw, thick, rounded corners=4pt, align=center, font=\small, inner sep=5pt, text width=3.8cm},
    full/.style={space, draw=lnfFull, fill=lnfFullFill},
    mid/.style={space, draw=lnfDiscrete, fill=lnfDiscreteFill},
    red/.style={space, draw=lnfReduced, fill=lnfReducedFill},
    emb/.style={->, thick, lnfEmbedding},
    lbl/.style={font=\small, inner sep=2pt, align=center, text=black},
    level/.style={font=\Large, anchor=east}]
    \draw[lnfFull, dotted, thin] (-8.6,0) -- (5.0,0);
    \draw[lnfDiscrete, dotted, thin] (-8.6,-1.9) -- (5.0,-1.9);
    \draw[lnfReduced, dotted, thin] (-8.6,-3.85) -- (5.0,-3.85);
    \node[level, text=lnfFull] at (-8.7,0) {$\configmanifold$};
    \node[level, text=lnfDiscrete] at (-8.7,-1.9) {$\configmanifold_h$};
    \node[level, text=lnfReduced] at (-8.7,-3.85) {$\redmanifold$};
    \node[full, text width=5.2cm] (Q) at (0,0) {\textbf{Full-Order System}\\[1pt]
        $\lagrangian$ on $\configtangentbundle$, {\footnotesize $\configmanifold$ infinite-dimensional}};
    \node[mid, text width=5.6cm] (Qh) at (-3.7,-1.9) {\textbf{Finite Elements}\\[1pt]
        $\lagrangian_h=\lagrangian\circ\mathcal{T}\iota_h$ on $\mathcal{T}\configmanifold_h$, {\footnotesize $\configmanifold_h\simeq\euclideanspace^{kn_h}$}};
    \node[red] (pod) at (-5.9,-3.85) {\textbf{Linear Reduction}\\[1pt]
        $\redlagrangian=\lagrangian_h\circ\mathcal{T}\bm{V}$ on $\redtangentbundle$\\[-1pt]
        {\footnotesize \citet{lall2003structure-preserving-3f0}}};
    \node[red] (nm) at (-1.5,-3.85) {\textbf{Nonlinear Reduction}\\[1pt]
        $\redlagrangian=\lagrangian_h\circ\mathcal{T}\eta_h$ on $\redtangentbundle$\\[-1pt]
        {\footnotesize \citet{buchfink2024model-77f}}};
    \node[red] (inr) at (3.4,-3.85) {\textbf{Direct Reduction}\\[1pt]
        $\redlagrangian=\lagrangian\circ\mathcal{T}\pointembedding$ on $\redtangentbundle$\\[-1pt]
        {\footnotesize no intermediate mesh}};
    \draw[emb] (Qh.north) -- node[lbl, left=3pt, pos=0.45, yshift=3pt] {$\iota_h$} ($(Q.south west)+(0.9,0)$);
    \draw[emb] (pod.north) -- node[lbl, left=2pt] {$\bm{V}$} ($(Qh.south west)+(1.2,0)$);
    \draw[emb] (nm.north) -- node[lbl, right=2pt] {$\eta_h$} ($(Qh.south east)+(-1.2,0)$);
    \draw[emb] (inr.north) -- node[lbl, right=3pt, pos=0.45] {$\pointembedding$} ($(Q.south east)+(-0.9,0)$);
    \draw[emb, dashed] ($(nm.north east)+(-0.4,0)$) to[out=75, in=-95] node[lbl, right=2pt, pos=0.55] {$\iota_h\circ\eta_h$} ($(Q.south)+(-0.3,0)$);
\end{tikzpicture}%
}
\caption{Hierarchy of variationally-consistent reduction as pullback of the Lagrangian. Each level represents a configuration manifold, from top to bottom: the infinite-dimensional configuration manifold $\configmanifold$, the discretized space $\configmanifold_h$, and the reduced manifold $\redmanifold$. Arrows represent embeddings.}
\label{fig:manifold_hierarchy}
\vspace{-0.3cm}
\end{figure}

Spatial discretization thus has the same geometric structure as the reduction of Sec.~\ref{subsec:MOR_infinite_dim}. It selects the finite-dimensional linear submanifold $\iota_h(\configmanifold_h) = \operatorname{Span}(N_1, \ldots, N_{n_h})$ of $\configmanifold$ prescribed by the mesh, as does any discretization by finite linear combinations of prescribed fields, e.g., spectral or meshless bases.
Classical \ac{mor} then introduces a second embedding $\eta_h: \redmanifold \rightarrow \configmanifold_h$, linear for subspace methods such as \ac{pod} and nonlinear for autoencoder-based methods (Sec.~\ref{subsec:mor_related}).
Reduced configurations are thus represented by the composition $\iota_h \circ \eta_h$, itself an embedding of $\redmanifold$ into $\configmanifold$ (Fig.~\ref{fig:manifold_hierarchy}).
In contrast, \acp{lnf} and other \ac{inr}-based methods construct $\pointembedding:\redmanifold \to \configmanifold$ directly, without a mesh-dependent coordinate space $\configmanifold_h$.

The discretized equations of motion are variationally consistent only if they are derived from Hamilton's principle, as for displacement-based \acl{fem} with a consistent mass matrix and exact integration of element energies~\citep{hughes2000finite}.  
By Proposition~\ref{prop:reduced_hamilton}, this semi-discrete model is the Lagrangian system of the pullback $\lagrangian_h = \lagrangian \circ \mathcal{T}\iota_h$.
Structure-preserving methods~\citep{carlberg2015preserving-974,buchfink2024model-77f,sharma2024preserving-e67,friedl2025riemannian-199} pull back $\lagrangian_h$ through $\eta_h$, which leads to the following result.
\begin{resultbox}
\begin{proposition}[Discretize-then-reduce as a factored embedding]
\label{prop:discretize_then_reduce}
Let $\iota_h:\configmanifold_h\to\configmanifold$ be a discretization embedding and $\eta_h:\redmanifold\to\configmanifold_h$ an embedding. Reducing the discretized system $(\configmanifold_h, \lagrangian_h)$ with $\lagrangian_h = \lagrangian \circ \mathcal{T}\iota_h$ through $\eta_h$ gives the reduced Lagrangian
\begin{equation}
\label{eq:nested_pullback}
    \redlagrangian_h = \lagrangian_h \circ \mathcal{T}\eta_h = \lagrangian \circ \mathcal{T}(\iota_h \circ \eta_h),
    \qquad
    \configmanifold \xleftarrow{\ \iota_h\ } \configmanifold_h \xleftarrow{\ \eta_h\ } \redmanifold,
\end{equation}
and thus coincides with the \ac{rom} of Proposition~\ref{prop:reduced_hamilton} for the factored embedding $\pointembedding = \iota_h \circ \eta_h$.
\end{proposition}
\end{resultbox}
\begin{proof}
By the chain rule, $\mathcal{T}(\iota_h \circ \eta_h) = \mathcal{T}\iota_h \circ \mathcal{T}\eta_h$, which gives~\eqref{eq:nested_pullback}. As $\iota_h \circ \eta_h$ is an embedding of $\redmanifold$ into $\configmanifold$, Proposition~\ref{prop:reduced_hamilton} applies and yields the Lagrangian system $(\redmanifold, \redlagrangian_h)$. The same holds for forces and dissipation, as $(d(\iota_h\circ\eta_h))^*=(d\eta_h)^*\circ(d\iota_h)^*$.
\end{proof}
For continuum systems, evaluating Corollary~\ref{cor:reduced_eom_cm} for the finite-element embedding $\iota_h$ recovers the finite element method with reduced mass matrix $(\mM_h)_{ab}=\int_\body\density\,N_aN_b\,dX\,\bm{I}_{k}$, constant as $\iota_h$ is linear, so that the Coriolis forces vanish. 
Linearizing around the reference configuration and reducing with $\bm{u}_h = \bm{V\checkbmq}$ gives the classical matrices $\bm{V}^\trsp \mM_h \bm{V}$, $\bm{V}^\trsp \bm{D}_h \bm{V}$, and $\bm{V}^\trsp \bm{K}_h \bm{V}$. In contrast, the proposed framework retains the nonlinear embedding, the configuration-dependent $\check{\bm{M}}$ with its Coriolis forces, and the nonlinear elastic forces.

Discretization independence still requires quadrature to evaluate the integrals defining the reduced quantities, e.g.,~\eqref{eq:red_M_D_coordinates}--\eqref{eq:red_g_coordinates}. However, the reduced coordinates $\checkbmq$ parametrize the function $\pointembedding(\checkbmq)$ and not a vector of nodal values, so that different meshes or point sets provide different numerical approximations of the same reduced field.

\subsubsection{Relationship to Galerkin projection}
\label{subsec:galerkin_relation}

Galerkin methods~\citep{ern2004theory-486,quarteroni2016reduced-73c} are the standard approach to both the discretization and the reduction of partial differential equations. They seek an approximate solution in a finite-dimensional trial set $\mathcal{V}_h \subset \configmanifold$, often a linear subspace, and require the residual to vanish when paired with the elements of a test space $\mathcal{W}_h$ of the same dimension. For the Euler--Lagrange equations in weak form~\eqref{eq:field_EL_weak}, the residual is the covector $\ELop(\lifttwo{\conf}) - \tau \in \configcotangentspace{\conf}$, and the Petrov--Galerkin method imposes
\begin{equation}
\label{eq:galerkin_discrete}
    \conf(t)\in\mathcal{V}_h: \qquad \big(\ELop(\lifttwo{\conf})- \tau\big)[w] = 0  \qquad \forall\,w\in\mathcal{W}_h,
\end{equation}
where the Galerkin method takes $\mathcal{W}_h=\mathcal{V}_h$ for a linear trial set, and its tangent space in general. In coordinates, with $\mathcal{W}_{h} = \operatorname{Range}(\bm{W})$ and residual $\bm{r}$,~\eqref{eq:galerkin_discrete} becomes the standard condition $\bm{W}^{\trsp} \bm{r} = \bm{0}$.
The condition~\eqref{eq:galerkin_discrete} is frequently interpreted as the vanishing of the orthogonal projection of the residual onto the test space. 
Such a projection requires a Riesz representative of the residual, obtained via the sharp operator $\sharp_{\metric}$ of a metric $\metric$, and depends on the choice of $\metric$.
For the continuum systems of this paper, the kinetic-energy metric $\mymetric$ is weak, so that $\sharp_{\mymetric}$ is only defined on the proper subset $\operatorname{Im}\flat_{\mymetric}\subsetneq\configcotangentspace{\conf}$. For instance, a point force $\tau[\delta\conf] = f_0 \cdot \delta\conf(X_0)$ applied at a material point $X_0$ is a covector without a density, and hence without a Riesz representative with respect to $\mymetric$. In contrast, the covector formulation~\eqref{eq:galerkin_discrete} is always well defined, as the pairing of a covector with a vector requires no metric.
The next result relates the reduction of Sec.~\ref{subsec:MOR_infinite_dim} to both formulations.

\begin{resultbox}
\begin{proposition}[Reduction as a Galerkin method]
\label{prop:galerkin}
The \ac{rom} of Proposition~\ref{prop:reduced_forces} is the Galerkin condition~\eqref{eq:galerkin_discrete}, where $\tau$ includes the dissipative force $\tau_{\mathcal{R}}$, with the embedded submanifold as trial set and its tangent space at the current configuration as test space, i.e.,
\begin{equation}
\label{eq:trial_test_lnf}
    \mathcal{V}_h = \pointembedding(\redmanifold),
    \qquad
    \mathcal{W}_{\checkq} =  \mathcal{T}_{\pointembedding(\checkq)} \pointembedding(\redmanifold) = \operatorname{Span} \left\{ \partial_1\pointembedding(\checkq),\dots,\partial_d\pointembedding(\checkq) \right\}.
\end{equation}
Let $\metric$ be a Riemannian metric on $\configmanifold$ with pullback $\check{\metric}=\pointembedding^*\metric$. If the residual admits the Riesz representative $r = \sharp_{\metric}(\ELop_{\pointembedding}-\tau) \in \configtangentspace{\pointembedding(\checkq)}$, which holds for a strong metric $\metric$, then
\begin{equation}
\label{eq:galerkin_equivalence}
    (d\pointembedding\vert_{\checkq})^{*}(\ELop_{\pointembedding}-\tau)=0
    \quad \Longleftrightarrow \quad \Pi_{\checkq}\,r=0, \quad  \Pi_{\checkq} = d\pointembedding\vert_{\checkq} \circ \sharp_{\check{\metric}} \circ (d\pointembedding\vert_{\checkq})^{*} \circ \flat_{\metric},
\end{equation}
where $\Pi_{\checkq}$ is the $\metric$-orthogonal projection onto $\mathcal{W}_{\checkq}$.
\end{proposition}
\end{resultbox}
\begin{proof}
The first statement follows from~\eqref{eq:reduction_cov_equivalence}, and the second holds as, $d\pointembedding\vert_{\checkq}$ being injective and $\sharp_{\check{\metric}}$ an isomorphism, both conditions in~\eqref{eq:galerkin_equivalence} state that $\metric(r,\partial_i\pointembedding)=(\ELop_{\pointembedding}-\tau)[\partial_i\pointembedding]=0$.
\end{proof}
The covector pullback thus coincides with the $\metric$-orthogonal projection of the residual when it exists, and remains defined otherwise.
In coordinates, a linear embedding $\pointembedding(\checkbmq) = \bm{V}\checkbmq$ yields the classical condition $\bm{V}^\trsp\bm{r} = \bm{0}$, and a nonlinear embedding yields $\mJ_\pointembedding(\checkbmq)^\trsp\bm{r}=\bm{0}$, whose test space, spanned by the columns $\partial_i \pointembedding(\checkbmq)$ of the Jacobian, changes with the configuration.

Crucially, the test space is not a modeling choice but is prescribed by Hamilton's principle, which restricts the admissible variations to $\delta\conf = d\pointembedding\vert_{\checkq}\,\delta\checkq$.
Testing with any other space generally yields reduced equations that are not the stationarity conditions of an action on $\redmanifold$, so that the Lagrangian form of the \ac{rom} and its energy balance are no longer guaranteed, as observed for least-squares Petrov--Galerkin projections by~\citet{carlberg2015preserving-974}.
\section{Lagrangian Neural Fields}
\label{sec:LNFs}
This section introduces \aclp{lnf} (\acp{lnf}), a neural architecture that learns structure-preserving, discretization-agnostic \acp{rom} of infinite-dimensional Lagrangian systems by combining the geometric reduction framework of Sec.~\ref{sec:strucutre_pres_infinite_dim} with \acp{inr} (see Figs.~\ref{fig:lnf_architecture} and~\ref{fig:lnf_inference} for an overview).
An \ac{lnf} is composed of an embedding $\pointembedding$, parametrized by a neural field that represents configurations as functions on the domain, and of the induced state reduction (Sec.~\ref{subsec:lnf_architecture}). The embedding is trained from snapshots observed on arbitrary point sets (Sec.~\ref{subsec:lnf_training}).
Depending on the available knowledge of the \ac{fom}, the reduced dynamics then follow from the pullback of its functionals, with known or identified physical parameters, or are learned as a reduced Lagrangian on $\redmanifold$ (Sec.~\ref{subsec:latent_dyn}).
The resulting \ac{rom} predicts new trajectories continuously in space and time (Sec.~\ref{subsec:inference}). In contrast to existing \ac{inr}-based \acp{rom}~\citep{serrano2023operator-79c,dashtbayaz2025physics-informed-04b}, the latent code of an \ac{lnf} is a set of generalized coordinates on $\redmanifold$, and its latent dynamics are Lagrangian.

\subsection{Architecture}
\label{subsec:lnf_architecture}

The reduction framework of Sec.~\ref{sec:strucutre_pres_infinite_dim} specifies a \ac{rom} through two maps, the embedding $\pointembedding$ and the state reduction $\reduction$. In an \ac{lnf}, the embedding is a neural field (Sec.~\ref{subsubsec:nf_embeddings}) from which the state reduction is derived without additional parameters (Sec.~\ref{subsubsec:reduction_lnf}), see Fig.~\ref{fig:lnf_architecture}.\looseness-1

\subsubsection{Neural fields as embeddings}
\label{subsubsec:nf_embeddings}
\label{subsubsec:modulated_siren}

\providecommand{\lnfropey}[3]{(#1*sin(360*0.9*\s+#2)+#3*\s*(1-\s))}
\begin{figure}[t]
\centering
\resizebox{\linewidth}{!}{%
\begin{tikzpicture}[>=Stealth,
    lbl/.style={font=\footnotesize, inner sep=1.5pt, align=center},
    sml/.style={font=\scriptsize, inner sep=1.5pt, align=center},
    ttl/.style={font=\small\bfseries, align=left, inner sep=2pt},
    io/.style={font=\small, inner sep=2pt},
    blk/.style={draw=lnfDiscrete, fill=white, thick, rounded corners=2pt, font=\footnotesize, align=center, inner sep=3.5pt, minimum height=0.78cm},
    layerbox/.style={draw=lnfDiscrete, fill=lnfDiscreteFill!55, thick, rounded corners=3pt},
    sum/.style={draw=lnfModulation, fill=white, thick, circle, inner sep=0pt, minimum size=0.42cm, font=\footnotesize},
    hyper/.style={draw=lnfModulation, fill=lnfModulationFill, thick, rounded corners=2pt, minimum height=0.75cm, font=\footnotesize, align=center},
    redbox/.style={draw=lnfReduced, fill=lnfReducedFill, thick, rounded corners=3pt},
    op/.style={draw=lnfReduced, fill=white, thick, rounded corners=2pt, font=\footnotesize, align=center, inner sep=3.5pt},
    thumb/.style={draw=lnfNeutral, fill=white, rounded corners=1.5pt},
    obs/.style={circle, fill=lnfDefBody, inner sep=0pt, minimum size=3.2pt},
    flow/.style={->, thick, lnfInk},
    modl/.style={->, thick, lnfReduced},
    modu/.style={->, thick, lnfModulation},
    use/.style={->, thick, densely dashed, lnfNeutral}]
    \def\obspts{0.05,0.20,0.37,0.48,0.71,0.93}   %
    \def\tw{1.9}                                   %
    \node[ttl, anchor=west] at (-1.2,2.5) {(a) Embedding $\pointembedding_{\bm\theta}$: neural field of the material point $X$, modulated by the reduced coordinates $\checkbmq$};
    \foreach \n/\xa/\l/\lm in {a/0/1/0, b/5.95/2/1} {
        \draw[layerbox] (\xa,-0.82) rectangle (\xa+5.25,0.45);
        \node[sml, anchor=south west, text=lnfDiscrete] at (\xa,0.47) {hidden layer $\l$};
        \node[blk] (lin\n) at (\xa+1.3,-0.1) {$\bm{W}_{\l}\,\bm\eta_{\lm}+\bm{b}_{\l}$};
        \node[sum] (sum\n) at (\xa+2.85,-0.1) {$+$};
        \node[blk, minimum width=1.6cm, text depth=0.34cm] (sin\n) at (\xa+4.2,-0.1) {$\sin\bigl(\xi_0\,(\cdot)\bigr)$};
        \draw[lnfDiscrete, line width=0.7pt] plot[domain=0:1, samples=40, variable=\s] ({\xa+3.75+0.9*\s},{-0.33+0.085*sin(1080*\s)});
        \node[sml, anchor=north, text=lnfDiscrete] at (lin\n.south) {linear};
        \node[sml, anchor=north, text=lnfDiscrete] at (sin\n.south) {sine};
        \draw[flow] (lin\n) -- (sum\n);
        \draw[flow] (sum\n) -- (sin\n);
    }
    \draw[layerbox] (12.85,-0.82) rectangle (15.5,0.45);
    \node[sml, anchor=south west, text=lnfDiscrete] at (12.85,0.47) {output layer};
    \node[blk] (lout) at (14.175,-0.1) {$\bm{W}_{L}\,\bm\eta_{L-1}+\bm{b}_{L}$};
    \node[sml, anchor=north, text=lnfDiscrete] at (lout.south) {linear};
    \node[io] (X) at (-0.95,-0.1) {$X$};
    \node[font=\small] (dots) at (11.9,-0.1) {$\cdots$};
    \node[io, anchor=west] (out) at (16.0,-0.1) {$\net_{\bm\theta}(\checkbmq,X)$};
    \draw[flow] (X) -- node[sml, above=1pt, pos=0.42] {$\bm\eta_0$} (lina);
    \draw[flow] (sina) -- (linb);
    \draw[flow] (sinb) -- (dots);
    \draw[flow] (dots) -- (lout);
    \node[sml, anchor=south] at (5.6,0.0) {$\bm\eta_1$};
    \node[sml, anchor=south] at (11.45,0.0) {$\bm\eta_2$};
    \node[sml, anchor=south] at (12.42,0.0) {$\bm\eta_{L-1}$};
    \draw[flow] (lout) -- (out);
    \node[io, text=lnfReduced] (q) at (-0.95,1.6) {$\checkbmq$};
    \node[hyper, minimum width=12.5cm, anchor=west] (hyp) at (0,1.6) {hypernetwork:\quad $\bm\beta_l(\checkbmq)=\bm{A}_l\,\checkbmq+\bm{a}_l$\quad or a smooth multilayer perceptron};
    \draw[modl] (q) -- (hyp);
    \foreach \n/\l in {a/1, b/2}
        \draw[modu] (sum\n |- hyp.south) -- node[sml, right=1pt, pos=0.3, text=lnfModulation] {$\bm\beta_{\l}(\checkbmq)$} (sum\n.north);
    \draw[modu, densely dashed] (11.9,0 |- hyp.south) -- node[sml, right=1pt, pos=0.3, text=lnfModulation] {$\bm\beta_{l}(\checkbmq)$} (11.9,0.12);
    \fill[lnfDiscreteFill, draw=lnfDiscrete, rounded corners=1pt] (3.4,-1.37) rectangle (3.75,-1.13);
    \node[lbl, anchor=west] at (3.8,-1.25) {shared weights};
    \fill[lnfModulationFill, draw=lnfModulation, rounded corners=1pt] (7.3,-1.37) rectangle (7.65,-1.13);
    \node[lbl, anchor=west] at (7.7,-1.25) {hypernetwork and modulations};
    \begin{scope}[shift={(0.3,-6.75)}]
        \node[ttl, anchor=west] at (-1.5,4.55) {(b) State reduction $\tilde\reduction_{\bm\theta}=(\tilde\pointreduction_{\bm\theta},\tilde\tanred)$: computed with the embedding, no encoder network};
        \draw[thumb] (-1.15,2.15) rectangle (1.15,3.45);
        \draw[thumb] (-1.15,-0.35) rectangle (1.15,0.95);
        \foreach \s in \obspts {
            \node[obs] at ({-0.95+\tw*\s},{2.8+\lnfropey{0.36}{150}{0}}) {};
            \node[obs] at ({-0.95+\tw*\s},{0.3+\lnfropey{0.36}{150}{0}}) {};
            \draw[-{Stealth[length=3pt,width=2.6pt]}, lnfDefBody, line width=0.6pt] ({-0.95+\tw*\s},{0.3+\lnfropey{0.36}{150}{0}}) -- ++(0.03,{sign(cos(360*\s+20))*(0.16+0.14*abs(cos(360*\s+20)))});
        }
        \node[sml, anchor=south] at (0,3.47) {$\conf$ observed on $\grid$};
        \node[sml, anchor=south] at (0,0.97) {$\dconf$ observed on $\grid$};
        \draw[redbox] (1.9,1.7) rectangle (14.2,4.05);
        \node[sml, anchor=north west, text=lnfReduced] at (2.0,4.0) {point reduction: auto-decoding with $K$ gradient steps on $\ell^{\mathrm{rec}}$};
        \foreach \n/\xc/\w/\lab in {0/3.35/0/{\checkbmq^{(0)}=\bm{0}}, 1/7.45/0.55/{\checkbmq^{(1)}}, K/12.65/0.97/{\checkbmq^{(K)}}} {
            \draw[thumb] (\xc-1.15,2.3) rectangle (\xc+1.15,3.5);
            \draw[lnfDefBody!50, line width=1.1pt] plot[domain=0:1, samples=40, variable=\s] ({\xc-0.95+\tw*\s},{2.9+\w*\lnfropey{0.36}{150}{0}+(1-\w)*0.13*sin(200*\s)});
            \foreach \s in \obspts
                \node[obs] at ({\xc-0.95+\tw*\s},{2.9+\lnfropey{0.36}{150}{0}}) {};
            \node[sml, anchor=north, text=lnfDefBody] at (\xc,2.28) {$\pointembedding_{\bm\theta}\bigl(\lab\bigr)$};
            \coordinate (tw\n) at (\xc-1.15,2.9);
            \coordinate (te\n) at (\xc+1.15,2.9);
        }
        \node[font=\small] (bdots) at (10.95,2.9) {$\cdots$};
        \draw[modl] (te0) -- node[sml, above=1pt, text=lnfReduced] {$-\alpha\,\nabla_{\checkbmq}\ell^{\mathrm{rec}}$} (tw1);
        \draw[modl] (te1) -- node[sml, above=1pt, text=lnfReduced] {$-\alpha\,\nabla_{\checkbmq}\ell^{\mathrm{rec}}$} (bdots);
        \draw[modl] (bdots) -- (twK);
        \draw[flow] (1.15,2.8) -- (1.9,2.8);
        \node[io, anchor=west, text=lnfReduced] (qc) at (14.9,2.9) {$\checkbmq=\tilde\pointreduction_{\bm\theta}(\conf)$};
        \draw[flow] (14.2,2.9) -- (qc);
        \draw[redbox, draw=lnfTangent, fill=lnfTangentFill!45] (1.9,-0.75) rectangle (14.2,1.3);
        \node[sml, anchor=north west, text=lnfTangent] at (10.7,1.25) {tangent-vector reduction};
        \node[op, draw=lnfTangent] (tf) at (3.75,0.38) {tangent fields\\[1pt]$\partial_i\pointembedding_{\bm\theta}(\checkbmq)$ on $\grid$};
        \node[op, draw=lnfTangent] (ip) at (8.2,0.0) {$\tilde M_{ij}=\bigl\langle\partial_i\pointembedding_{\bm\theta},\partial_j\pointembedding_{\bm\theta}\bigr\rangle_{\mymetric,\grid}$\\[2pt]$\tilde r_i=\bigl\langle\partial_i\pointembedding_{\bm\theta},\dconf\bigr\rangle_{\mymetric,\grid}$};
        \node[op, draw=lnfTangent] (ne) at (12.55,0.0) {normal equations\\[1pt]$\tilde{\bm{M}}(\checkbmq)\,\dcheckbmq=\tilde{\bm{r}}$};
        \draw[flow] (tf.east) -- (tf.east -| ip.west);
        \draw[flow] (ip) -- (ne);
        \draw[flow] (1.15,-0.25) -- (ip.west |- 0,-0.25);
        \node[io, anchor=west, text=lnfTangent] (dqc) at (14.9,0.0) {$\dcheckbmq=\tilde\tanred\vert_{\conf}\,\dconf$};
        \draw[flow] (ne) -- (dqc);
        \draw[modl, rounded corners=3pt] (qc.south) |- ($(tf.north)+(0,0.7)$) -- (tf.north);
    \end{scope}
\end{tikzpicture}%
}
\caption{Architecture of an \ac{lnf}. \textbf{(a)}~Embedding by a modulated SIREN~\eqref{eq:embedding_nn}--\eqref{eq:siren_layer}. \textbf{(b)}~State reduction: point reduction~\eqref{eq:auto-decoding} (\emph{top}) and tangent-vector reduction~\eqref{eq:velocity_encoding} (\emph{bottom}).}
\label{fig:lnf_architecture}
\vspace{-0.3cm}
\end{figure}
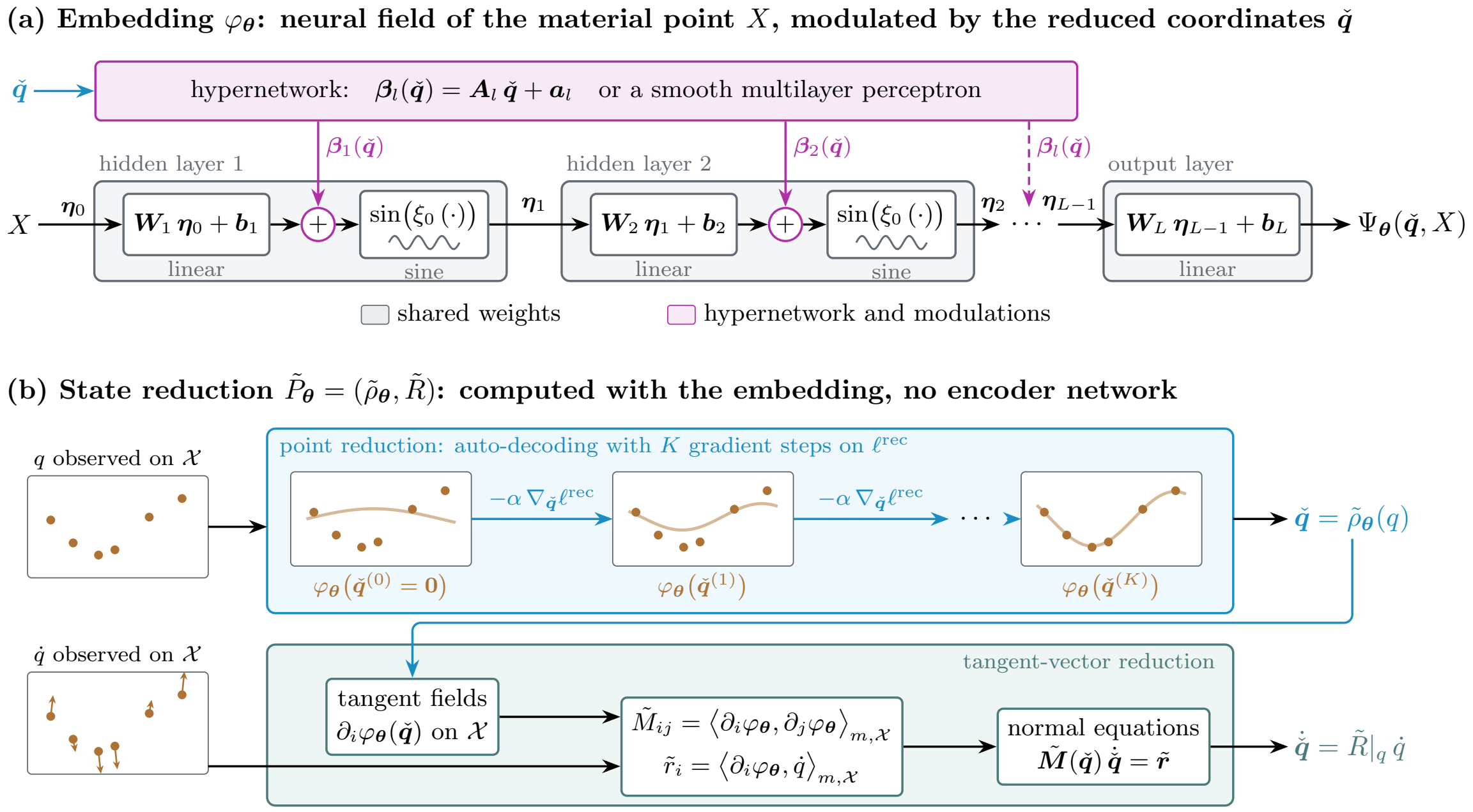

As an embedding $\pointembedding$ maps each reduced configuration $\checkbmq$ to a configuration $\pointembedding(\checkbmq): \body \to \ambientmanifold$, it is equivalently described by a single map $\net : \redmanifold \times \body \to \ambientmanifold$ of both arguments
so that $\pointembedding(\checkbmq) = \net(\checkbmq,\cdot\,)$, i.e., a field over the body conditioned on the reduced coordinates. 
We assume global charts on the three spaces involved: the reduced coordinates $\checkbmq$ are in an open subset of $\euclideanspace^d$, which restricts the topology of $\redmanifold$ accordingly, the material coordinates $X$ are in a domain $\body \subset \euclideanspace^m$ ($\Omega$ for the general fields of Sec.~\ref{subsubsec:lagrangian_density}), and the ambient space is $\ambientmanifold = \euclideanspace^k$.

We parametrize $\net$ by a conditional \ac{inr}, or neural field~\citep{PerezFILM, park2019deepsdf:-ba3,sitzmann2020implicit-436,dupont2022from-0e1}, i.e., a coordinate-based network $\net_{\bm\theta}$ with trainable parameters $\bm\theta$, so that the embedded configurations and their derivatives can be evaluated at arbitrary points of $\body$.
The framework of Sec.~\ref{sec:strucutre_pres_infinite_dim} imposes four requirements on $\net_{\bm\theta}$: 
\emph{(R1) Function-valued embedding.} Each $\pointembedding_{\bm\theta}(\checkbmq)$ must be a function on $\body$, so that the reduced quantities are pullbacks of the full-order functionals;
\emph{(R2) Regularity.} The network $\net_{\bm\theta}$ must be sufficiently continuously differentiable in both arguments for its derivatives in the reduced equations of motion~\eqref{eq:reduced_mass_matrix},~\eqref{eq:reduced_forces_elastic}, and~\eqref{eq:reduced_forces_bending} to exist;
\emph{(R3) Injectivity.} The embedding $\pointembedding$ and its differential $d\pointembedding \vert_{\checkbmq}$ must be injective, so that $\pointembedding(\redmanifold)$ is an embedded submanifold with an invertible $\check{\bm{M}}(\checkbmq)$. Injectivity follows from the projection properties $\pointreduction \circ\pointembedding = \operatorname{id}_{\redmanifold}$ and $\tanred \circ d\pointembedding = \operatorname{id}$, respectively;
and 
\emph{(R4) Admissible configurations.} For continuum systems, each $\pointembedding(\checkbmq)$ should be a configuration, i.e., injective with a deformation gradient $\nabla_X \pointembedding(\checkbmq)$ of full rank, and additionally orientation preserving when $\dim\body=k$, i.e., $\det \nabla_X \pointembedding(\checkbmq) > 0$ on $\body$, as the material is otherwise turned locally inside out.

Any neural field $\net_{\bm\theta}$ satisfies  \emph{(R1)} by construction, as it parametrizes configurations and their spatial derivatives independently of a discretization, and can thus be trained on arbitrary, varying point sets. 
To fulfill \emph{(R2)}, we parametrize $\net_{\bm\theta}$ by a \acf{siren}~\citep{sitzmann2020implicit-436} whose hidden layers are modulated by the reduced coordinates~\citep{dupont2022from-0e1,serrano2023operator-79c} as
\begin{gather}
\label{eq:embedding_nn}
    \net_{\bm{\theta}}(\checkbmq,X) = \bm{W}_{L} \bigl(\sigma_{L-1} \circ \sigma_{L-2} \circ \cdots \circ \sigma_{1}\bigr)(X) + \bm{b}_{L}, \\
\label{eq:siren_layer}
    \sigma_l(\bm{\eta}_{l-1}) = \sin\bigl( \xi_0(\bm{W}_l\,\bm{\eta}_{l-1} + \bm{b}_l + \bm{\beta}_l(\checkbmq)) \bigr),
    \qquad l=1,\ldots,L-1 ,
\end{gather}
where the weights $\bm{W}_l$ and biases $\bm{b}_l$ are shared by all configurations, $\xi_0 > 0$ sets the frequency content of the sine activations, $\bm{\eta}_0=X$ and $\bm{\eta}_l=\sigma_l(\bm{\eta}_{l-1})$ are the hidden features, and the shifts $\bm{\beta}_l$ are feature-wise linear modulations~\citep{PerezFILM} that encode the configuration (Fig.~\ref{fig:lnf_architecture}a). The modulations are computed from the reduced coordinates by a hypernetwork, either a linear map, i.e., $\bm{\beta}_l(\checkbmq) = \bm{A}_l\checkbmq + \bm{a}_l$~\citep{dupont2022from-0e1,serrano2023operator-79c}, or a \ac{mlp} with smooth activations. As a composition of affine maps, sine activations, and a smooth hypernetwork, $\net_{\bm \theta}$ is of class $C^\infty$ in both arguments, and all its derivatives are computed in closed form with the forward pass.

In contrast, \emph{(R3)} and \emph{(R4)} are properties of the learned embedding rather than of the architecture. We promote \emph{(R3)} via the projection loss of Sec.~\ref{subsubsec:projection_loss}, while \emph{(R4)} is not enforced directly. As $\Emb$ is open in $H^s$ (Sec.~\ref{subsec:sobolev_completion}) and the training configurations are admissible, \emph{(R4)} holds for any reconstruction that is sufficiently accurate in $H^s$, which can be promoted, if needed, by adding the spatial derivatives to the reconstruction loss.

\subsubsection{State reduction}
\label{subsubsec:reduction_lnf}

We propose to induce the state reduction $\reduction = (\pointreduction,\tanred)$ of Sec.~\ref{subsubsec:reduction} from the embedding, without an encoder network. The point reduction is the projection~\eqref{eq:point_reduction_metric}, approximated by a few gradient steps, and the tangent-vector reduction is the adjoint~\eqref{eq:velocity_reduction}, available in closed form. Both are evaluated from observations on arbitrary point sets.

\paragraph{Observations.}
\label{subsubsec:quadrature_norms}
A configuration $\conf$ is only known on its observation grid $\grid = \{X_a\}_{a=1}^{\vert \grid \vert} \subset \body$, which may differ between configurations, be irregular, and cover only part of the domain. Therefore, the kinetic-energy metric~\eqref{eq:kinetic_metric_infinite_dim} is replaced by its empirical counterpart
\begin{equation}
\label{eq:empirical_inner_product}
    \langle u, v \rangle_{\mymetric,\grid} = \sum_{a=1}^{\vert \grid \vert} \Delta V_a \, \density(X_a) \, u(X_a) \cdot v(X_a),
    \qquad
    \Vert u \Vert_{\mymetric,\grid}^2 = \langle u, u\rangle_{\mymetric,\grid},
\end{equation}
with volume weights $\Delta V_a > 0$, which converges to $\mymetric$ as the observation grids become dense in $\body$, provided that they define a consistent quadrature rule. It is only a semi-inner product on $\modelspace$, as it vanishes for fields that vanish on $\grid$.

\paragraph{Point reduction by auto-decoding.}
We obtain the point reduction~\eqref{eq:point_reduction_metric} via auto-decoding~\citep{park2019deepsdf:-ba3}, i.e., by minimizing the reconstruction loss
\begin{equation}
\label{eq:reconstruction_loss}
    \ell^{\mathrm{rec}}(\checkbmq; \conf) = \bigl\Vert \pointembedding(\checkbmq) - \conf \bigr\Vert_{\mymetric,\grid}^2,
    \qquad
    \partial_i \ell^{\mathrm{rec}}(\checkbmq; \conf) = 2 \, \bigl\langle \partial_i \pointembedding(\checkbmq), \, \pointembedding(\checkbmq) - \conf \bigr\rangle_{\mymetric,\grid},
\end{equation}
over the reduced coordinates. At a stationary point of $\ell^{\mathrm{rec}}$, the residual is orthogonal to all tangent fields in the empirical inner product, as in the optimality condition of the point reduction~\eqref{eq:point_reduction_metric}.
Following~\citet{serrano2023operator-79c}, we use $K$ gradient descent steps,
\begin{equation}
\label{eq:auto-decoding}
    \checkbmq^{(0)} = \bm{0}, \qquad \checkbmq^{(k)} = \checkbmq^{(k-1)} - \alpha \, \nabla_{\checkbmq} \ell^{\mathrm{rec}}\bigl( \checkbmq^{(k-1)}; \conf \bigr),
    \qquad k = 1, \ldots, K,
\end{equation}
and denote the resulting approximate point reduction by $\tilde\pointreduction_{\bm\theta}(\conf) := \checkbmq^{(K)}$ (Fig.~\ref{fig:lnf_architecture}b, top). The map $\tilde\pointreduction_{\bm\theta}$ is smooth and depends on the configuration only through its values on the observation grid. We use the same small, fixed $K$ during training and inference and train the embedding together with the step size $\alpha$ (Sec.~\ref{subsec:lnf_training}). The reduction is thereby amortized, as new states are encoded at the same cost as during training without storing latent codes. As $\checkbmq^{(K)}$ is in general not a stationary point of $\ell^{\mathrm{rec}}$, the projection property $\pointreduction \circ \pointembedding = \operatorname{id}_{\redmanifold}$ does not hold exactly for $\tilde\pointreduction_{\bm\theta}$, which we address with the projection loss of Sec.~\ref{subsubsec:projection_loss}.

\paragraph{Tangent-vector reduction.}
\label{subsubsec:velocity_training}
The tangent-vector reduction is the adjoint~\eqref{eq:velocity_reduction} at $\checkbmq = \tilde\pointreduction_{\bm\theta}(\conf)$, i.e., the solution of the least-squares problem~\eqref{eq:velocity_least_squares}. With the empirical inner product~\eqref{eq:empirical_inner_product}, it is given in closed form as the solution $\dcheckbmq = \tilde\tanred\vert_{\conf}\,\dconf$ of the normal equations 
\begin{equation}
\label{eq:velocity_encoding}
    \tilde{\bm{M}}(\checkbmq) \, \dcheckbmq = \tilde{\bm{r}},
    \qquad \text{with} \qquad
    \tilde M_{ij} = \bigl\langle \partial_i \pointembedding(\checkbmq), \, \partial_j \pointembedding(\checkbmq) \bigr\rangle_{\mymetric,\grid},
    \qquad
    \tilde r_i = \bigl\langle \partial_i \pointembedding(\checkbmq), \, \dconf \bigr\rangle_{\mymetric,\grid}.
\end{equation}
The map $\tilde\tanred\vert_{\conf}$ (Fig.~\ref{fig:lnf_architecture}b, bottom) is the pseudo-inverse of $d\pointembedding\vert_{\checkbmq}$ used in~\citet{dashtbayaz2025physics-informed-04b}, here weighted by the kinetic-energy metric. The matrix $\tilde{\bm{M}}$ is positive-definite if and only if the tangent fields $\partial_i\pointembedding(\checkbmq)$ are linearly independent on $\grid$, which requires $k\,\vert\grid\vert \geq d$. In this case, $\tilde\tanred$ satisfies the second projection property in~\eqref{eq:projection_property_inf} exactly, also for~\eqref{eq:empirical_inner_product}.

Together, the two maps define the state reduction $\tilde\reduction_{\bm\theta}(\conf,\dconf) = \bigl( \tilde\pointreduction_{\bm\theta}(\conf),\; \tilde\tanred\vert_{\conf}\,\dconf \bigr)$ of an \ac{lnf}, the counterpart of~\eqref{eq:state_reduction} for observed states. For configurations that do not lie on $\pointembedding(\redmanifold)$, the reduced velocity differs from the time derivative of the encoded configuration by the term~\eqref{eq:velocity_mismatch}, evaluated with the empirical inner product, and by the error of the $K$-step approximation. Encoded trajectories therefore satisfy $\dcheckbmq = \frac{d}{dt}\checkbmq$ up to the reduction error. 

\subsection{Training of the Embedding}
\label{subsec:lnf_training}

The embedding is learned from $N$ snapshots of configurations $\conf^{(n)}$ (and velocities $\dconf^{(n)}$), each observed on its own grid $\grid^{(n)}$. We minimize the average reconstruction loss~\eqref{eq:reconstruction_loss} of the encoded snapshots, which approximates their squared distance to the embedded submanifold in the kinetic-energy norm. For an affine embedding and an exact reduction, this is the \ac{pod} of the centered snapshots, which the neural embedding~\eqref{eq:embedding_nn} generalizes to a curved submanifold. Two losses on the state reduction complement it (see Algorithm~\ref{alg:lnf_training}).

\begin{algorithm}[t]
\caption{Training of the embedding of an \ac{lnf}}
\label{alg:lnf_training}
\newcommand{\algpr}[1]{{\color{lnfReducedBase}#1}}
\newcommand{\algtr}[1]{{\color{lnfTangentBase}#1}}
\begin{algorithmic}[1]
\Require snapshots $\{(\conf^{(n)},\dconf^{(n)})\}_{n=1}^{N}$ observed on grids $\grid^{(n)}$; number of inner steps $K$; weights $\lambda_{\mathrm{vel}},\lambda_{\mathrm{proj}}$
\Ensure parameters $\bm\theta$ of the embedding $\pointembedding_{\bm\theta}$ and step size $\alpha$
\State initialize $\bm\theta$ and $\alpha$
\Repeat
    \State sample a batch of snapshots
    \For{each snapshot $(\conf,\dconf)$ of the batch, observed on $\grid$}
        \State \algpr{$\checkbmq\gets\bm{0}$} \Comment{\algpr{point reduction~\eqref{eq:auto-decoding}}}
        \For{\algpr{$k=1,\ldots,K$}}
            \State \algpr{$\checkbmq \gets \checkbmq - \alpha\,\nabla_{\checkbmq}\ell^{\mathrm{rec}}(\checkbmq;\conf)$} \Comment{\algpr{gradient step on~\eqref{eq:reconstruction_loss}}}
        \EndFor
        \State \algtr{evaluate the tangent fields $\partial_i\pointembedding_{\bm\theta}(\checkbmq)$ on $\grid$} \Comment{\algtr{tangent-vector reduction~\eqref{eq:velocity_encoding}}}
        \State \algtr{$\tilde M_{ij}\gets\langle\partial_i\pointembedding_{\bm\theta}(\checkbmq),\partial_j\pointembedding_{\bm\theta}(\checkbmq)\rangle_{\mymetric,\grid}$, \ $\tilde r_i\gets\langle\partial_i\pointembedding_{\bm\theta}(\checkbmq),\dconf\rangle_{\mymetric,\grid}$} \Comment{\algtr{inner products~\eqref{eq:empirical_inner_product}}}
        \State \algtr{solve the $d\times d$ system $\tilde{\bm{M}}\,\dcheckbmq=\tilde{\bm{r}}$} \Comment{\algtr{normal equations}}
        \State evaluate $\ell^{\mathrm{rec}}(\checkbmq;\conf)$, $\ell^{\mathrm{vel}}(\conf,\dconf)$, and $\ell^{\mathrm{proj}}(\conf)$ \Comment{\eqref{eq:reconstruction_loss}, \eqref{eq:velocity_reconstruction_loss}, \eqref{eq:projection_loss}}
    \EndFor
    \State $(\bm\theta,\alpha) \gets (\bm\theta,\alpha) - \gamma\,\nabla_{(\bm\theta,\alpha)}\,\mathcal{J}_{\mathrm{batch}}$ \Comment{$\mathcal{J}_{\mathrm{batch}}$: batch average of~\eqref{eq:loss}}
\Until{convergence}
\end{algorithmic}
\end{algorithm}

\paragraph{Velocity loss.}
When velocities $\dconf^{(n)}$ are observed, we penalize their component orthogonal to the tangent space of the embedded submanifold, which the \ac{rom} cannot represent, via 
\begin{equation}
\label{eq:velocity_reconstruction_loss}
    \ell^{\mathrm{vel}}(\conf, \dconf) = \bigl\Vert \dconf - d\pointembedding\vert_{\checkbmq} \, \dcheckbmq \bigr\Vert_{\mymetric,\grid}^2,
    \qquad
    (\checkbmq,\dcheckbmq) = \tilde\reduction_{\bm\theta}(\conf,\dconf).
\end{equation}
This trains the tangent spaces of $\pointembedding(\redmanifold)$, which determine the reduced mass matrix and forces.\looseness-1

\paragraph{Projection loss.}
\label{subsubsec:projection_loss}

Encoding the initial conditions of the reduced dynamics consistently requires the projection property $\pointreduction \circ \pointembedding = \operatorname{id}_{\redmanifold}$, which $\tilde{\pointreduction}_{\bm{\theta}}$ satisfies only approximately (Sec.~\ref{subsubsec:reduction_lnf}). We enforce it softly via the loss  
\begin{equation}
\label{eq:projection_loss}
    \ell^{\mathrm{proj}}(\conf)
    = \bigl\Vert \bm{e}_{\mathrm{p}}(\checkbmq) \bigr\Vert_{\check{\mymetric}}^2
    = \bm{e}_{\mathrm{p}}^{\trsp} \, \check{\bm{M}}(\checkbmq) \, \bm{e}_{\mathrm{p}},
    \qquad \text{with} \qquad \bm{e}_{\mathrm{p}}(\checkbmq) = 
    \tilde\pointreduction_{\bm\theta}\bigl( \pointembedding_{\bm\theta}(\checkbmq) \bigr) - \checkbmq,
\end{equation}
where $\pointembedding_{\bm\theta}(\checkbmq)$ is encoded on the training observation grid and $\checkbmq = \tilde\pointreduction_{\bm\theta}(\conf)$. In practice, we use the Euclidean norm instead of the reduced metric to avoid its computation in the training loop, at the cost of invariance under reparametrizations of $\redmanifold$. As $\redmanifold$ is finite-dimensional, both norms enforce the same condition. 
The loss~\eqref{eq:projection_loss} also promotes \emph{(R3)}.

\paragraph{Training objective.}
\label{subsubsec:meta_learning}

Combining the losses above, the embedding is trained by minimizing
\begin{equation}
\label{eq:loss}
    \mathcal{J}(\bm\theta,\alpha) = \frac{1}{N} \sum_{n=1}^{N} 
    \Bigl[
        \ell^{\mathrm{rec}}\bigl( \tilde\pointreduction_{\bm\theta}(\conf^{(n)}); \conf^{(n)} \bigr)
        + \lambda_{\mathrm{vel}} \, \ell^{\mathrm{vel}}\bigl( \conf^{(n)}, \dconf^{(n)} \bigr)
        + \lambda_{\mathrm{proj}} \, \ell^{\mathrm{proj}}\bigl( \conf^{(n)} \bigr)
    \Bigr],
\end{equation}
with $\lambda_{\mathrm{vel}}, \lambda_{\mathrm{proj}} \geq 0$. The objective depends on $\bm\theta$ both directly and through $\tilde\pointreduction_{\bm\theta}(\conf^{(n)})$, i.e., through the $K$ gradient steps~\eqref{eq:auto-decoding}, which we unroll and backpropagate through.
This scheme corresponds to second-order meta-learning with context adaptation~\citep{zintgraf2018fast-d55,serrano2023operator-79c}, with the reduced coordinates adapted to each snapshot in the inner loop and the embedding parameters updated in the outer loop.
Unlike in standard meta-learning, the inner and outer losses are evaluated on the same observations.

\subsection{Reduced Dynamics}
\label{subsec:latent_dyn}
\label{subsec:intrusive}

The reduction of Sec.~\ref{subsec:MOR_infinite_dim} requires not only an embedding $\pointembedding$ but also the functionals $\lagrangian$, $\mathcal{R}$, and $\tau$ that define the \ac{fom}. To treat all levels of knowledge of the latter within a single formulation, we distinguish two sets of parameters in the \ac{rom}, namely the parameters $\bm\theta$ of the embedding $\pointembedding_{\bm\theta}$ (Sec.~\ref{subsec:lnf_training}) and the physical parameters $\bm\mu$ of the functionals $\lagrangian_{\bm\mu}$ and $\mathcal{R}_{\bm\mu}$, e.g., elastic moduli, wave speed, or damping coefficients. By Proposition~\ref{prop:reduced_eom}, pulling back $\lagrangian_{\bm\mu}$, $\mathcal{R}_{\bm\mu}$, and $\tau$ through $\pointembedding_{\bm\theta}$ yields the reduced equations of motion
\begin{equation}
\label{eq:lnf_rom}
    \check{\bm{M}}_{\bm\mu,\bm\theta}(\checkbmq) \, \ddcheckbmq + \check{\bm{c}}_{\bm\mu,\bm\theta}(\checkbmq, \dcheckbmq) + \check{\bm{D}}_{\bm\mu,\bm\theta}(\checkbmq) \, \dcheckbmq + \check{\bm{g}}_{\bm\mu,\bm\theta}(\checkbmq) = \check{\bm{\tau}}_{\bm\theta}(\checkbmq, t).
\end{equation}
The embedding parameters $\bm\theta$ fix the reduced manifold the dynamics evolve on, and the physical parameters $\bm\mu$ the forces acting on it, defining the same physical model for any $\pointembedding_{\bm\theta}$.

We distinguish three settings, depending on the available knowledge of the \ac{fom}. In the intrusive setting, the functionals and their parameters are known, and~\eqref{eq:lnf_rom} is fully determined by the embedding (Sec.~\ref{subsubsec:latent_known}). The other two settings are non-intrusive: either the functional form of $\lagrangian_{\bm\mu}$ and $\mathcal{R}_{\bm\mu}$ is known and only $\bm\mu$ is identified from data (Sec.~\ref{subsubsec:latent_param_id}), or it is unknown and the pullback $\lagrangian_{\bm\mu} \circ \embedding_{\bm\theta}$ is replaced by a reduced Lagrangian learned on $\redmanifold$ (Sec.~\ref{subsubsec:latent_lnn}).
In both non-intrusive settings, we first train the embedding and fix $\bm\theta$, then encode the training trajectories once into reduced trajectories $\{(\checkbmq^{(n)}(t_k), \dcheckbmq^{(n)}(t_k))\}$ from which we learn the reduced dynamics. This two-stage procedure decouples the geometry of the reduced manifold, learned from snapshots alone, from the reduced dynamics. 

\subsubsection{Intrusive case: Known model}
\label{subsubsec:latent_known}

In the intrusive setting, all terms of~\eqref{eq:lnf_rom} are integrals over the body of known densities, which we approximate by a quadrature rule $\{(X_p, \Delta V_p)\}_{p=1}^{N_p}$, e.g., 
\begin{equation}
\label{eq:physics_quadrature}
    \check M_{ij}(\checkbmq) = 
    \int_{\body} \density \, \partial_i \pointembedding(\checkbmq) \cdot \partial_j \pointembedding(\checkbmq) \, dX
    \approx
    \sum_{p=1}^{N_p} \Delta V_p \, \density(X_p) \,
    \partial_i \pointembedding_{\bm{\theta}}(\checkbmq)(X_p) \cdot \partial_j \pointembedding_{\bm{\theta}}(\checkbmq)(X_p),
\end{equation}
for the mass-inertia matrix, and analogously for the Coriolis, damping, elastic, gravitational, and external forces of Corollary~\ref{cor:reduced_eom_cm}. As the embedding is defined at every material point $X$, the quadrature nodes are chosen independently of the observation grids. This decouples the resolution of the data, at which the training losses are evaluated, from the accuracy of the reduced dynamics, which additionally require spatial derivatives at the quadrature nodes.

The quadrature preserves the Lagrangian structure of the \ac{rom}. If the same rule is used for all reduced quantities, their approximations are exactly the mass-inertia matrix, Coriolis forces, and potential forces of the correspondingly discretized reduced Lagrangian~\eqref{eq:red_lagrangian_density}, and the damping matrix of the corresponding dissipation functional, as differentiation with respect to $\checkbmq$ and $\dcheckbmq$ commutes with the quadrature sum. Provided that the quadrature mass matrix is positive-definite, i.e., that the tangent fields are linearly independent on the quadrature nodes, the numerical \ac{rom} is thus itself a Lagrangian system and satisfies the energy balance of Proposition~\ref{prop:energy_balance} exactly for the quadrature approximation of the energy. The quadrature therefore only affects the accuracy of the \ac{rom}, not its structure.

\subsubsection{Non-intrusive case: Identification of physical parameters}
\label{subsubsec:latent_param_id}
If the functional form of $\lagrangian_{\bm\mu}$ and $\mathcal{R}_{\bm\mu}$ is known but the physical parameters $\bm{\mu}$ are unknown, we identify the latter from the encoded training trajectories. As the embedding is fixed, we omit the dependence of the reduced quantities on $\bm\theta$ in the following.

Many Lagrangian systems depend linearly on (some of) their parameters, e.g., the sine-Gordon equation, the Saint Venant Model model, and Rayleigh damping. Their potential and Rayleigh functional are of the form $V_{\bm\mu} = \sum_{r=1}^{N_{\bm\mu}} \mu_r \, V_r$ and $\mathcal{R}_{\bm\mu} = \sum_{r=1}^{N_{\bm\mu}} \mu_r \, \mathcal{R}_r$,
with parameter-free functionals $V_r$ and $\mathcal{R}_r$. The pullback, and thus the reduced forces, is linear, i.e., $\check{\bm{g}}_{\bm\mu} + \check{\bm{D}}_{\bm\mu} \dcheckbmq = \sum_r \mu_r \, \check{\bm{k}}_r$, with kernels $\check{\bm{k}}_r(\checkbmq, \dcheckbmq) = \nabla_{\checkbmq} \bigl( V_r \circ \pointembedding \bigr)(\checkbmq)
    + \nabla_{\dcheckbmq} \bigl( \mathcal{R}_r \circ \embedding \bigr)(\checkbmq, \dcheckbmq)$, which depend only on the embedding. The reduced equations~\eqref{eq:lnf_rom} then take the equivalent form
\begin{equation}
\label{eq:linear_in_parameters}
    \sum_{r=1}^{N_{\bm\mu}} \mu_r \, \check{\bm{k}}_r(\checkbmq, \dcheckbmq)
    = \check{\bm{\tau}}(\checkbmq, t) - \frac{d}{dt} \bigl( \check{\bm{M}} \, \dcheckbmq \bigr) 
    + \tfrac{1}{2} \, \nabla_{\checkbmq} \bigl( \dcheckbmq^{\trsp} \check{\bm{M}} \, \dcheckbmq \bigr),
\end{equation}
which is linear in $\bm\mu$. Unknown gains $\kappa_r$ of external forces $\tau = \sum_r\kappa_r\tau_r$ are identified together with $\bm\mu$ by moving the terms $\kappa_r\,(d\pointembedding)^*\tau_r$ to the left-hand side.
Without a known external force, the reduced equations of motion are invariant under a common rescaling of $\lagrangian$, $\mathcal{R}$, and $\tau$, so that only the ratios $\mu_r / \density$ are identifiable and we fix $\density = 1$.

The momentum form~\eqref{eq:linear_in_parameters} contains the reduced accelerations only through a total time derivative, which, following~\citet{messenger2021weak-d9c}, we transfer to a smooth test function $\psi(t)$ that vanishes at the ends of a time window $[t_a, t_b]$. Multiplying~\eqref{eq:linear_in_parameters} by $\psi$ and integrating by parts gives
\begin{equation}
\label{eq:weak_form_parameters}
    \sum_{r=1}^{N_{\bm\mu}} \mu_r \int_{t_a}^{t_b} \psi \, \check{\bm{k}}_r \, dt
    =
    \int_{t_a}^{t_b} \dot\psi \, \check{\bm{M}} \, \dcheckbmq \, dt
    + \int_{t_a}^{t_b} \psi \, \Bigl( \tfrac{1}{2} \, \nabla_{\checkbmq} \bigl( \dcheckbmq^{\trsp} \check{\bm{M}} \, \dcheckbmq \bigr) + \check{\bm{\tau}} \Bigr) \, dt ,
\end{equation}
which only involves the reduced configurations and velocities. Stacking the $d$ equations of all windows and trajectories yields an overdetermined linear system in $\bm\mu$, which we solve in the least-squares sense. 
The reduction error of the encoded trajectories (Sec.~\ref{subsubsec:reduction_lnf}) biases the estimates by an amount that vanishes with the reconstruction error of the embedding.

For models that are nonlinear in their parameters, or to fit full trajectories instead of the equations at each time, we integrate~\eqref{eq:lnf_rom} from the encoded initial states and minimize the error between predicted and encoded reduced trajectories,
\begin{equation}
\label{eq:rollout_loss}
    \min_{\bm{\mu}} \;
    \frac{1}{N_{\mathrm{tr}}} \sum_{n=1}^{N_{\mathrm{tr}}} \sum_{k=1}^{T}
    \Bigl(
        \bigl\Vert \checkbmq^{(n)}_{\bm{\mu}}(t_k) - \checkbmq^{(n)}(t_k) \bigr\Vert^2
        + \bigl\Vert \dcheckbmq^{(n)}_{\bm{\mu}}(t_k) - \dcheckbmq^{(n)}(t_k) \bigr\Vert^2
    \Bigr),
\end{equation}
where $(\checkbmq^{(n)}_{\bm{\mu}}, \dcheckbmq^{(n)}_{\bm{\mu}})$ is the solution of~\eqref{eq:lnf_rom} for the parameters $\bm\mu$. 
In both approaches, the identified $\bm{\mu}$ are those of the full-order functionals and thus retain their physical meaning.

\subsubsection{Non-intrusive case: Learned reduced Lagrangian}
\label{subsubsec:latent_lnn}

If the functional form of the energy densities is itself unknown, e.g., for an unknown constitutive law, the reduced quantities cannot be computed from the embedding. We then retain the Lagrangian structure of the \ac{rom} by learning a Lagrangian directly on the reduced manifold. Following~\citet{friedl2025riemannian-199}, we parametrize
\begin{equation}
\label{eq:latent_lagrangian}
    \hat{\lagrangian}_{\bm\zeta}(\checkbmq, \dcheckbmq)
    = \tfrac{1}{2} \, \dcheckbmq^{\trsp} \hat{\bm{M}}_{\bm\zeta}(\checkbmq) \, \dcheckbmq
    - \hat V_{\bm\zeta}(\checkbmq),
    \qquad
    \hat{\bm{M}}_{\bm\zeta}(\checkbmq) = \operatorname{Exp}_{\bm{I}}\bigl( \bm{U}_{\bm\zeta}(\checkbmq) \bigr) = \exp\bigl( \bm{U}_{\bm\zeta}(\checkbmq) \bigr),
\end{equation}
where two \acp{mlp} output the potential $\hat V_{\bm\zeta}$ and the $d(d+1)/2$ independent entries of the symmetric matrix $\bm{U}_{\bm\zeta}(\checkbmq)$, identified with a tangent vector at the identity of the manifold of symmetric positive-definite matrices. As the matrix exponential of a symmetric matrix is symmetric positive-definite, $\hat{\bm{M}}_{\bm\zeta}$ is a valid reduced mass matrix for all parameters.  
The reduced equations of motion are of the form~\eqref{eq:lnf_rom}, with the mass matrix $\hat{\bm{M}}_{\bm\zeta}$, the Coriolis forces given by its Christoffel symbols, the potential forces $\nabla_{\checkbmq} \hat V_{\bm\zeta}$, and a learned Rayleigh dissipation with a positive semi-definite damping matrix. We train the parameters $\bm\zeta$ with the loss~\eqref{eq:rollout_loss}. In contrast to~\citet{friedl2025riemannian-199}, who train the Lagrangian jointly with a constrained autoencoder on a fixed discretization, we learn it on the mesh-agnostic reduced manifold of the \ac{lnf}, whose embedding is trained beforehand.
 
Known external forces remain covectors on the configuration manifold and are still reduced by the pullback $\check{\bm{\tau}} = (d\pointembedding)^* \tau$ through the trained embedding, which involves no metric. Without such a force, the learned pair $(\hat{\bm{M}}_{\bm\zeta}, \hat V_{\bm\zeta})$ is determined only up to a constant. Compared with the other settings, the learned Lagrangian is not tied to the \ac{fom}'s functionals, i.e., $\hat{\bm{M}}_{\bm\zeta}$ is no longer the pullback of the kinetic-energy metric, and the energy of the learned model does not necessarily coincide with the pullback $\mathcal{E} \circ \embedding$ of the physical energy. Moreover, its accuracy is limited by the coverage of the training trajectories.

\subsection{Inference}
\label{subsec:inference}

\providecommand{\lnfropey}[3]{(#1*sin(360*0.9*\s+#2)+#3*\s*(1-\s))}
\begin{figure}[t]
\centering
\resizebox{\linewidth}{!}{%
\begin{tikzpicture}[>=Stealth,
    lbl/.style={font=\footnotesize, inner sep=1.5pt, align=center},
    sml/.style={font=\scriptsize, inner sep=1.5pt, align=center},
    ttl/.style={font=\small\bfseries, align=center, inner sep=2pt},
    zone/.style={rounded corners=5pt, thick},
    op/.style={draw=lnfReduced, fill=white, thick, rounded corners=2pt, font=\footnotesize, align=center, inner sep=3.5pt},
    net/.style={draw=lnfDiscrete, fill=lnfDiscreteFill, thick, rounded corners=2pt, font=\footnotesize, align=center, inner sep=3.5pt},
    thumb/.style={draw=lnfNeutral, fill=white, rounded corners=1.5pt},
    obs/.style={circle, fill=lnfDefBody, inner sep=0pt, minimum size=3.2pt},
    flow/.style={->, thick, lnfInk},
    red/.style={->, very thick, lnfReduced},
    varr/.style={-{Stealth[length=3pt,width=2.6pt]}, lnfDefBody, line width=0.6pt}]
    \def\obspts{0.05,0.20,0.37,0.48,0.71,0.93}   %
    \def\tw{1.8}                                   %
    \def\ya{0.8}\def\yb{-0.8}                    %
    \draw[zone, draw=lnfFull, fill=lnfFullFill!60] (-2.0,-1.78) rectangle (4.45,1.84);
    \draw[zone, draw=lnfReduced, fill=lnfReducedFill] (4.7,-1.78) rectangle (14.3,1.84);
    \draw[zone, draw=lnfFull, fill=lnfFullFill!60] (14.5,-1.78) rectangle (19.5,1.84);
    \node[ttl, anchor=south] at (1.225,1.87) {Encode};
    \node[ttl, anchor=south] at (9.5,1.87) {Integrate};
    \node[ttl, anchor=south] at (17.0,1.87) {Decode};
    \node[sml, anchor=north, text=lnfFull] at (1.225,-1.83) {full-order state: fields on the body};
    \node[sml, anchor=north, text=lnfReduced] at (9.5,-1.83) {reduced state $(\checkbmq,\dcheckbmq)\in\euclideanspace^{2d}$: latent variables};
    \node[sml, anchor=north, text=lnfFull] at (17.0,-1.83) {full-order state, any points and times};
    \draw[thumb] (-1.5,\ya-0.5) rectangle (0.7,\ya+0.5);
    \draw[thumb] (-1.5,\yb-0.5) rectangle (0.7,\yb+0.5);
    \foreach \s in \obspts {
        \node[obs] at ({-1.3+\tw*\s},{\ya+\lnfropey{0.34}{150}{0}}) {};
        \node[obs] at ({-1.3+\tw*\s},{\yb+\lnfropey{0.34}{150}{0}}) {};
        \draw[varr] ({-1.3+\tw*\s},{\yb+\lnfropey{0.34}{150}{0}}) -- ++(0.03,{sign(cos(360*\s+20))*(0.13+0.1*abs(cos(360*\s+20)))});
    }
    \node[sml, anchor=south] at (-0.4,\ya+0.52) {configuration $\conf_0$ on $\grid$};
    \node[sml, anchor=south] at (-0.4,\yb+0.52) {velocity $\dconf_0$ on $\grid$};
        \node[op, draw=lnfPointRed, fill=lnfPointRedFill, text width=2.9cm] (pr) at (2.75,\ya) {\mbox{point reduction $\tilde\pointreduction_{\bm\theta}$}\\[1pt]{\scriptsize auto-decoding}};
    \node[op, draw=lnfTangRed, fill=lnfTangRedFill, text width=2.9cm] (vr) at (2.75,\yb) {tangent-vector\\\mbox{reduction $\tilde\tanred$}};
    \draw[flow] (0.7,\ya) -- (pr);
    \draw[flow] (0.7,\yb) -- (vr);
    \draw[draw=lnfReduced, fill=white, thick, rounded corners=3pt] (5.9,-1.22) rectangle (11.7,1.5);
    \node[sml, anchor=north, text=lnfReduced] at (8.8,1.48) {reduced equations of motion};
    \node[net, text width=1.75cm, minimum height=1.95cm] (emb) at (7.1,-0.1) {embedding $\net_{\bm\theta}$ at the quadrature nodes};
    \node[op, text width=2.5cm] (mc) at (10.15,0.6) {$\check{\bm{M}}(\checkbmq)$,\; $\check{\bm{c}}(\checkbmq,\dcheckbmq)$};
    \node[op, text width=2.5cm] (dg) at (10.15,-0.1) {$\check{\bm{D}}(\checkbmq)$,\; $\check{\bm{g}}(\checkbmq)$};
    \node[op, text width=2.5cm] (ta) at (10.15,-0.8) {$\check{\bmtau}(\checkbmq,t)$};
    \foreach \b in {mc,dg,ta}
        \draw[flow] (emb.east |- \b) -- (\b);
    \node[op, text width=1.2cm, minimum height=1.95cm] (int) at (12.7,-0.1) {time step\\[3pt]$\displaystyle\int\! dt$};
    \foreach \b in {mc,dg,ta}
        \draw[flow] (\b) -- (\b -| int.west);
    \draw[red] (pr) -- node[lbl, above=1pt, pos=0.42, text=lnfReduced] {$\checkbmq_0$} (5.9,\ya);
    \draw[red, lnfTangRed] (vr) -- node[lbl, below=1pt, pos=0.42, text=lnfTangRed] {$\dcheckbmq_0$} (5.9,\yb);
    \draw[red] (pr) -- (vr);
    \draw[red, rounded corners=3pt] (int.south) -- (12.7,-1.52) -- node[sml, above=-1pt, text=lnfReduced] {current state $(\checkbmq,\dcheckbmq)(t)$} (7.1,-1.52) -- (emb.south);
    \node[net, text width=1.15cm] (dec) at (15.4,\ya) {$\pointembedding_{\bm\theta}$};
    \node[net, text width=1.15cm] (ddec) at (15.4,\yb) {$d\pointembedding_{\bm\theta}\vert_{\checkbmq}$};
    \draw[red, rounded corners=3pt] ($(int.east)+(0,0.45)$) -- (13.65,0.35) -- (13.65,\ya) -- (dec);
    \draw[red, rounded corners=3pt] ($(int.east)+(0,-0.25)$) -- (13.65,-0.35) -- (13.65,\yb) -- (ddec);
    \node[lbl, text=lnfReduced, anchor=south west] at (13.6,\ya+0.06) {$\checkbmq(t)$};
    \node[lbl, text=lnfReduced, anchor=north west] at (13.6,\yb-0.06) {$\dcheckbmq(t)$};
    \draw[red] (dec) -- (ddec);
    \draw[thumb] (16.9,\ya-0.5) rectangle (19.2,\ya+0.5);
    \draw[thumb] (16.9,\yb-0.5) rectangle (19.2,\yb+0.5);
    \draw[lnfDefBody, line width=1.2pt] plot[domain=0:1, samples=50, variable=\s] ({17.1+1.9*\s},{\ya+\lnfropey{0.26}{40}{0}});
    \draw[lnfDefBody, line width=1.2pt] plot[domain=0:1, samples=50, variable=\s] ({17.1+1.9*\s},{\yb+\lnfropey{0.26}{40}{0}});
    \foreach \s in {0.04,0.12,...,1.0}
        \draw[varr] ({17.1+1.9*\s},{\yb+\lnfropey{0.26}{40}{0}}) -- ++(0.02,{sign(cos(360*\s+70))*(0.14+0.14*abs(cos(360*\s+70)))});
    \node[sml, anchor=south] at (17.9,\ya+0.52) {$\conf(t)=\pointembedding_{\bm\theta}(\checkbmq(t))$};
    \node[sml, anchor=south] at (17.9,\yb+0.52) {$\dconf(t)=d\pointembedding_{\bm\theta}\vert_{\checkbmq(t)}\,\dcheckbmq(t)$};
    \draw[flow] (dec) -- (16.9,\ya);
    \draw[flow] (ddec) -- (16.9,\yb);
\end{tikzpicture}%
}
\caption{Inference with a \ac{lnf}. The initial state, observed on an arbitrary set of points, is encoded into the reduced state $(\checkbmq_0,\dcheckbmq_0)$, the reduced equations of motion~\eqref{eq:lnf_rom} are integrated in time, and the reduced trajectory is decoded at arbitrary material points and times.}
\label{fig:lnf_inference}
\vspace{-0.3cm}
\end{figure}
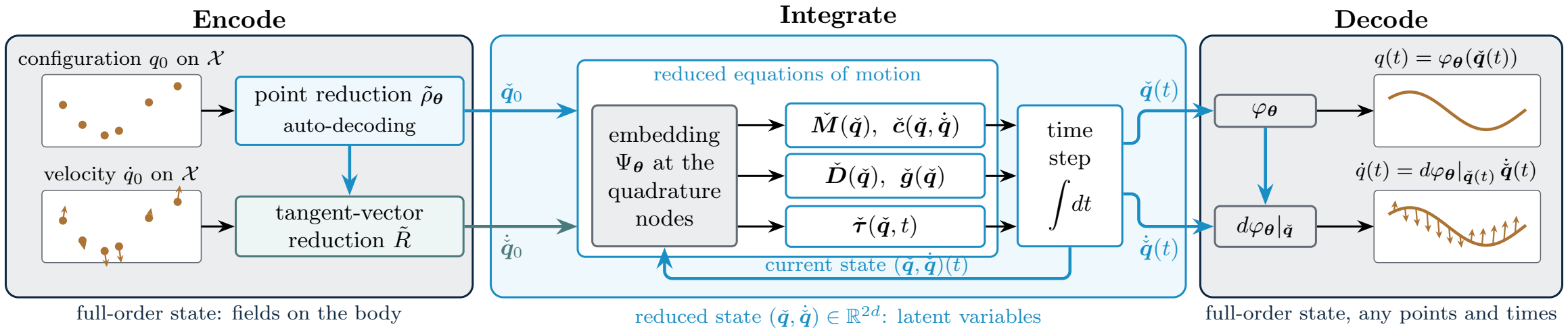

At inference, an \ac{lnf} predicts a new trajectory from an observation of its initial state in three steps (Fig.~\ref{fig:lnf_inference}). First, the initial state $(\conf_0, \dconf_0)$, observed on an arbitrary set of material points, is encoded as $(\checkbmq_0,\dcheckbmq_0) = \tilde\reduction_{\bm\theta}(\conf_0,\dconf_0)$.
Second, the reduced equations of motion~\eqref{eq:lnf_rom} (Sec.~\ref{subsec:latent_dyn}) are integrated in time from $(\checkbmq_0, \dcheckbmq_0)$. Each evaluation of their right-hand side requires the reduced quantities at the quadrature nodes and the solution of a $d \times d$ linear system. As the \ac{lnf} is a continuous-time model, the time integrator and its step size are not tied to the sampling of the training data, and the state can be predicted at arbitrary times. The structural properties of Sec.~\ref{subsec:MOR_infinite_dim} hold for the exact flow of~\eqref{eq:lnf_rom}, and thus up to the discretization error of a general-purpose integrator. A variational integrator applied to the reduced Lagrangian~\citep{marsden2001discrete-6c2} would also preserve the variational structure in discrete time.
Third, the predicted configurations and velocities are decoded through the embedding and its differential, $\conf(t) = \pointembedding(\checkbmq(t))$ and $\dconf(t) = d\pointembedding\vert_{\checkbmq(t)} \, \dcheckbmq(t)$, at arbitrary material points. The cost of a prediction is thus dominated by the time integration of a $d$-dimensional system, whose cost per step scales with the number of quadrature nodes, but not with the resolution of the observations or of the queried predictions. 
\section{Experiments}
\label{sec:experiments}

\providecommand{\reserved}[2]{\par\smallskip\noindent{\setlength{\fboxsep}{3pt}\fcolorbox{red}{red!4}{\parbox[c][#1][c]{\dimexpr\linewidth-2\fboxsep-2\fboxrule\relax}{\centering\small\color{red}#2}}}\par\smallskip}

We evaluate \acp{lnf} on systems of increasing complexity, namely a double pendulum embedded in a scalar field (Sec.~\ref{subsec:exp_pendulum}), the damped and driven sine-Gordon equation (Sec.~\ref{subsec:exp_wave}), and a rope manipulated by a robot in the real world (Sec.~\ref{subsec:exp_rope}).
We compare four \ac{lnf} models covering the three settings of Sec.~\ref{subsec:latent_dyn}. They use known parameters (\emph{LNF}), parameters identified by weak-form least squares (\emph{LNF-LS}) or by differentiating through rollouts (\emph{LNF-rollout}), or a learned reduced Lagrangian akin to~\citet{friedl2025riemannian-199} (\emph{LNF-LNN}).
As baseline without Lagrangian structure, we consider CORAL~\citep{serrano2023operator-79c}, which evolves the latent codes of a conditional \ac{inr} with a \ac{node}~\citep{Chen_NeuralODE}. CORAL is the closest approach to ours, as it relies on the same \ac{inr} and auto-decoding, and matches or outperforms other operator-learning approaches under changes of grid~\citep{serrano2023operator-79c}. 
As CORAL encodes only the field, has 1st-order latent dynamics, and takes no inputs, we train it on the \ac{lnf} embedding, on the state $(\checkbmq, \dcheckbmq)$, and with the inputs (\emph{CORAL~(1st)}), and add a 2nd-order variant (\emph{CORAL~(2nd)}).

The embedding~\eqref{eq:embedding_nn} uses sine activations with $\omega_0 = 30$, the initialization of~\citet{sitzmann2020implicit-436}, and a linear hypernetwork. It is trained as in Sec.~\ref{sec:LNFs} with $K=3$ gradient steps in the point reduction~\eqref{eq:auto-decoding}. The least squares~\eqref{eq:weak_form_parameters} uses the test function $\psi(s) = (1 - s^2)^3$. All models with learned dynamics are trained on the same encoded trajectories, with the loss~\eqref{eq:rollout_loss} on windows of $32$ time steps. LNF-LNN parametrizes $\bm{U}_{\bm\zeta}$ and $\hat V_{\bm\zeta}$ by two \acp{mlp} of $\checkbmq$ with Softplus activations, which output the $d(d+1)/2$ entries of the symmetric matrix $\bm{U}_{\bm\zeta}$ and the scalar potential. 
CORAL's \acp{node} are \acp{mlp} of $(\checkbmq, \dcheckbmq)$ and of the input with SiLU activations. 
These networks have two hidden layers unless stated otherwise.

Rollouts start from the encoded initial state and are integrated with a 4th-order Runge--Kutta scheme. We report the relative $L^2$ errors of the decoded field and velocity as mean $\pm$ standard deviation over the test trajectories. The \emph{reduction floor} is the error of encoding and decoding alone, the \emph{valid time} is the first time at which the field error exceeds $10\%$, and the \emph{energy drift} is $\max_t \vert E(t)-E(0)\vert/\vert E(0)\vert$ of the decoded rollout. A rollout has \emph{diverged} if it becomes non-finite or its energy exceeds ten times its initial value.

\subsection{Double Pendulum Embedded in a Scalar Field}
\label{subsec:exp_pendulum}

\begin{table}[t]
\centering
\caption{Double pendulum. Relative errors in $\%$ (mean $\pm$ standard deviation over the test set) of rollouts within the training horizon (train) and in temporal extrapolation (extrap.). The last column reports the energy drift (unforced), or the relative power balance residual $dE/dt = \bm\tau^{\trsp}\dot{\bm\alpha}$ (forced).}
\label{tab:dp_main}
\footnotesize
\setlength{\tabcolsep}{2.2pt}
\resizebox{\linewidth}{!}{%
\begin{tabular}{@{}c@{\hspace{4pt}}lccccccccc@{}}
\toprule
 & & \multicolumn{2}{c}{Angles $\bm\alpha$ [$\%$]} & \multicolumn{2}{c}{Ang.\ velocities $\dot{\bm\alpha}$ [$\%$]} & \multicolumn{2}{c}{Field $\conf$ [$\%$]} & \multicolumn{2}{c}{Field velocity $\dconf$ [$\%$]} & Energy [$\%$] \\
\cmidrule(lr){3-4} \cmidrule(lr){5-6} \cmidrule(lr){7-8} \cmidrule(lr){9-10}
 & & train & extrap. & train & extrap. & train & extrap. & train & extrap. & \\
\midrule
& \quad Reduction floor & $0.20 \pm 0.07$ & $0.19 \pm 0.09$ & $0.14 \pm 0.05$ & $0.14 \pm 0.05$ & $1.9 \pm 0.1$ & $1.7 \pm 0.1$ & $2.0 \pm 0.4$ & $2.0 \pm 0.3$ & -- \\
\rowcolor{gray!12}
\cellcolor{white} & \multicolumn{10}{l}{\textsc{Pullback of the full-order Lagrangian}} \\
& \quad LNF & $\mathbf{0.38 \pm 0.40}$ & $\mathbf{0.46 \pm 0.67}$ & $\mathbf{0.47 \pm 0.43}$ & $\mathbf{0.71 \pm 1.02}$ & $\mathbf{2.0 \pm 0.3}$ & $\mathbf{1.9 \pm 0.5}$ & $\mathbf{2.1 \pm 0.5}$ & $\mathbf{2.2 \pm 0.9}$ & $\mathbf{(2.2 \pm 0.5) \cdot 10^{-4}}$ \\
& \quad LNF-LS & $\mathit{0.45 \pm 0.38}$ & $\mathit{0.84 \pm 0.54}$ & $\mathit{0.49 \pm 0.41}$ & $\mathit{0.93 \pm 0.91}$ & $\mathbf{2.0 \pm 0.3}$ & $\mathit{2.0 \pm 0.4}$ & $\mathbf{2.1 \pm 0.5}$ & $\mathit{2.3 \pm 0.9}$ & $\mathit{0.16 \pm 0.05}$ \\
& \quad LNF-rollout & $0.56 \pm 0.27$ & $1.2 \pm 0.4$ & $0.77 \pm 0.30$ & $1.8 \pm 0.9$ & $\mathbf{2.0 \pm 0.2}$ & $2.2 \pm 0.3$ & $\mathit{2.2 \pm 0.5}$ & $2.9 \pm 0.7$ & $0.20 \pm 0.10$ \\
\rowcolor{gray!12}
\cellcolor{white} & \multicolumn{10}{l}{\textsc{Learned reduced dynamics}} \\
& \quad LNF-LNN & $2.3 \pm 1.1$ & $5.6 \pm 3.0$ & $2.8 \pm 1.3$ & $6.8 \pm 3.4$ & $3.1 \pm 0.8$ & $6.1 \pm 2.7$ & $3.6 \pm 1.1$ & $7.2 \pm 3.2$ & $3.0 \pm 2.6$ \\
& \quad CORAL (2nd) & $1.2 \pm 0.5$ & $3.4 \pm 2.5$ & $1.7 \pm 0.5$ & $4.5 \pm 2.5$ & $\mathit{2.5 \pm 0.3}$ & $4.1 \pm 2.2$ & $2.8 \pm 0.5$ & $5.2 \pm 2.4$ & $7.2 \pm 7.3$ \\
\multirow{-9}{*}{\rotatebox[origin=c]{90}{\textbf{Unforced}}} & \quad CORAL (1st) & $2.1 \pm 0.6$ & $4.4 \pm 2.6$ & $2.3 \pm 0.5$ & $5.1 \pm 2.7$ & $3.1 \pm 0.5$ & $4.9 \pm 2.3$ & $3.2 \pm 0.5$ & $5.7 \pm 2.5$ & $8.1 \pm 4.6$ \\
\midrule
& \quad Reduction floor & $0.12 \pm 0.04$ & $0.12 \pm 0.04$ & $0.089 \pm 0.038$ & $0.086 \pm 0.038$ & $1.2 \pm 0.1$ & $1.2 \pm 0.1$ & $1.4 \pm 0.3$ & $1.4 \pm 0.3$ & $1.1 \pm 1.2$ \\
\rowcolor{gray!12}
\cellcolor{white} & \multicolumn{10}{l}{\textsc{Pullback of the full-order Lagrangian}} \\
& \quad LNF & $\mathbf{0.14 \pm 0.12}$ & $\mathbf{0.15 \pm 0.13}$ & $\mathbf{0.21 \pm 0.24}$ & $\mathbf{0.22 \pm 0.23}$ & $\mathbf{1.2 \pm 0.1}$ & $\mathbf{1.2 \pm 0.1}$ & $\mathbf{1.4 \pm 0.3}$ & $\mathbf{1.4 \pm 0.3}$ & $\mathbf{0.14 \pm 0.07}$ \\
& \quad LNF-LS & $0.25 \pm 0.12$ & $0.40 \pm 0.23$ & $0.32 \pm 0.24$ & $0.51 \pm 0.30$ & $\mathit{1.3 \pm 0.1}$ & $\mathit{1.3 \pm 0.1}$ & $\mathbf{1.4 \pm 0.3}$ & $\mathit{1.5 \pm 0.3}$ & $\mathit{0.18 \pm 0.13}$ \\
& \quad LNF-rollout & $\mathit{0.21 \pm 0.12}$ & $\mathit{0.29 \pm 0.17}$ & $\mathit{0.31 \pm 0.24}$ & $\mathit{0.42 \pm 0.27}$ & $\mathbf{1.2 \pm 0.1}$ & $\mathit{1.3 \pm 0.1}$ & $\mathbf{1.4 \pm 0.3}$ & $\mathit{1.5 \pm 0.3}$ & $\mathbf{0.14 \pm 0.11}$ \\
\rowcolor{gray!12}
\cellcolor{white} & \multicolumn{10}{l}{\textsc{Learned reduced dynamics}} \\
& \quad LNF-LNN & $2.4 \pm 1.1$ & $4.4 \pm 2.3$ & $4.5 \pm 3.5$ & $8.6 \pm 6.8$ & $2.8 \pm 1.0$ & $4.6 \pm 2.2$ & $4.9 \pm 3.3$ & $8.8 \pm 6.7$ & $3.1 \pm 3.0$ \\
& \quad CORAL (2nd) & $2.2 \pm 1.1$ & $3.9 \pm 2.2$ & $3.5 \pm 1.8$ & $6.2 \pm 3.2$ & $2.7 \pm 0.9$ & $4.2 \pm 2.1$ & $\mathit{3.9 \pm 1.7}$ & $6.4 \pm 3.1$ & $3.7 \pm 3.1$ \\
\multirow{-9}{*}{\rotatebox[origin=c]{90}{\textbf{Forced}}} & \quad CORAL (1st) & $3.9 \pm 2.2$ & $8.0 \pm 5.6$ & $5.8 \pm 3.5$ & $12 \pm 7$ & $4.3 \pm 2.1$ & $8.2 \pm 5.5$ & $6.1 \pm 3.5$ & $12 \pm 7$ & $6.0 \pm 3.6$ \\
\bottomrule
\end{tabular}}
\vspace{-0.3cm}
\end{table}

We first validate the reduction on a system whose exact reduced dynamics are known. We consider a planar double pendulum with joint angles $\bm\alpha = (\alpha_1, \alpha_2)^{\trsp}$ and Lagrangian $\lagrangian_\alpha(\bm\alpha,\dot{\bm\alpha}) = \frac{1}{2} \dot{\bm\alpha}^{\trsp} \bm{M}_{\alpha}(\bm\alpha) \dot{\bm\alpha} - V_\alpha(\bm\alpha)$ with $\bm{M}_{\alpha} =
    \left(\begin{smallmatrix}
        \mu_1 & \mu_{12} \cos(\alpha_1 - \alpha_2) \\
        \mu_{12} \cos(\alpha_1 - \alpha_2) & \mu_2
    \end{smallmatrix}\right)$, 
    $V_\alpha = \mu_{g,1} (1 - \cos\alpha_1) + \mu_{g,2} (1 - \cos\alpha_2)$,
where the constants $\mu$ collect the masses, lengths, and gravity. We embed it in the scalar field $\conf(X, t) = \alpha_1(t) \, e_1(X) + \alpha_2(t) \, e_2(X)$ on $\body = [-1, 1]^2$, with $L^2$-orthonormal Legendre modes $e_1$ and $e_2$. The Lagrangian of the \ac{fom} is then $\lagrangian(\conf, \dconf) = \lagrangian_\alpha(\pi[\conf], \pi[\dconf])$ with $\pi_i[\conf] = \langle \conf, e_i \rangle_{L^2(\body)}$, and the joint torques $\bm\tau(t)$ act through the virtual work $\sum_i \tau_i\, \pi_i[\delta\conf]$. Its dynamics lie on a two-dimensional submanifold. %
As its kinetic energy depends on $\conf$, the state reduction uses the $L^2$ inner product (Sec.~\ref{subsubsec:reduction})

As the \ac{lnf} embedding has no access to the modes, its reduced coordinates are an arbitrary reparametrization $\bm\alpha(\checkbmq) = \pi[\pointembedding_{\bm\theta}(\checkbmq)]$ of the angles. With $\bm{J} = \partial\bm\alpha/\partial\checkbmq$, the pullback gives $\check{\bm{M}} = \bm{J}^{\trsp} \bm{M}_{\alpha}(\bm\alpha) \, \bm{J}$, $\check{\bm{g}} = \bm{J}^{\trsp} \nabla V_\alpha(\bm\alpha)$, and $\check{\bm{\tau}} = \bm{J}^{\trsp} \bm{\tau}(t)$, i.e., the dynamics of the double pendulum. Therefore, the pullback models should be as accurate as the embedding. LNF uses the true constants, while LNF-LS and LNF-rollout identify $(\mu_2, \mu_{12}, \mu_{g,1}, \mu_{g,2})$ with $\mu_1$ fixed, as the unforced motion determines the parameters only up to a common factor.

We consider an \emph{unforced} dataset of $30$ trajectories of $4$~s, starting at rest from angles in $[0, 30^\circ]$, and a \emph{forced} dataset of $160$ trajectories of $7$~s, in which both joints track sinusoidal references. The fields are sampled every $0.01$~s on a $64 \times 64$ grid. For each dataset, we train an \ac{lnf} with $d = 2$ and one hidden layer of width $256$ on the first half of the horizon of $20$ and $128$ trajectories, respectively, subsampled to a $32 \times 32$ grid. We test on the remaining $10$ and $32$ trajectories over the full horizon and grid. The hidden layers have width $32$ for the two networks of LNF-LNN and $64$ for the CORAL models. On the forced dataset, they take the torques as inputs and the \acp{lnf} pull them back to the reduced coordinates.

\begin{figure}[t]
\centering
\includegraphics[width=0.66\linewidth]{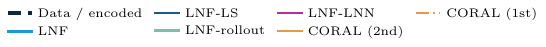}

\begin{subfigure}[t]{0.32\linewidth}
    \centering
    \includegraphics[width=\linewidth]{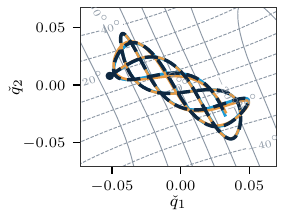}
    \caption{Predicted trajectory (chart)}
    \label{fig:dp_latent_chart}
\end{subfigure}\hfill
\begin{subfigure}[t]{0.32\linewidth}
    \centering
    \includegraphics[width=\linewidth]{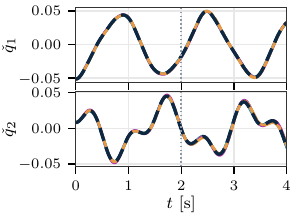}
    \caption{Predicted trajectory (time)}
    \label{fig:dp_latent_trajectory}
\end{subfigure}\hfill
\begin{subfigure}[t]{0.32\linewidth}
    \centering
    \includegraphics[width=\linewidth]{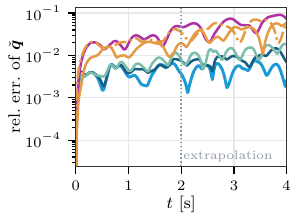}
    \caption{Mean error}
    \label{fig:dp_latent_error}
\end{subfigure}
\caption{Reduced-order dynamics of the unforced double pendulum. (a)--(b)~Encoded and predicted reduced coordinates of one test trajectory, with curves of constant $\alpha_1$ (solid) and $\alpha_2$ (dashed) in~(a). (c)~Mean relative error with respect to the encoded test trajectories. Dotted lines mark the end of the training horizon.}
\label{fig:dp_latent}
\vspace{-0.3cm}
\end{figure}

\begin{figure}[t]
\centering
\includegraphics[width=0.66\linewidth]{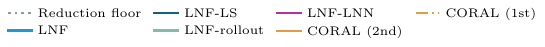}

\begin{subfigure}[b]{0.62\linewidth}
    \centering
    \includegraphics[width=\linewidth]{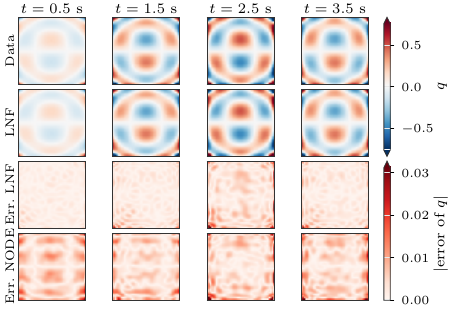}
    \caption{Predictions (\ac{lnf}) and absolute error (\ac{lnf}, CORAL (2nd))}
    \label{fig:dp_fields_fields}
\end{subfigure}\hfill
\begin{subfigure}[b]{0.32\linewidth}
    \centering
    \includegraphics[width=\linewidth]{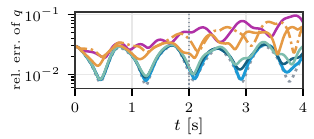}\\
    \includegraphics[width=\linewidth]{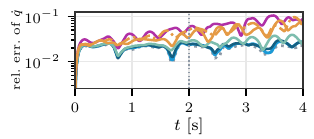}\\
    \includegraphics[width=\linewidth]{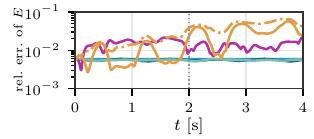}
    \caption{Mean errors}
    \label{fig:dp_fields_errors}
\end{subfigure}
\caption{Decoded fields of the unforced double pendulum. (a) Predictions and absolute errors for one test trajectory. (b) Mean errors of position, velocity, and energy over $10$ test trajectories.}
\label{fig:dp_fields}
\vspace{-0.3cm}
\end{figure}

\paragraph{Unforced dynamics.}

Table~\ref{tab:dp_main} (top) reports the errors of the rollouts within and beyond the training horizon, and their energy drift. The embedding generalizes to the test fields at twice the training resolution. It recovers the angles an order of magnitude more accurately than the fields, as its error is mostly orthogonal to the modes. LNF achieves the lowest errors and stays close to the reduction floor over the full horizon, as its reduced dynamics are those of the exact pendulum in the learned coordinates (Figs.~\ref{fig:dp_latent_chart}--\ref{fig:dp_latent_trajectory}). LNF-LS and LNF-rollout recover the parameters accurately and achieve similar errors. All three significantly outperform the models with learned dynamics, whose errors grow beyond the training horizon (Figs.~\ref{fig:dp_latent_error},~\ref{fig:dp_fields_errors}). For these models, the error comes from the predicted angles. For LNF, it comes only from the reconstruction by the embedding (Fig.~\ref{fig:dp_fields_fields}). The pullback models conserve the physical energy accurately, while that of the learned dynamics drifts (Fig.~\ref{fig:dp_fields_errors}). LNF-LNN conserves its learned energy, which differs from that of the \ac{fom}.

\paragraph{Forced dynamics.}

\begin{figure}[t]
\centering
\includegraphics[width=0.77\linewidth]{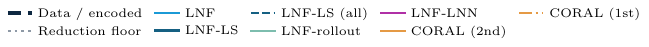}

\begin{subfigure}[t]{0.32\linewidth}
    \centering
    \includegraphics[width=\linewidth]{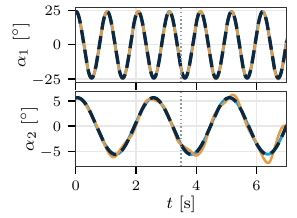}
    \caption{Predicted trajectory (time)}
    \label{fig:dp_forced_tracking}
\end{subfigure}\hfill
\begin{subfigure}[t]{0.32\linewidth}
    \centering
    \includegraphics[width=\linewidth]{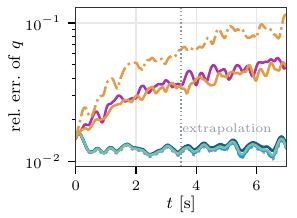}
    \caption{Mean relative field error}
    \label{fig:dp_forced_field}
\end{subfigure}\hfill
\begin{subfigure}[t]{0.32\linewidth}
    \centering
    \includegraphics[width=\linewidth]{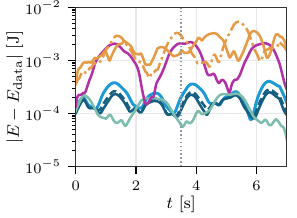}
    \caption{Energy error of (a)}
    \label{fig:dp_forced_energy}
\end{subfigure}
\caption{Forced double pendulum. The energy error is averaged over windows of $0.5$~s. Dotted lines mark the end of the training horizon.}
\label{fig:dp_forced}
\vspace{-0.3cm}
\end{figure}

Table~\ref{tab:dp_main} (bottom) reports the same errors for the forced dataset, with the residual of the power balance in place of the energy drift. The pullback models again stay close to the reduction floor and follow the references over the full horizon. In contrast, the models with learned dynamics are more than an order of magnitude less accurate in the angles (Figs.~\ref{fig:dp_forced_tracking}--\ref{fig:dp_forced_field}). As the torques fix the scale of the Lagrangian, all five constants are identifiable, and LNF-LS recovers them accurately. The pullback models also satisfy the power balance more than an order of magnitude better than the models with learned dynamics (Fig.~\ref{fig:dp_forced_energy}). Their residual is lower than that of the encoded trajectories, which shows that the pullback of the external forces preserves the energy exchange of the \ac{fom}.

\begin{wraptable}{r}{0.6\linewidth}
\centering
\small
\caption{Inference time for the unforced double pendulum. Wall-clock time of one rollout over the $4$\,s test horizon ($400$ steps) on a CPU (Apple M4 Pro, 8 threads, single precision), as median of $10$ runs in batch of $10$ test trajectories.
}
\label{tab:dp_timing}
\resizebox{\linewidth}{!}{%
\begin{tabular}{@{}lrrrr@{}}
\toprule
     & \multicolumn{2}{c}{Single trajectory} & Batched & Real-time \\
    \cmidrule(lr){2-3}\cmidrule(lr){4-4}
    Model & Rollout [ms] & Per step [$\mu$s] & Per traj.\ [ms] & factor \\
    \midrule
    LNF & $4\,163$ & $10\,407$ & $1\,357$ & $0.96\times$ \\
    LNF-LS & $4\,195$ & $10\,487$ & $1\,316$ & $0.95\times$ \\
    LNF-rollout & $4\,124$ & $10\,311$ & $1\,333$ & $0.97\times$ \\
    LNF-LNN & $718$ & $1\,795$ & $101$ & $5.57\times$ \\
    CORAL (2nd) & $71.5$ & $179$ & $8.19$ & $56\times$ \\
    CORAL (1st) & $78.6$ & $196$ & $8.43$ & $51\times$ \\
\bottomrule
\end{tabular}}
\vspace{-0.3cm}
\end{wraptable}
\paragraph{Inference time.}
Table~\ref{tab:dp_timing} reports the time of one rollout. All pullback models integrate the same reduced dynamics and thus have the same cost, which is close to real time and dominated by evaluating the embedding and its first and second derivatives at all quadrature nodes. LNF-LNN and the CORAL models replace these evaluations by small networks and are about $6$ and $55$ times faster, respectively. Batching ten test trajectories reduces the time per trajectory by a factor of $3$ for the pullback models and of $7$--$9$ for the others. The models with learned dynamics are thus faster at inference, but less accurate and without energy conservation (Table~\ref{tab:dp_main}).

\subsection{Sine-Gordon Equation}
\label{subsec:exp_wave}
Next, we compare the three settings of Sec.~\ref{subsec:latent_dyn} with the baselines on a nonlinear wave equation, and study the effect of the training losses, dissipation, forcing, and sparse observations. We consider a scalar field $\conf$ on $\body = [-32, 32]$ with Lagrangian density~\eqref{eq:lagrangian_density} given as 
$L(\conf,\partial_X\conf,\dconf) = \tfrac{1}{2}\,\dconf^2 - \tfrac{c^2}{2} \, (\partial_X \conf)^2 - k\,(1-\cos\conf)$, 
with wave speed $c$ and potential strength $k$. It is subject to the Rayleigh dissipation $\mathcal{R}(\dconf) = \frac{\gamma}{2} \int_{\body} \dconf^2 \, dX$ and to the localized force $\tau[\delta\conf] = \kappa \, u(t) \int_\body b\,\delta\conf\,dX$ with a Gaussian profile $b$ and input $u(t)$. The Lagrange--d'Alembert principle then yields the damped and driven sine-Gordon equation $\ddot\conf = c^2 \, \partial_X^2 \conf - k \sin\conf - \gamma \, \dot\conf + \kappa \, u \, b$ with natural boundary conditions. By Propositions~\ref{prop:reduced_forces} and~\ref{prop:reduced_eom}, the reduced dynamics~\eqref{eq:lnf_rom} read
$    \check{\bm{M}} \, \ddcheckbmq + \check{\bm{c}} + c^2 \, \check{\bm{k}}_{\mathrm{el}} + k \, \check{\bm{k}}_{\mathrm{pot}} + \gamma \, \check{\bm{M}} \, \dcheckbmq
    = \kappa \, u(t) \, \check{\bm{b}}$, 
and are linear in the parameters $\bm\mu = (c^2, k, \gamma, \kappa)$, with
$    \check{M}_{ij} = \int_{\body} \partial_i \pointembedding \, \partial_j \pointembedding \, dX$, 
$    \check{c}_i = \Bigl[ \int_{\body} \partial_i \pointembedding \; \partial_j \partial_l \pointembedding \,dX \Bigr] \dot{\check q}^j \dot{\check q}^l$, 
$    \check b_i = \int_\body b \, \partial_i\pointembedding \, dX $, 
$    \check{k}_{\mathrm{el},i} = \int_{\body} \partial_X \pointembedding \; \partial_X \partial_i \pointembedding \, dX$, 
$    \check{k}_{\mathrm{pot},i} = \int_{\body} \sin (\pointembedding ) \, \partial_i \pointembedding \, dX$. %

Trajectories start from exact two-soliton solutions with $c = k = 1$ and are generated by a variational integrator on $512$ points up to $t=25$. The \emph{conservative} dataset ($\gamma = 0$, $u = 0$) tests energy conservation. The \emph{damped and driven} dataset ($\gamma = 0.05$, $\kappa = 1$, $u(t) = 0.3 \cos(0.8 \, t)$) tests the energy balance under the pullback dissipation and forces. Each dataset has $192$ training trajectories, restricted to $t < 20$ and to every second grid point, and $64$ test trajectories for which $t \geq 20$ is an extrapolation in time. We train an \ac{lnf} with $d = 8$ and two hidden layers of width $128$ with all three losses. The embedding maps the normalized coordinate $X$ to the scalar field value. The hidden layers have width $64$ for the two networks of LNF-LNN and $128$ for the \acp{node}. On the damped and driven dataset, LNF-LNN uses either a Rayleigh or a learned damping matrix. The input $u(t)$ is an additional input of the \acp{node} and acts on all \acp{lnf} through the pulled-back force.

We evaluate the models with \emph{re-injection}, where the rollout is restarted from the encoded ground-truth state every time unit, to measure the accuracy of the reduced vector field itself, and with \emph{full rollouts} from the initial state alone to measure the long-term accuracy and stability. On the damped and driven dataset, we report the energy error and the \emph{power-balance error}, i.e., the ratio of time averages of $\vert dE/dt - P\vert$ and $\vert P \vert$, with $P = -\gamma \int_{\body} \dconf^2 \, dX + \tau[\dconf]$ the power of the true damping and force on the decoded rollout.

\begin{table}[t]
\centering
\caption{Sine-Gordon. Relative errors in $\%$ (mean $\pm$ standard deviation over the test set) for $t<20$, with re-injection and over full rollouts. With re-injection, the energy is reported as error with respect to the data. Over full rollouts, it is reported as drift for the conservative dataset (data: $0.294 \pm 0.245$) and as error with respect to the data for the damped and driven one. The last column reports the power-balance error (data: $5.19 \pm 1.07$).}
\label{tab:wave_main}
\small
\setlength{\tabcolsep}{3pt}
\resizebox{\linewidth}{!}{%
\begin{tabular}{@{}c@{\hspace{4pt}}lccccccc@{}}
\toprule
 & & \multicolumn{3}{c}{Re-injection, $t<20$} & \multicolumn{4}{c}{Full rollout, $t<20$} \\
\cmidrule(lr){3-5} \cmidrule(lr){6-9}
 & & Field $\conf$ [$\%$] & Velocity $\dconf$ [$\%$] & Energy [$\%$] & Field $\conf$ [$\%$] & Valid time [$s$] & Energy [$\%$] & Power bal. [$\%$] \\
\midrule
& Reduction floor & $0.081 \pm 0.055$ & $0.60 \pm 0.28$ & $0.041 \pm 0.066$ & $0.081 \pm 0.055$ & $27 \pm 3$ & $0.31 \pm 0.27$ & -- \\
\rowcolor{gray!12}
\cellcolor{white} & \multicolumn{8}{l}{\textsc{Pullback of the full-order Lagrangian}} \\
& \quad LNF & $\mathbf{0.079 \pm 0.055}$ & $0.86 \pm 0.34$ & $\mathbf{0.044 \pm 0.072}$ & $0.20 \pm 0.19$ & $\mathbf{27 \pm 3}$ & $0.32 \pm 0.28$ & -- \\
& \quad LNF-LS & $\mathbf{0.079 \pm 0.055}$ & $\mathbf{0.84 \pm 0.32}$ & $0.045 \pm 0.072$ & $\mathbf{0.14 \pm 0.11}$ & $\mathbf{27 \pm 3}$ & $\mathbf{0.29 \pm 0.20}$ & -- \\
& \quad LNF-rollout & $\mathbf{0.079 \pm 0.055}$ & $0.86 \pm 0.30$ & $0.047 \pm 0.072$ & $0.18 \pm 0.14$ & $\mathbf{27 \pm 3}$ & $0.39 \pm 0.31$ & -- \\
\rowcolor{gray!12}
\cellcolor{white} & \multicolumn{8}{l}{\textsc{Learned reduced dynamics}} \\
& \quad LNF-LNN & $0.21 \pm 0.17$ & $6.0 \pm 3.2$ & $1.1 \pm 1.0$ & $18 \pm 14$ & $8.3 \pm 4.5$ & $220 \pm 90$ & -- \\
& \quad CORAL (2nd) & $0.26 \pm 0.21$ & $8.2 \pm 3.7$ & $1.3 \pm 0.8$ & $18 \pm 12$ & $8.6 \pm 5.0$ & $190 \pm 130$ & -- \\
\multirow{-9}{*}{\rotatebox[origin=c]{90}{\textbf{Conservative}}} & \quad CORAL (1st) & $0.24 \pm 0.19$ & $7.9 \pm 4.0$ & $1.3 \pm 0.8$ & $18 \pm 14$ & $9.6 \pm 5.6$ & $150 \pm 100$ & -- \\
\midrule
& Reduction floor & $0.16 \pm 0.15$ & $1.9 \pm 1.1$ & $0.033 \pm 0.039$ & $0.16 \pm 0.15$ & $29 \pm 3$ & $0.033 \pm 0.039$ & $7.1 \pm 2.4$ \\
\rowcolor{gray!12}
\cellcolor{white} & \multicolumn{8}{l}{\textsc{Pullback of the full-order Lagrangian}} \\
& \quad LNF & $\mathbf{0.16 \pm 0.15}$ & $\mathbf{2.0 \pm 1.1}$ & $\mathbf{0.036 \pm 0.040}$ & $0.34 \pm 0.28$ & $28 \pm 3$ & $\mathbf{0.11 \pm 0.15}$ & $5.8 \pm 1.4$ \\
& \quad LNF-LS & $\mathbf{0.16 \pm 0.15}$ & $\mathbf{2.0 \pm 1.1}$ & $0.037 \pm 0.041$ & $0.42 \pm 0.55$ & $27 \pm 4$ & $0.16 \pm 0.18$ & $\mathbf{5.2 \pm 1.3}$ \\
& \quad LNF-rollout & $\mathbf{0.16 \pm 0.15}$ & $\mathbf{2.0 \pm 1.1}$ & $0.037 \pm 0.039$ & $\mathbf{0.31 \pm 0.26}$ & $\mathbf{29 \pm 3}$ & $0.14 \pm 0.17$ & $5.4 \pm 1.3$ \\
\rowcolor{gray!12}
\cellcolor{white} & \multicolumn{8}{l}{\textsc{Learned reduced dynamics}} \\
& \quad LNF-LNN (Rayleigh) & $0.57 \pm 0.57$ & $17 \pm 5$ & $1.4 \pm 1.1$ & $46 \pm 23$ & $4.8 \pm 1.7$ & $220 \pm 110$ & $1900 \pm 1100$ \\
& \quad LNF-LNN (matrix) & $0.54 \pm 0.53$ & $16 \pm 5$ & $1.2 \pm 1.1$ & $45 \pm 26$ & $5.4 \pm 2.9$ & $210 \pm 90$ & $2000 \pm 1000$ \\
& \quad CORAL (2nd) & $0.55 \pm 0.59$ & $15 \pm 6$ & $1.7 \pm 1.7$ & $28 \pm 34$ & $11 \pm 7$ & $27 \pm 23$ & $520 \pm 220$ \\
\multirow{-10}{*}{\rotatebox[origin=c]{90}{\textbf{Damped and driven}}} & \quad CORAL (1st) & $0.49 \pm 0.51$ & $14 \pm 6$ & $1.5 \pm 1.4$ & $32 \pm 36$ & $11 \pm 6$ & $51 \pm 53$ & $860 \pm 600$ \\
\bottomrule
\end{tabular}}
\vspace{-0.3cm}
\end{table}

\begin{figure}[t]
\centering
\includegraphics[width=0.92\linewidth]{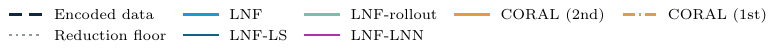}

\begin{subfigure}[b]{0.47\linewidth}
    \centering
    \includegraphics[width=\linewidth]{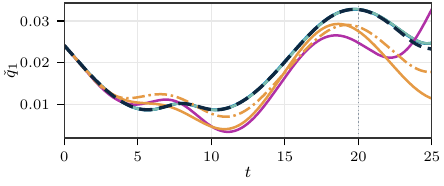}
    \caption{Full rollout $\check{q}_1$}
    \label{fig:wave_conservative_full_a}
\end{subfigure} \hfill
\begin{subfigure}[b]{0.47\linewidth}
    \centering
    \includegraphics[width=\linewidth]{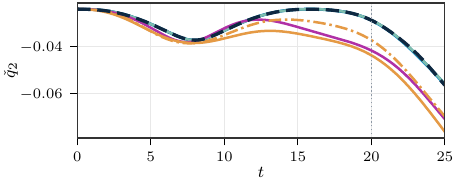}
    \caption{Full rollout $\check{q}_2$}
    \label{fig:wave_conservative_full_b}
\end{subfigure}
\begin{subfigure}[t]{0.31\linewidth}
    \centering
    \includegraphics[width=\linewidth]{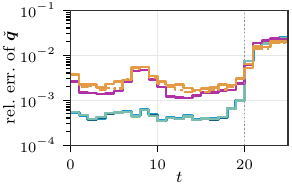}
    \caption{Latent error}
    \label{fig:wave_conservative_latent}
\end{subfigure}\hfill
\begin{subfigure}[t]{0.31\linewidth}
    \centering
    \includegraphics[width=\linewidth]{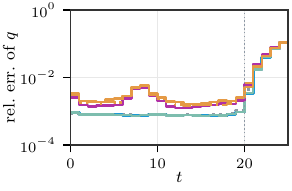}
    \caption{Field error}
    \label{fig:wave_conservative_field}
\end{subfigure}\hfill
\begin{subfigure}[t]{0.31\linewidth}
    \centering
    \includegraphics[width=\linewidth]{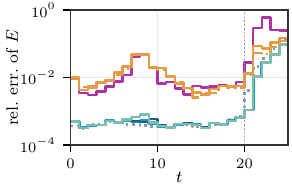}
    \caption{Energy error}
    \label{fig:wave_conservative_energy}
\end{subfigure}
\caption{Sine-Gordon, conservative dataset. (a)--(b)~Predicted latent coordinates of one test trajectory for full rollouts. (c)--(e)~Errors with re-injection every time unit, averaged over the test trajectories and over each window. Dotted lines mark the end of the training horizon.}
\vspace{-0.3cm}
\label{fig:wave_conservative}
\end{figure}

\begin{figure}[t]
\centering
\begin{subfigure}[t]{0.56\linewidth}
    \centering
    \includegraphics[width=\linewidth]{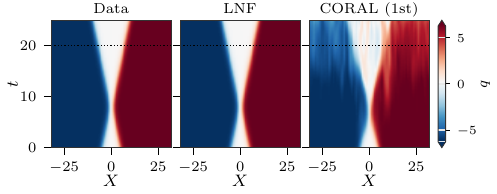}
    \caption{Ground-truth and predicted fields over space and time}
    \label{fig:wave_fields_conservative_a}
\end{subfigure}\hfill
\begin{subfigure}[t]{0.40\linewidth}
    \centering
    \includegraphics[width=\linewidth]{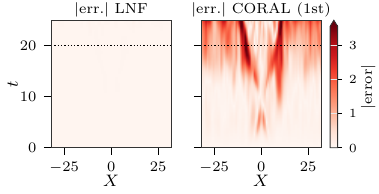}
    \caption{Absolute errors}
    \label{fig:wave_fields_conservative_b}
\end{subfigure}
\begin{subfigure}[t]{0.92\linewidth}
    \centering
    \includegraphics[width=0.43\linewidth]{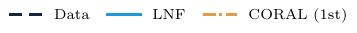}
    \includegraphics[width=\linewidth]{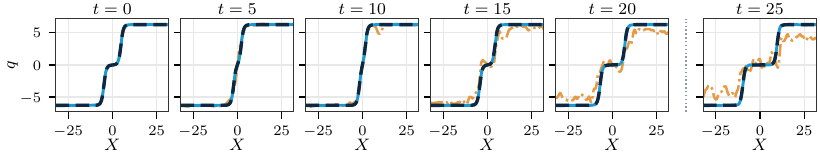}
    \caption{Snapshots of predicted fields at $t = 0, 5, 10, 15, 20, 25$}
    \label{fig:wave_fields_conservative_e}
\end{subfigure}
\caption{Sine-Gordon, conservative dataset, $t \leq 25$. Decoded fields of one test trajectory for full rollouts of LNF and of CORAL~(1st). The largest LNF error is $0.03$.}
\label{fig:wave_fields_conservative}
\vspace{-0.3cm}
\end{figure}

\paragraph{Conservative dynamics.}
Table~\ref{tab:wave_main} (top) reports the errors with re-injection and over full rollouts. With re-injection, the field and energy errors of the pullback models lie on the reduction floor (Figs.~\ref{fig:wave_conservative_latent}--\ref{fig:wave_conservative_energy}). Those of the models with learned dynamics are about an order of magnitude larger in the velocity and the energy. Their reduced coordinates drift away from the encoded trajectory within each window, although they are reset to it every time unit (Fig.~\ref{fig:wave_conservative_latent}). Over full rollouts, the pullback models remain within about twice the floor and stay valid as long as the floor itself, while the models with learned dynamics have field errors two orders of magnitude larger and valid times three times shorter (Figs.~\ref{fig:wave_conservative_full_a}--\ref{fig:wave_conservative_full_b}). In the decoded fields, LNF reproduces the solitons with pointwise errors of at most $0.03$, while CORAL~(1st) shifts and flattens them, with errors up to $4.0$ (Fig.~\ref{fig:wave_fields_conservative}).

\begin{figure}[t]
\centering
\includegraphics{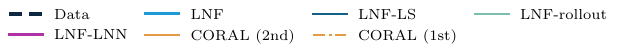}\\[2pt]
\begin{subfigure}[t]{0.46\linewidth}
    \centering
    \includegraphics[width=\linewidth]{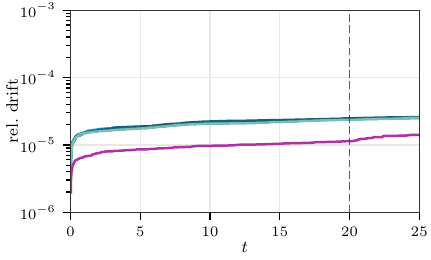}
    \caption{Model's own reduced energy}
    \label{fig:wave_energy_own}
\end{subfigure}\hfill
\begin{subfigure}[t]{0.46\linewidth}
    \centering
    \includegraphics[width=\linewidth]{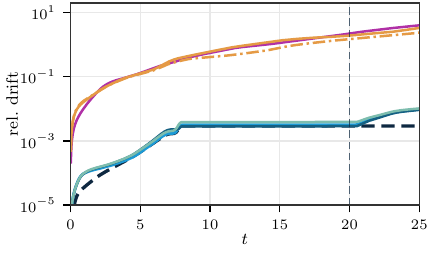}
    \caption{Decoded field energy relative to $E(0)$}
    \label{fig:wave_energy_field}
\end{subfigure}
\caption{Sine-Gordon, conservative dataset. Running energy drift $\max_{s \leq t} \vert E(s) - E(0) \vert$ of full rollouts, averaged over the test trajectories. The dashed line marks the end of the training horizon.}
\label{fig:wave_energy}
\vspace{-0.3cm}
\end{figure}

Fig.~\ref{fig:wave_energy} displays the energy of each model's own reduced Lagrangian (Fig.~\ref{fig:wave_energy_own}) and the physical energy $\mathcal{E}$ of its decoded field (Fig.~\ref{fig:wave_energy_field}). All Lagrangian models conserve the first, as their reduced Lagrangians are autonomous. Over the full horizon, it changes by less than $3 \cdot 10^{-5}$ times their mean kinetic energy, due to the Runge--Kutta scheme. For the pullback models, the two energies coincide by Proposition~\ref{prop:energy_balance}. Up to $t = 20$, their physical energy accordingly drifts by $0.29$--$0.39\%$, similar to the data, which is the error of evaluating $\mathcal{E}$ by finite differences on the grid. For $t > 20$, the embedding extrapolates in time and the drift rises to about $1\%$. For LNF-LNN, in contrast, the two energies differ, and its physical energy drifts as much as that of the CORALs. Conserving a learned energy is thus not equivalent to conserving the energy of the \ac{fom}, which only the pullback guarantees.

\begin{figure}[t]
\centering
\begin{subfigure}[t]{0.56\linewidth}
    \centering
    \includegraphics[width=\linewidth]{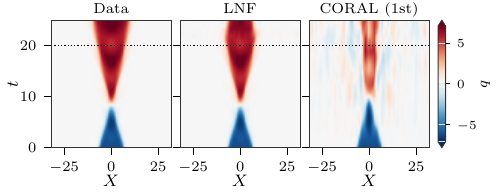}
    \caption{Ground-truth and predicted fields over space and time}
    \label{fig:wave_fields_c}
\end{subfigure}\hfill
\begin{subfigure}[t]{0.40\linewidth}
    \centering
    \includegraphics[width=\linewidth]{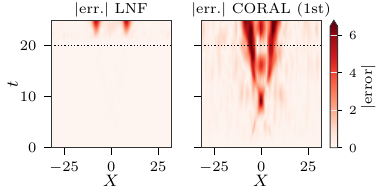}
    \caption{Absolute errors}
    \label{fig:wave_fields_d}
\end{subfigure}
\begin{subfigure}[t]{0.92\linewidth}
    \centering
    \includegraphics[width=0.43\linewidth]{figs/wave_panels/fields/legend_snapshots.pdf}
    \includegraphics[width=\linewidth]{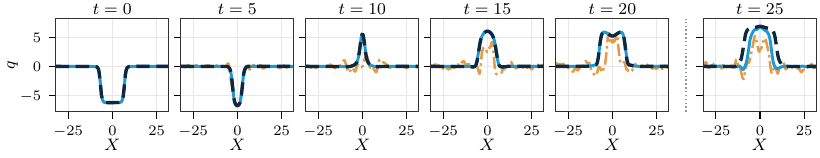}
    \caption{Snapshots of predicted fields at $t = 0, 5, 10, 15, 20, 25$}
    \label{fig:wave_fields_f}
\end{subfigure}
\caption{Sine-Gordon, damped and driven dataset, $t \leq 25$. Decoded fields of one test trajectory for full rollouts of LNF and of CORAL~(1st). The largest LNF error is $0.10$.}
\label{fig:wave_fields}
\vspace{-0.3cm}
\end{figure}

\paragraph{Damped and driven dynamics.}
Table~\ref{tab:wave_main} (bottom) reports the same errors for the damped and driven dataset, together with the power-balance error. The pullback models lie on the reduction floor with re-injection, remain within about twice the floor over full rollouts, and are about two orders of magnitude more accurate than the models with learned dynamics. 
Their decoded rollouts follow the energy of the data and satisfy the power balance, as guaranteed by Proposition~\ref{prop:energy_balance}. Their power-balance error is close to the one obtained for the data themselves. 
As for the pendulum, the power-balance error of the floor is larger, as its frames are encoded independently. In contrast, the models with learned dynamics gain energy, with power-balance errors about two orders of magnitude larger. Both variants of LNF-LNN are similarly accurate, even though the Rayleigh variant has the structure of the true dissipation. The decoded fields of LNF reproduce the capture of a kink-antikink pair into a breather with pointwise errors of at most $0.1$, whereas those of CORAL~(1st) deviate from the data with errors up to $6.8$ (Figs.~\ref{fig:wave_fields_c}--\ref{fig:wave_fields_d}). The pullback of the dissipation and of the force thus preserves the energy exchange of the \ac{fom}.

\paragraph{Parameter identification and training losses.}

The weak-form least squares of LNF-LS recovers the physical parameters accurately and at low cost. On the conservative dataset, it identifies $k$ to within $0.06\%$ and $c^2$ with a bias of $-0.37\%$. This bias stems from the reduction, as the estimator itself is exact up to $10^{-5}$ on trajectories generated by the \ac{rom} itself. On the damped and driven dataset, all parameters are identified to within $0.27\%$. Each fit takes $49$~s, whereas the rollout fit of LNF-rollout takes more than $5700$~s and is less accurate on this dataset. Table~\ref{tab:wave_loss} compares embeddings trained with different losses. The velocity loss mainly lowers the velocity floor, at the cost of a slightly higher field floor. Adding the projection loss yields the best embedding on all metrics. This is expected, as an encoding closer to a projection follows the reduced dynamics more closely (Sec.~\ref{subsubsec:projection_loss}).

\begin{table}[t]
\centering
\caption{Sine-Gordon, conservative dataset. Relative errors in $\%$ of the reduction floor and of full rollouts for $t<20$, for embeddings trained with different losses. The last two columns report the valid time and the energy drift of LNF.}
\label{tab:wave_loss}
\small
\resizebox{0.8\linewidth}{!}{%
\begin{tabular}{@{}lcccccc@{}}
\toprule
 & \multicolumn{2}{c}{Reduction floor} & \multicolumn{4}{c}{Full rollout} \\
\cmidrule(lr){2-3} \cmidrule(lr){4-7}
Loss & $\conf$ & $\dconf$ & LNF $\conf$ & LNF-LS $\conf$ & Valid time & Energy \\
\midrule
Reconstruction & $0.125$ & $1.44$ & $0.356$ & $0.282$ & $26.7$ & $1.87$ \\
$+$ velocity & $0.138$ & $0.857$ & $0.285$ & $0.243$ & $27.3$ & $2.28$ \\
$+$ velocity $+$ projection & $\mathbf{0.081}$ & $\mathbf{0.600}$ & $\mathbf{0.197}$ & $\mathbf{0.145}$ & $\mathbf{27.7}$ & $\mathbf{1.45}$ \\
\bottomrule
\end{tabular}}
\vspace{-0.3cm}
\end{table}

\paragraph{Partial observations.}

Table~\ref{tab:wave_partial} reports the field errors when the embeddings are trained on $75\%$, $50\%$, or $25\%$ of the $256$ grid points at fixed random locations in all frames (f) or at new ones in every frame (v). The reduction floor increases as fewer points are observed, but remains below $3\%$ for $25\%$ of the points. 
The rollouts of LNF and LNF-LS remain more accurate than the best model with learned dynamics in all settings, although the gap narrows as fewer points are observed. The identified parameters are more accurate with fixed locations. The least-squares errors of $c^2$ and $k$ stay below $0.4\%$ down to $50\%$ of the points and reach $9\%$ at $25\%$, whereas they grow from $1.3\%$ to $18\%$ with varying locations. In the sparsest setting of $64$ points at new locations in every frame, LNF still predicts the full field up to $t=20$ from a single observation at $t=0$, with an error more than five times lower than the best model with learned dynamics.

\begin{table}[t]
\centering
\caption{Sine-Gordon, conservative dataset. Relative field error in $\%$, for $t < 20$ on the full grid, for embeddings trained on subsets of points at fixed~(f) or varying~(v) locations. Best learned denotes the best of LNF-LNN and the CORAL models.}
\label{tab:wave_partial}
\footnotesize
\setlength{\tabcolsep}{6pt}
\begin{tabular}{@{}lccccccc@{}}
\toprule
Observed points & $100\%$ & $75\%$ f & $75\%$ v & $50\%$ f & $50\%$ v & $25\%$ f & $25\%$ v \\
\midrule
Reduction floor (full grid) & $0.081$ & $0.185$ & $0.193$ & $0.338$ & $0.251$ & $0.713$ & $0.534$ \\
Reduction floor & $0.081$ & $0.499$ & $0.261$ & $1.19$ & $0.445$ & $2.81$ & $1.14$ \\
LNF & $0.197$ & $0.846$ & $0.575$ & $4.14$ & $3.86$ & $7.22$ & $3.13$ \\
LNF-LS & $0.145$ & $0.826$ & $0.678$ & $4.04$ & $4.56$ & $7.44$ & $5.05$ \\
Best learned & $18.0$ & $12.6$ & $7.11$ & $16.4$ & $9.68$ & $16.1$ & $16.5$ \\
\bottomrule
\end{tabular}
\vspace{-0.3cm}
\end{table}

\subsection{Rope Manipulation on a Tabletop}
\label{subsec:exp_rope}
\label{subsec:real_data}
Finally, we test the approach on real-world data with a partly known model. We consider a rope, $30$~cm long and $2$~cm thick, lying on a tabletop. An RB-Y1 humanoid robot grasps one of its ends with its parallel-jaw gripper and moves it laterally, so that the motion of the rope is governed by the end-effector motion and by contact and friction with the table. We collect $36$ trajectories of $6.96$~s, each with a distinct periodic end-effector motion given by one of three waveforms, an amplitude in $\{9, 12, 15\}$~cm, and a frequency in $\{0.2, 0.3, 0.4, 0.5\}$~Hz. The scene is recorded by three Intel RealSense D435 cameras. As in PhysTwin~\citep{jiang2025phystwin}, we segment the rope in each view with SAM2~\citep{kirillov2023segment}, track 2D points on it with CoTracker3~\citep{karaev2025cotracker3}, and fuse their back-projections into a point cloud with pointwise correspondences across time. In every frame, we fit a smooth centerline to the tracked points and resample it at $512$ points at equal arc-length intervals. The trajectory of each point is then smoothed in time with a cubic spline. We randomly select $24$ training and $12$ test trajectories.

As the held end follows the gripper, we describe the rope in the corresponding frame, which translates along the axis $\bm{e}_y$ with the measured end-effector position $y_{\mathrm{g}}(t)$. The end-effector motion then only enters the dynamics through its velocity $v = \dot y_{\mathrm{g}}$ and acceleration $a = \ddot y_{\mathrm{g}}$. We model the rope via its centerline $\conf : \body \to \euclideanspace^2$ on $\body = [0, \ell]$, with the bending energy of~\eqref{eq:rod_energy} and a Rayleigh dissipation. The stretching energy vanishes on the data resampled at constant arc length. We fix $\density = 1$, as the motion only determines the parameters relative to the density. The reduced dynamics~\eqref{eq:lnf_rom} then read $\check{\bm{M}} \, \ddcheckbmq + \check{\bm{c}} + \gamma \, \check{\bm{M}} \, \dcheckbmq + k_{\mathrm{b}} \, \check{\bm{k}}_{\mathrm{b}} = - \check{\bm{h}} \, ( a + \gamma \, v )$, with $\check M_{ij} = \int_{\body} \partial_i \pointembedding \cdot \partial_j \pointembedding \, dX$, $\check{k}_{\mathrm{b}, i} = \int_{\body} \partial_X^2 \pointembedding \cdot \partial_X^2 \partial_i \pointembedding \, dX$, and $\check{h}_i = \int_{\body} \partial_i \pointembedding \cdot \bm{e}_y \, dX$. The right-hand side is the pullback of the inertial force of the accelerating frame and of the friction due to its velocity, which we refer to as the \emph{frame force}.

\begin{figure}[t]
\centering
\begin{subfigure}[b]{0.2\linewidth}
    \centering
    \includegraphics[width=\linewidth, trim=220 6 779 30, clip]{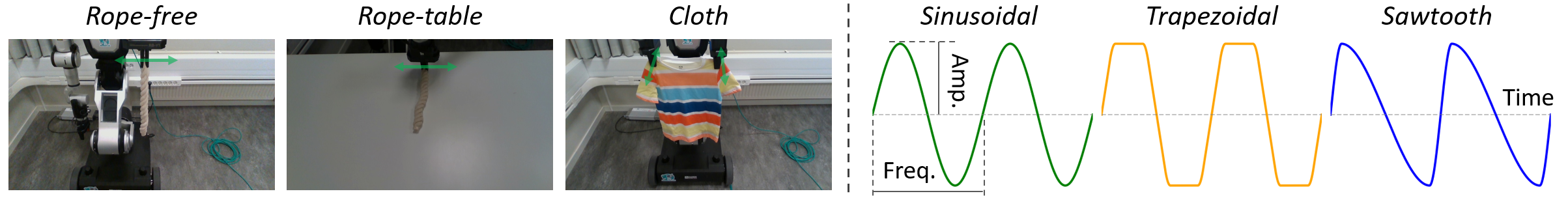}\\[2pt]
    \includegraphics[width=\linewidth]{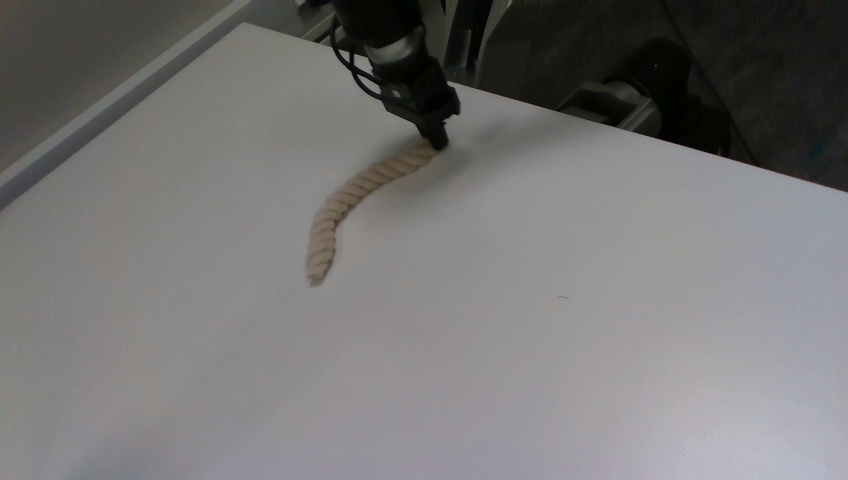}
    \caption{Setup}
    \label{fig:rope_setup}
\end{subfigure}\hfill
\begin{subfigure}[b]{0.78\linewidth}
    \centering
    \includegraphics[width=\linewidth]{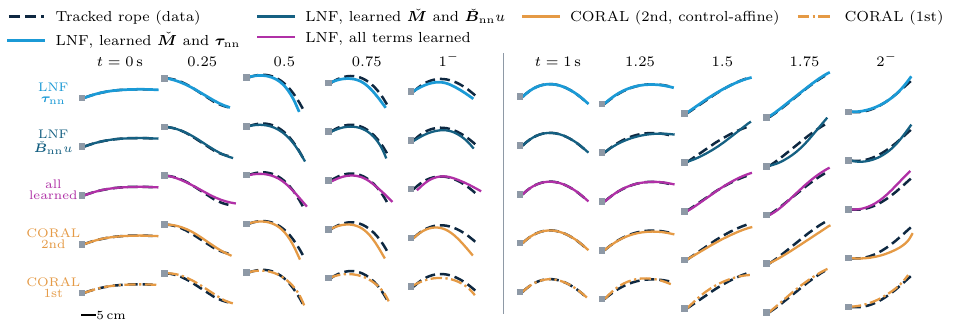}
    \caption{Decoded and tracked rope}
    \label{fig:rope_shapes_rollout}
\end{subfigure}
\caption{(a)~Robot moving the rope. (b)~One test trajectory in the gripper frame for two re-injection windows of $1$~s (square: held end, $t^{-}$: time just before re-injection, columns shifted to fit).}
\label{fig:rope_shapes}
\vspace{-0.3cm}
\end{figure}

\begin{table}[t]
\centering
\caption{Rope on a tabletop. Relative position errors of the decoded rope in $\%$ of its RMS motion ($1\% \approx 0.53$~mm), as mean $\pm$ standard deviation over the $12$ test trajectories. Errors are reported with re-injection every $0.2$~s and $0.5$~s and in open loop, within the training horizon (train) and on the held-out last $0.96$~s (extrap.). The input is a control-affine term, the frame or a generalized force.}
\label{tab:rope_main}
\small
\setlength{\tabcolsep}{3pt}
\resizebox{\linewidth}{!}{%
\begin{tabular}{@{}lcccccccc@{}}
\toprule
 & & & \multicolumn{2}{c}{Re-injection $0.2$~s [$\%$]} & \multicolumn{2}{c}{Re-injection $0.5$~s [$\%$]} & \multicolumn{2}{c}{Open loop [$\%$]} \\
\cmidrule(lr){4-5} \cmidrule(lr){6-7} \cmidrule(lr){8-9}
 & Inertia & Input & train & extrap. & train & extrap. & train & extrap. \\
\midrule
Reduction floor & -- & -- & $0.938 \pm 0.187$ & $1.07 \pm 0.30$ & $0.938 \pm 0.187$ & $1.07 \pm 0.30$ & $0.938 \pm 0.187$ & $1.07 \pm 0.30$ \\
\rowcolor{gray!12}
\multicolumn{9}{@{}l}{\textsc{Pullback of the full-order Lagrangian}} \\
\quad LNF-rollout & pullback & frame & $5.77 \pm 2.00$ & $6.55 \pm 3.94$ & $23.5 \pm 4.9$ & $23.4 \pm 19.9$ & -- & -- \\
\rowcolor{gray!12}
\multicolumn{9}{@{}l}{\textsc{Pullback with a learned inertia}} \\
\quad LNF-hybrid & learned & frame & $3.10 \pm 0.84$ & $2.81 \pm 0.92$ & $10.6 \pm 3.2$ & $10.3 \pm 7.4$ & $100 \pm 49$ & $164 \pm 72$ \\
\quad LNF-hybrid & learned & $\check{\bm{B}}_{\mathrm{nn}} u$ & $2.93 \pm 0.81$ & $2.71 \pm 0.80$ & $8.79 \pm 2.40$ & $7.90 \pm 4.51$ & $\mathit{49.0 \pm 14.5}$ & $\mathit{89.8 \pm 33.6}$ \\
\quad LNF-hybrid & learned & $\bm{\tau}_{\mathrm{nn}}$ & $\mathbf{2.14 \pm 0.39}$ & $\mathbf{2.28 \pm 0.52}$ & $\mathbf{5.14 \pm 1.27}$ & $\mathbf{5.70 \pm 3.89}$ & $\mathbf{37.4 \pm 15.7}$ & $\mathbf{75.2 \pm 49.3}$ \\
\rowcolor{gray!12}
\multicolumn{9}{@{}l}{\textsc{Learned reduced dynamics}} \\
\quad LNF-LNN & learned & $\bm{\tau}_{\mathrm{nn}}$ & $2.54 \pm 0.60$ & $2.75 \pm 0.84$ & $7.31 \pm 2.09$ & $7.16 \pm 4.47$ & -- & -- \\
\quad CORAL~(2nd) & -- & $a$ & $\mathit{2.38 \pm 0.49}$ & $\mathit{2.44 \pm 0.78}$ & $\mathit{6.03 \pm 1.27}$ & $\mathit{5.99 \pm 3.50}$ & $69.3 \pm 25.8$ & $149 \pm 87$ \\
\quad CORAL~(1st) & -- & $(a, v)$ & $4.67 \pm 0.80$ & $5.24 \pm 0.70$ & $10.1 \pm 1.3$ & $12.0 \pm 5.8$ & $58.6 \pm 20.5$ & $161 \pm 82$ \\
\bottomrule
\end{tabular}}
\vspace{-0.3cm}
\end{table}

We train an \ac{lnf} with $d = 6$, one hidden layer of width $128$, and $\omega_0 = 20$ with the reconstruction and velocity losses on the first $6$~s of the training trajectories. The reduced velocities are the time derivatives of the encoded coordinates. As the physics of the rope is only partly known, the intrusive LNF does not apply. We thus compare non-intrusive models, in which each term of the reduced dynamics is either identified or learned. LNF-rollout obtains all terms of the reduced dynamics by pullback and identifies $(k_{\mathrm{b}}, \gamma)$ by rollouts. Three hybrid models (LNF-hybrid) keep the pulled-back bending energy and Rayleigh friction, but learn the inertia matrix $\hat{\bm{M}}_{\bm\zeta}(\checkbmq) = \exp(\bm{U}_{\bm\zeta}(\checkbmq))$ as in LNF-LNN~\eqref{eq:latent_lagrangian}, up to a learned scale and with Coriolis forces following from its Christoffel symbols. The LNF-hybrid models differ in their input, which is either the frame force, a learned control-affine term $\check{\bm{B}}_{\mathrm{nn}}(\checkbmq) \, u$ with $u = (a, v)$, or a learned generalized force $\bm{\tau}_{\mathrm{nn}}(\checkbmq, \dcheckbmq, u)$. LNF-LNN uses $\bm{\tau}_{\mathrm{nn}}$. In place of the bending energy and Rayleigh friction, it learns a potential $\hat V_{\bm\zeta}(\checkbmq)$ and a dissipative force $-\bm{L} \bm{G}_{\bm\zeta} \bm{L}^{\trsp} \tilde{\bm{v}}$, with $\bm{L}$ the Cholesky factor of the mass matrix, $\bm{G}_{\bm\zeta}$ a learned positive semi-definite matrix, and $\tilde{\bm{v}}$ the reduced velocity relative to the table. As baselines, CORAL~(1st) uses the latent \ac{node} $\tfrac{d}{dt}(\checkbmq, \dcheckbmq) = \bm{f}(\checkbmq, \dcheckbmq, u)$, and CORAL~(2nd) the control-affine form $\ddcheckbmq = \bm{f}(\checkbmq, \dcheckbmq) + \bm{g}(\checkbmq) \, a$, the most accurate of the 2nd-order variants that we tested. The networks of the learned inertia (Softplus) and of $\bm{\tau}_{\mathrm{nn}}$ (SiLU) have two hidden layers of width $64$. Those of $\check{\bm{B}}_{\mathrm{nn}}$ (SiLU), $\hat V_{\bm\zeta}$ (tanh), and $\bm{G}_{\bm\zeta}$ (tanh) have one hidden layer of width $32$, $64$, and $32$, respectively, and the \acp{node} have two hidden layers of width $128$. All models are trained with the loss~\eqref{eq:rollout_loss} on windows of up to $32$ steps. We report the position error of the decoded rope relative to its root-mean-square (RMS) displacement from its mean position in the fixed frame, with re-injection every $\{0.2,0.5,1\}$~s and in open loop over the full trajectory.

\paragraph{Results.}
Table~\ref{tab:rope_main} reports the errors of all models, and Fig.~\ref{fig:rope_shapes} shows predicted trajectories. The embedding reconstructs the test trajectories to $0.94\%$ of the motion of the rope, i.e., $0.5$~mm. Unlike for the previous systems, LNF-rollout departs from the tracked rope within a fraction of a second. By learning the inertia, LNF-hybrid halves the errors, which identifies the pulled-back inertia as the limiting term. As the embedding is trained with the reconstruction and velocity losses only, its inertia is poorly determined along reduced directions in which the decoded rope hardly moves. Along the weakest of these directions, the learned inertia is indeed one to two orders of magnitude larger than the pulled-back one. Training the embedding jointly with the reduced dynamics would constrain the pulled-back inertia through the dynamics loss, which we leave for future work. LNF-hybrid with generalized force achieves the lowest errors at all horizons, ahead of CORAL~(2nd). The control-affine input, which preserves the structure exploited by model-based controllers, is slightly less accurate under re-injection and second best in open loop. The best model also outperforms LNF-LNN, which diverges in open loop. The identified pulled-back bending energy and friction thus remain beneficial. Although open-loop errors over the full trajectory remain large for all models, LNF-hybrid predicts the motion of the real rope from camera observations with millimeter accuracy over short horizons, as relevant for closed-loop control.
\section{Conclusion}
\label{sec:conclusion}

This paper introduced \acp{lnf}, a neural architecture that learns structure-preserving \acp{rom} of Lagrangian systems whose configurations are fields. The key insight of \acp{lnf} is to reduce the system before discretizing it. \acp{lnf} build on a novel differential-geometric framework for \ac{mor} on infinite-dimensional configuration manifolds, in which Hamilton's principle is restricted to a finite-dimensional embedded submanifold, so that the reduced dynamics are themselves Lagrangian. They inherit the variational structure of the \ac{fom} and are not tied to any spatial or temporal discretization. The framework remains well defined for the weak kinetic-energy metrics of continuum systems and recovers discretize-then-reduce and Galerkin projection methods as special cases. A neural field parametrizes the embedding, so that the reduction is learnable from observations at arbitrary locations. The same formulation applies to Lagrangians that are known, known up to physical parameters, or unknown.

Our experiments validated these properties on systems of increasing complexity. When the Lagrangian is known, the pullback models were as accurate as the embedding, including at unseen spatial resolutions and from sparse observations, and satisfied the energy balance of the \ac{fom}. In contrast, the models with learned dynamics were less accurate, and the reduced Lagrangian learned by LNF-LNN conserved an energy that differs from that of the \ac{fom}. 
When the Lagrangian is known up to its parameters, weak-form least squares identified them accurately and at low cost. The resulting models were as accurate as with known parameters, while providing interpretable physical parameters and the energy balance of the \ac{fom} from data alone. Finally, on a rope manipulated by a robot in the real world and observed by cameras, an \ac{lnf} combining pulled-back and learned terms outperformed fully learned dynamics and predicted the motion with millimeter accuracy over short horizons, although its physics was only partly known.

As for any \ac{rom}, the accuracy of an \ac{lnf} is bounded by that of its reduced space, here the learned embedding. Its error grows beyond the training horizon and under sparse observations, and bounding the resulting error of the \ac{rom} trajectories remains an open question. Moreover, as the encoder approximates the projection onto the embedded submanifold, the identified parameters carry a small bias. Training the embedding jointly with the reduced dynamics is a promising avenue to improve it, as the pulled-back quantities, in particular the inertia, would be constrained by the dynamics and not only by the reconstruction. Moreover, the guarantees of the pullback models come at a computational cost, as the reduced dynamics evaluate the embedding at all quadrature points. Structure-preserving hyper-reduction~\citep{farhat2015structurepreserving-5c3} would reduce this cost, as any quadrature rule with positive weights yields a Lagrangian \ac{rom}. The pullback models also rely on the functional form of the Lagrangian, which is not available for all phenomena, e.g., contact and dry friction. We will therefore investigate learning the energy densities to handle unknown constitutive laws. Finally, the structure preserved by construction is the Lagrangian form and the energy balance in continuous time. We will extend it with variational integrators to preserve the structure in discrete time, and with equivariant embeddings to conserve momenta. Beyond these extensions, the reduced dynamics are affine in the control inputs, which makes \acp{lnf} amenable to model-based planning and control of deformable objects.

\newpage

\acks{This work was supported by the Wallenberg AI, Autonomous Systems and Software Program (WASP), funded by the Knut and Alice Wallenberg Foundation, and by the Swedish Research Council (project DefORM, 2025-05165\_VR). The computations were enabled by the Berzelius resource, provided by the Knut and Alice Wallenberg Foundation and operated by the National Academic Infrastructure for Supercomputing in Sweden (NAISS).}

\appendix
\section{Notation}

{\scriptsize
\begin{longtable}{@{}>{\raggedright\arraybackslash}p{4.3cm} >{\raggedright\arraybackslash}p{7.0cm} >{\raggedright\arraybackslash}p{3.1cm}@{}}
\caption{Comprehensive list of the symbols used throughout the paper.}\label{tab:notation}\\
\toprule
\textbf{Symbol} & \textbf{Meaning} & \textbf{Defined in} \\
\midrule
\endfirsthead
\multicolumn{3}{@{}l}{\emph{Table~\thetable\ (continued)}}\\
\toprule
\textbf{Symbol} & \textbf{Meaning} & \textbf{Defined in} \\
\midrule
\endhead
\endfoot
\bottomrule
\endlastfoot
\multicolumn{3}{@{}l}{\emph{Manifolds and spaces}} \\
$\manifold$, $\checkmanifold$ & generic manifold and its reduced counterpart & Sec.~\ref{subsec:structure_pres_rom}\\
$\configmanifold$, $\redmanifold$, $d=\dim\redmanifold$ & full-order and reduced configuration manifold & Sec.~\ref{subsubsec:LagrangianSystems}, Sec.~\ref{subsubsec:embedding_reduction_inf}\\
$\configtangentspace{\conf}$, $\configcotangentspace{\conf}$, $\configtangentbundle$, $\configcotangentbundle$, $\mathcal{T}^2\configmanifold$ & (co)tangent spaces and bundles, 2nd-order bundle & Sec.~\ref{subsubsec:lifts}\\
$\checkq\in\redmanifold$, $\checkbmq\in\euclideanspace^d$ & reduced configuration and its coordinates & Sec.~\ref{subsec:structure_pres_rom}\\
$\modelspace$, $H^s$, $(H^s)^*$ & Hilbert space, Sobolev space of order $s$, its dual & Sec.~\ref{subsubsec:hilbert_manifolds}, \ref{subsec:sobolev_completion}\\
$\Emb$, $\Embs$ & smooth and Sobolev embeddings of the body & Sec.~\ref{subsubsec:reference_config}\\
\midrule
\multicolumn{3}{@{}l}{\emph{Curves, lifts, and variations}}\\
$\liftone{\conf}$, $\lifttwo{\conf}$ & tangent and second-order lifts of a curve & \eqref{eq:curve_lifts}\\
$\mathcal{T}\phi$, $\mathcal{T}^2\phi$ & first- and second-order tangent maps of a map $\phi$ & \eqref{eq:higher_tangent_map_coordinates}\\
$\delta\conf$, $\delta\checkq$ & full-order and reduced variations & Sec.~\ref{subsubsec:Variational-principle}\\
\midrule
\multicolumn{3}{@{}l}{\emph{Embeddings, reductions, and projections}}\\
$\pointembedding:\redmanifold\to\configmanifold$, $d\pointembedding\vert_{\checkq}$, $\partial_i\pointembedding(\checkq)$ & point embedding (decoder), differential, tangent fields & Sec.~\ref{subsec:structure_pres_rom}, \ref{subsubsec:hilbert_manifolds}\\
$(d\pointembedding\vert_{\checkq})^*$, $(d\pointembedding\vert_{\checkq})^\dagger$ & pullback of covectors and Riemannian adjoint & \eqref{eq:pullback}, \eqref{eq:adjoint}\\
$\embedding:\redtangentbundle\to\configtangentbundle$ & state embedding, tangent lift of $\pointembedding$ & Sec.~\ref{subsec:structure_pres_rom}\\
$\pointreduction:\configmanifold\to\redmanifold$, $\tanred\vert_\conf:\configtangentspace{\conf}\to\redtangentspace{\pointreduction(\conf)}$ & point and tangent reduction & Sec.~\ref{subsec:structure_pres_rom}\\
$\reduction=(\pointreduction,\tanred):\configtangentbundle\to\redtangentbundle$ & state reduction & \eqref{eq:state_reduction}\\
$\tantanred: \mathcal{T}(\configtangentbundle)\to\mathcal{T}(\redtangentbundle)$ & tangent reduction  & \eqref{eq:projection_property}\\
$\bm{X}$, $\check{\bm{X}}$ & Euler--Lagrange vector field and reduced vector field & Sec.~\ref{subsec:structure_pres_rom}\\
$\net$, $\bm\theta$ & neural field representing $\pointembedding$ and its parameters & \eqref{eq:embedding_nn}\\
$\grid$, $\langle\cdot,\cdot\rangle_{\mymetric,\grid}$ & observation grid and empirical inner product & \eqref{eq:empirical_inner_product}\\
$\tilde\pointreduction_{\bm\theta}$, $\tilde\tanred$, $\tilde\reduction_{\bm\theta}$ & point, tangent-vector, and state reductions of an \ac{lnf} & Sec.~\ref{subsubsec:reduction_lnf}\\
\midrule
\multicolumn{3}{@{}l}{\emph{Metrics and musical maps}} \\
$\mymetric$, $\check{\mymetric}=\pointembedding^*\mymetric$ & kinetic-energy metric and its pullback & Sec.~\ref{subsubsec:LagrangianSystems}, \eqref{eq:pullback_ke_metric}\\
$\flat_{\mymetric}$, $\sharp_{\mymetric}$ & flat and sharp maps (lowering and raising indices) & \eqref{eq:flat_sharp}\\
$\bm{M}$, $\check{\bm{M}}$ & full-order and reduced mass matrices & \eqref{eq:el_coordinates}, \eqref{eq:red_M_D_coordinates}\\
\midrule
\multicolumn{3}{@{}l}{\emph{Mechanics}} \\
$\lagrangian=T-V$, $\redlagrangian=\lagrangian\circ\embedding$, $L$ & Lagrangians: full-order, reduced and density & Sec.~\ref{subsubsec:LagrangianSystems}, \eqref{eq:reduced_lagrangian}, \eqref{eq:lagrangian_density}\\
$\bm\mu$ & physical parameters of the Lagrangian and forces & Sec.~\ref{subsubsec:latent_param_id}\\
$\mathcal{S}$, $\check{\mathcal{S}}$ & full-order and reduced action functionals & \eqref{eq:action_functional}, \eqref{eq:red_action}\\
$\ELop$, $\ELop_{\pointembedding}=\ELop\circ\mathcal{T}^2\pointembedding$, $\check{\ELop}=(d\pointembedding)^*\ELop_{\pointembedding}$ & Euler--Lagrange operators (full, embedded, reduced) & \eqref{eq:euler_lagrange_operator}, \eqref{eq:reduced_EL_covector}\\
$\check{\bm{c}}$, $\check{\bm{g}}$ & reduced Coriolis and potential forces & \eqref{eq:red_EL}\\
$\tau$, $\check{\bmtau}=(d\pointembedding)^*\tau$ & generalized forces and their pullback & \eqref{eq:lagrange_dalembert_principle}, \eqref{eq:reduced_forced_dissipative}\\
$\mathcal{R}$, $\mathcal{D}$, $\check{\bm{D}}$ & Rayleigh functional, damping form and matrix & \eqref{eq:rayleigh}, \eqref{eq:red_M_D_coordinates}\\
$\mathcal{E}$, $\check{\mathcal{E}}=\mathcal{E}\circ\embedding$ & energy and reduced energy & Sec.~\ref{subsubsec:energy_balance}, \eqref{eq:red_energy}\\
\midrule
\multicolumn{3}{@{}l}{\emph{Continuum mechanics}} \\
$\body$, $X$, $\density$, $\ambientmanifold=\euclideanspace^k$ & reference body, material point, density, ambient space & Sec.~\ref{subsubsec:reference_config}\\
$\bm  F_\conf=\nabla_X\conf$, $\metric_\conf= \bm F_\conf^\trsp \bm  F_\conf$ & deformation gradient and pullback metric & Sec.~\ref{subsubsec:lagrangian_cm}\\
$W$, $U$ & stored-energy density and external potential density & \eqref{eq:potential_functional}\\
$\mathrm{II}_\conf$, $k_{\mathrm{s}}$, $k_{\mathrm{b}}$ & second fundamental form, stiffnesses & Sec.~\ref{subsubsec:lagrangian_cm}, \eqref{eq:rod_energy}\\
$\bm{E}$, $\bm{E}_i$, $\bm{P}$, $\bm{S}$ & strain, strain induced by $\partial_i\pointembedding$, Piola--Kirchhoff stresses & \eqref{eq:weak_form_cm}, Sec.~\ref{subsubsec:reduced_lagrangian_cm}\\
\end{longtable}
}

\bibliography{main}

\end{document}